\documentclass[10pt,twocolumn,letterpaper]{article}

\usepackage[pagenumbers]{wacv}           % Camera-ready + page numbers (e.g. arXiv)

\usepackage[accsupp]{axessibility}
\usepackage{graphicx}
\usepackage{amsmath}
\usepackage{amssymb}
\usepackage{booktabs}
\usepackage{microtype}
\usepackage{multirow}
\usepackage{array}
\usepackage{subcaption}
\usepackage{xcolor}
\usepackage{xspace}
\usepackage{url}
\usepackage{enumitem}
\usepackage{float}
\usepackage{threeparttable}
\usepackage{rotating}
\usepackage{pifont}
\newcommand{\cmark}{\ding{51}}  % ✓
\newcommand{\xmark}{\ding{55}}  % ✗

\usepackage{color,soul}
\definecolor{cerulean}{rgb}{0.0,0.48,0.65}
\definecolor{green}{rgb}{0.01, 0.75, 0.24}
\definecolor{Black}{RGB}{0.0, 0.0, 0.0}

\newcommand{\suppref}[1]{\cref{#1} of the supplementary material}
\usepackage{algorithm}
\usepackage{algpseudocode}

\definecolor{wacvblue}{rgb}{0.21,0.49,0.74}
\usepackage[pagebackref,breaklinks,colorlinks,allcolors=wacvblue]{hyperref}

\usepackage[capitalize]{cleveref}
\crefname{section}{Sec.}{Secs.}
\Crefname{section}{Section}{Sections}
\Crefname{table}{Table}{Tables}
\crefname{table}{Tab.}{Tabs.}
\crefname{algorithm}{Alg.}{Algs.}
\Crefname{algorithm}{Algorithm}{Algorithms}
\def\wacvPaperID{287}    % Enter the paper ID from the submission system.
\def\confName{WACV}
\def\confYear{2027}

\newcommand{\rhythmflow}{RhythmFlow\xspace}
\title{RhythmFlow: Adaptive and Uncertainty-Aware Remote Photoplethysmography with Flow Matching} 

\author{Navid Hassan Zadeh\textsuperscript{1,2}\quad Brian MacDonald\textsuperscript{1,2}\quad Thi Kieu Khanh Ho\textsuperscript{1,2}\quad Narges Armanfard\textsuperscript{1,2}\\
\textsuperscript{1}McGill University, Montreal, QC, Canada\\
\textsuperscript{2}Mila - Quebec AI Institute, Montreal, QC, Canada\\
{\tt\small \{navid.hassanzadeh, brian.g.macdonald, thi.k.ho\}@mail.mcgill.ca, narges.armanfard@mcgill.ca}
}

\begin{document}

\AddToShipoutPicture{\ifnum\value{page}=1
  \AtTextUpperLeft{\put(0,\LenToUnit{0.5cm}){\parbox{\textwidth}{\centering\scriptsize
  \copyright~2027 IEEE. Personal use of this material is permitted. Permission from IEEE must be obtained for all other uses, in any current or future media, including reprinting/republishing this material for advertising or promotional purposes, creating new collective works, for resale or redistribution to servers or lists, or reuse of any copyrighted component of this work in other works. 
  Accepted to WACV 2027.}}}\fi}
  
\maketitle

\begin{abstract}
Remote photoplethysmography (rPPG) recovers the blood volume pulse waveform
from subtle colour and motion changes in facial video. Most deep methods
regress a single waveform, yet many waveforms plausibly fit a given video, and
the ground-truth label varies with measurement conditions, subject, and the
body site where it is recorded. A single estimate is pulled toward their average and cannot provide confidence measurements. Recent generative work recovers this diversity, but it generates from hand-crafted facial 
summaries rather than the video itself, discarding the spatial detail that backbones
operating directly on the video exploit. We present \rhythmflow, a conditional flow-matching formulation of rPPG. A periodic-sparse-attention
video backbone transports a Gaussian sample to the pulse waveform, conditioned on two complementary views. The image plane preserves the periphery and motion context, while its UV space provides a pose-invariant facial representation. Since accuracy degrades under unseen capture conditions, we further propose a
label-free test-time adaptation built on the equivariance of heart rate to
temporal resampling. Predictions on rescaled copies of a clip must agree once mapped back, and
their average becomes a pseudo-label. Repeated draws per clip also expose predictive uncertainty, which we calibrate into a per-window band whose width tracks reliability and
flags failing windows. \rhythmflow sets the lowest heart-rate RMSE on four benchmarks and the lowest MAE on three, and leads cross-dataset MAE on all six transfers, where the adaptation reduces error further, by up to 35\%. Sampling the flow takes a few steps, which keeps inference practical, and one step already suffices for heart rate.

\end{abstract}

% BODY
\section{Introduction}
\label{sec:intro}

Remote photoplethysmography (rPPG) aims to extract the blood-volume-pulse (BVP) waveform from subtle colour and motion changes in the skin, captured via facial video~\cite{Verkruysse08, 6619284}. This enables non-contact measurement of heart rate (HR), heart-rate
variability, and respiration from everyday RGB cameras, with applications in
remote healthcare~\cite{mcduff2023camera,reisner2008utility}, driver
monitoring~\cite{8575330}, and face presentation-attack
detection~\cite{liu2016mask}. Over the last decade the field has shifted from hand-crafted
projections~\cite{wang2017} to end-to-end networks, from
CNNs~\cite{chen2018deepphys,yu2019physnet,liu2020mtts} through
transformers~\cite{yu2022physformer,zou2025rhythmformer} to state-space
variants~\cite{yan2025physmamba,zou2024rhythmmamba,wang2025merppg}. Across this trajectory the formulation has stayed the same, that is a deterministic mapping from facial video to a single BVP waveform.

This deterministic paradigm is at odds with the structure of the rPPG
problem. Motion, illumination, skin-tone variation, sensor noise, and
cross-subject differences in BVP morphology mean that many plausible
waveforms correspond to a given video. The ground-truth label is non-unique. Allen~\cite{Allen_2007} shows that pulse timing, amplitude, and shape depend on body site, contact pressure, and thermoregulatory state.
Elgendi~\cite{elgendi2012analysis} documents contour variation across healthy
subjects large enough that canonical landmarks need subject-specific
definitions. The ground-truth waveform is therefore one member of a family of
signals rather than a canonical target, and a deterministic regressor is
pulled toward the family average. Fine detail such as the dicrotic notch and systolic-upstroke
timing, which carries clinical~\cite{elgendi2012analysis} and
biometric~\cite{Sun_2024} value, is averaged away.

Generative formulations instead sample from the conditional distribution of
plausible waveforms and expose uncertainty through the spread of those
samples. They already rival regression in adjacent conditional problems from
super-resolution to speech
enhancement~\cite{saharia2022sr3,tashiro2021csdi,3762387.3762462,karami2025graph,richter2023sgmse}.
In rPPG they remain underexplored. Existing methods refine an
already-extracted signal~\cite{song2021pulsegan,diffphys2024} or denoise
hand-crafted maps of region-averaged
intensities~\cite{qian2025physdiff,lu2021dualgan}.  Neither route sees the spatial detail that video-native rPPG backbones learn
to exploit. The pulse is not distributed evenly across the skin, nor are the
motion and illumination artefacts that corrupt
it~\cite{BOBBIA201982,nowara2021benefit}. Region averaging therefore blends strong and corrupted skin, whereas a model
reading the video can weight each location by its reliability. Moreover, none
of these methods quantifies the predictive uncertainty of its estimate.

The input representation matters too. Image-plane
RGB~\cite{chen2018deepphys,yu2022physformer,zou2025rhythmformer} is not anatomically
stable, so a moving head drags each facial point across the sensor grid and a fixed
pixel stops tracking a fixed location. Cantrill
\textit{et al.}~\cite{cantrill2024uvrppg} remove this by warping each frame onto a
canonical UV layout from a fitted 3D mesh, which holds every facial location at a fixed
coordinate and improves cross-dataset robustness. Yet the UV layout discards the background, neck, and oblique periphery,
regions that share the skin's illumination and motion corruptions and can serve as a noise reference~\cite{nowara2021benefit}. The unwrapping also removes head motion that is itself an observable cue. The two views are thus complementary. Image-plane RGB retains the periphery and the motion context, UV supplies anatomically stable coordinates, and a model consuming both stands to outperform either alone.

Even with a suitable formulation and input, a model trained on one dataset degrades on unseen ones, where lighting, skin
tone, motion, and cameras differ. Test-time adaptation tunes a
source-trained model on unlabelled target data during inference, and has
reached rPPG recently, with supervision meta-learned during
training or drawn from consistency
priors~\cite{lee2020metarppg,li2024bitta,chu2025remember}. We instead exploit an equivariance of the pulse. Heart rate scales exactly with temporal resampling, so predictions on rescaled
copies of a clip must agree once mapped back to the original timebase. Their average over the cleanest windows becomes a pseudo-label for a lightweight adaptation of the video encoder.

Based on these three observations, we propose \rhythmflow, a conditional flow-matching formulation of
rPPG~\cite{lipman2023flowmatching,liu2023rectifiedflow} that learns a velocity
field transporting a Gaussian sample to the clean waveform, conditioned on facial
video. Rather than denoising a hand-crafted MSTmap~\cite{niu2020cvd} as prior
generative rPPG work~\cite{qian2025physdiff} does, \rhythmflow repurposes
RhythmFormer's periodic-sparse-attention backbone~\cite{zou2025rhythmformer} as
the velocity predictor itself. The conditioning reads image-plane RGB and
UV-unwrapped texture jointly. At deployment, the resampling equivariance supplies the
pseudo-labels for a label-free test-time adaptation we call WRAT (Window-Rescaling Adaptation at Test time). The spread of the sampled waveforms yields a calibrated per-window uncertainty
band, and a few forward-Euler steps keep inference on par with deterministic
regressors.

Our main contributions are as follows:
\begin{itemize}[leftmargin=*,noitemsep,topsep=2pt]
    \item To our knowledge, the first video-native flow-matching formulation of rPPG conditioned on paired image-plane and UV video rather than region-averaged maps or extracted signals.
  \item A test-time adaptation built on the equivariance of heart rate to
  temporal resampling, improving cross-dataset transfer without target labels.
  \item A calibrated per-window uncertainty band read from the spread of the
  sampled waveforms, a measure of confidence a deterministic regressor cannot
  offer.
  \item Lowest heart-rate RMSE on four benchmarks and lowest MAE on three, with leading cross-dataset MAE on all six transfers, improved further by the adaptation.
  
  \end{itemize}

\section{Related Work}
\label{sec:related}

\paragraph{rPPG estimation.}
Deep models learn the waveform directly from video and gain robustness to
real-world variation~\cite{mcduff2023camera,liu2023rppgtoolbox}, and have
largely replaced hand-crafted projections such as GREEN~\cite{Verkruysse08}
and POS~\cite{wang2017}. Convolutional designs~\cite{chen2018deepphys,yu2019physnet} gave way to
transformers, with PhysFormer~\cite{yu2022physformer} placing
temporal-difference convolutions~\cite{yu2020autohr,yu2020cdc} inside
attention and RhythmFormer~\cite{zou2025rhythmformer} adding periodic sparse
attention, and to state-space models with linear-time
inference~\cite{yan2025physmamba,zou2024rhythmmamba,wang2025merppg}.
Yet each video maps to exactly one waveform, an output that can neither
reflect the plausible alternatives nor measure its own confidence. Generative
work answers along two routes. PulseGAN~\cite{song2021pulsegan} refines rough
chrominance waveforms adversarially and DiffPhys~\cite{diffphys2024} raises
the SNR of extracted signals with conditional diffusion, so both inherit
whatever the upstream extractor has lost. Dual-GAN~\cite{lu2021dualgan} and PhysDiff~\cite{qian2025physdiff} instead generate
from spatial-temporal maps such as the MSTmap~\cite{niu2020cvd}. These average
intensities over fixed facial regions, which strips the spatial detail video-native
backbones rely on. None of these methods sees the video itself.

\paragraph{Flow matching.}
Flow matching~\cite{lipman2023flowmatching,liu2023rectifiedflow} trains a
velocity field that transports a simple prior to the data along a continuous
interpolation, and the near-straight paths of rectified flow integrate accurately in a few Euler steps where curved diffusion trajectories need
many. PENGUIN~\cite{penguin2026} applies optimal-transport flow matching to
vital-sign reconstruction, but conditions on contact PPG to generate other
signals such as ECG rather than recovering the pulse from facial video. In recent concurrent work, PhysFlow~\cite{luo2026physflow} also applies
flow matching to rPPG, through a frequency-selective wavelet loss and
dual-stream velocity estimation, but its conditioning never reads the
video itself, and the input enters only as a spatially averaged, STMap-style ROI volume and as rough CHROM, POS, and PBV traces. Additionally, it neither quantifies predictive uncertainty nor adapts to a shifted target, the two capabilities our formulation adds alongside conditioning on the video itself through paired image-plane and UV views.

\paragraph{Test-time adaptation.}
Test-time adaptation (TTA) tunes a source-trained model on unlabelled target
data during inference. General-purpose methods minimize prediction entropy through normalization
layers~\cite{wang2021tent}, restrict updates to reliable
samples~\cite{niu2022eata}, or average predictions over augmented views into
pseudo-labels with stochastic restoration~\cite{wang2022cotta}. These assumptions fail in rPPG. Entropy needs a categorical output, not a
regressed waveform, and the sub-pixel pulse survives few
augmentations~\cite{gideon2021way,speth2023sinc}. Suitable supervision has thus been the bottleneck, and each rPPG method constructs its own. An early method meta-learned its adaptation signal~\cite{lee2020metarppg}. Recent fully test-time methods draw self-supervision from spatial-temporal consistency priors~\cite{li2024bitta} or sustain it under continually shifting targets~\cite{chu2025remember}, both rooted in invariance. We instead supervise adaptation with an equivariance. Heart rate scales exactly and invertibly with temporal resampling. This is a relation rPPG has used only at
training time, for contrastive objectives~\cite{gideon2021way,yang2023simper}
or widening the heart-rate range~\cite{zou2025rhythmformer}. To our knowledge,
we are the first to turn it into test-time supervision.

\paragraph{Predictive uncertainty.}
A generative model produces many waveforms per input, but existing rPPG work
uses this spread only to choose one output. PhysDiff~\cite{qian2025physdiff}
keeps its most spectrally stable hypothesis and discards the rest. Reading samples as a cloud has been explored in adjacent settings, for
contact PPG~\cite{belhasin2025uncertainty} and for per-pixel confidence intervals in image-to-image diffusion~\cite{horwitz2022conffusion},
though with different inputs and goals. We instead keep the full cloud and shape it into a band whose width tracks where the hypotheses disagree, calibrated on held-out data to a target coverage by split conformal prediction~\cite{angelopoulos2021gentle}. An extended discussion of related work is in \suppref{sec:supp_related}.

\section{Method}
\label{sec:method}
\label{sec:inputs}
\begin{figure*}[t]
  \centering
  \includegraphics[width=\linewidth]{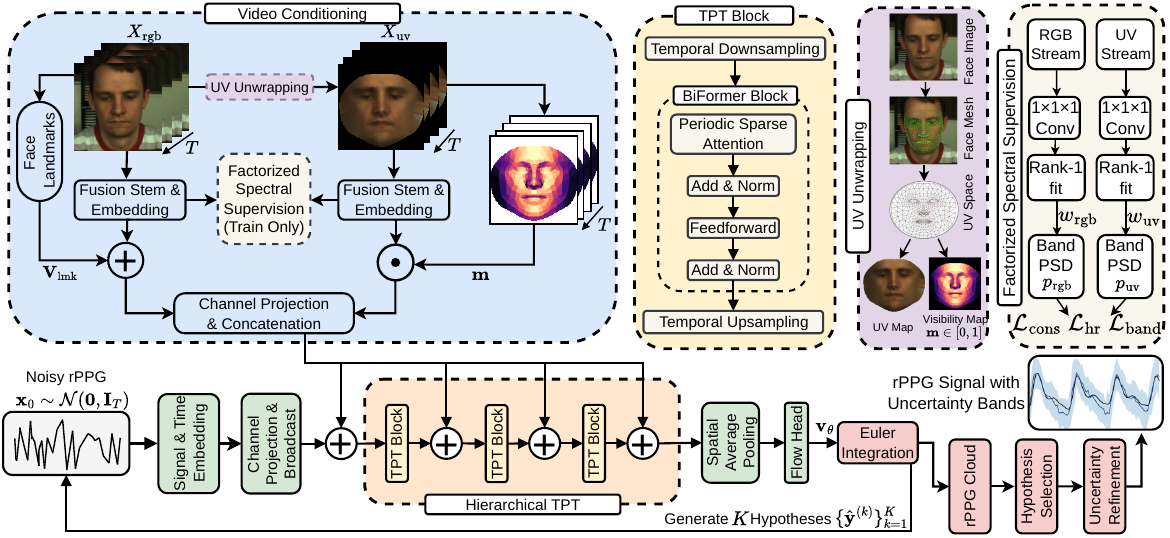}
% \vspace{-0.5em}
\caption{\textbf{\rhythmflow overview.} The two views pass through separate
stems, UV tokens gated by visibility and RGB tokens carrying a landmark
injection, and fuse into the conditioning. A signal stream built from
$\mathbf{x}_0$ and $t$ receives it at four injections, and the backbone
outputs $\mathbf{v}_\theta$, integrated in a few Euler steps. At inference
$K$ draws form a cloud turned into a centre and a calibrated band.}

  \label{fig:arch}
\end{figure*}

\rhythmflow\ recovers the BVP waveform by integrating a learned velocity field
that transports a Gaussian sample to the clean signal, conditioned on facial
video. The conditioning reads two complementary three-channel views of the clip, the
image plane $X_{\mathrm{rgb}}\in\mathbb{R}^{T\times 3\times H\times W}$ over $T$
frames at resolution $H\times W$, and its UV unwrapping $X_{\mathrm{uv}}$ of the
same shape. In the UV view each frame is warped onto a fixed front-facing
template from $468$ MediaPipe landmarks~\cite{mediapipe} fitted per frame, so a template position always tracks the same facial point and rigid head motion is
cancelled before any feature is learned~\cite{cantrill2024uvrppg}. We write
$X=(X_{\mathrm{rgb}},X_{\mathrm{uv}})$. The template spans only the region its landmarks enclose and fills
camera-averted or mistracked positions from unreliable pixels. We therefore
attach a visibility map $\mathbf{m}\in[0,1]^{T\times H\times W}$, aligned
one-to-one with $X_{\mathrm{uv}}$, which rates how directly each position's
underlying surface faces the camera. Unlike the hard visibility threshold of
Cantrill~\etal~\cite{cantrill2024uvrppg}, we keep $\mathbf{m}$ continuous and
let a learnable gate down-weight UV tokens by visibility. A fixed threshold discards partially visible regions that may still carry pulse, and its value is arbitrary, so a learnable gate lets the data decide how much to trust each position. As \cref{fig:arch} shows, \rhythmflow\ has four components. A video
conditioning module passes the views through separate stems and fuses them in
token space. A signal stream carries the noisy sample and flow time. The Temporal Pyramid Transformer (TPT)
backbone, RhythmFormer's periodic sparse
attention~\cite{zou2025rhythmformer} repurposed from deterministic regression,
predicts the velocity. An inference stage integrates it and turns repeated
draws into a calibrated band (\cref{sec:uq}).

\subsection{Conditional Flow Matching for rPPG}
\label{sec:fm}
Let $X$ be the facial clip and $\mathbf{y}\in\mathbb{R}^{T}$ the $z$-scored
ground-truth BVP over its $T$ frames. We learn a time-dependent velocity field $\mathbf{v}_\theta$ whose induced
flow transports a Gaussian prior to the conditional waveform distribution
$p(\mathbf{y}\mid X)$. Following the rectified-flow
construction~\cite{lipman2023flowmatching,liu2023rectifiedflow}, we define
$\mathbf{x}_t\in\mathbb{R}^{T}$ as a point on the straight-line interpolant
between a noise sample and the waveform,
\begin{equation}
  \mathbf{x}_t = (1-t)\,\mathbf{x}_0 + t\,\mathbf{y},
  \quad \mathbf{x}_0\sim\mathcal{N}(\mathbf{0},\mathbf{I}_T)
  \label{eq:interp}
\end{equation}
with $\mathbf{I}_T$ the $T{\times}T$ identity and $t\in[0,1]$ drawn uniformly at
training. Along this path the instantaneous velocity is the constant
displacement $\mathbf{y}-\mathbf{x}_0$, so we regress onto it,
\begin{equation}
  \mathcal{L}_{\mathrm{FM}}(\theta)=
  \mathbb{E}_{(X,\mathbf{y}),\,\mathbf{x}_0,\,t}\,
  \big\lVert\, \mathbf{v}_\theta(X,\mathbf{x}_t,t) - (\mathbf{y} - \mathbf{x}_0)\,\big\rVert_2^2
  \label{eq:fmloss}
\end{equation}
This per-example objective shares the gradient of the full objective that
learns the waveform distribution~\cite{lipman2023flowmatching}. At inference we draw
$\mathbf{x}_0\sim\mathcal{N}(\mathbf{0},\mathbf{I}_T)$ and integrate the field
with $N$ forward-Euler steps,
\begin{equation}
  \mathbf{x}_{t+\Delta t}=\mathbf{x}_t+\mathbf{v}_\theta(X,\mathbf{x}_t,t)\,\Delta t,
  \qquad \Delta t = 1/N
  \label{eq:euler}
\end{equation}

The conditional paths are straight lines, which encourages nearly straight
learned trajectories that forward-Euler can trace in fewer steps than
diffusion's curved paths~\cite{lipman2023flowmatching,liu2023rectifiedflow}. We fix $N{=}4$ as a trade-off between waveform fidelity and sampling cost.

\subsection{Velocity network}
\label{sec:vp}
\label{sec:wloss}
\noindent\textbf{Video Conditioning.}
Each view is embedded by its own RhythmFormer fusion
stem~\cite{zou2025rhythmformer} that maps the $T$ frames and their temporal
differences to $64$-channel tokens of shape $[\,B,64,T,h,w\,]$, with $B$ the
batch and $h{\times}w$ the grid after downsampling $H{\times}W$. The UV tokens
are multiplied elementwise by the visibility gate
$g=\operatorname{sigmoid}(a\,\mathbf{m}+b)$,
with $a,b$ learned scalars and $\mathbf{m}$ pooled to
$h{\times}w$. The landmarks fitted for
the UV warp also serve the RGB stream. Each landmark carries a learned identity embedding, projected by a small MLP, scattered onto the token grid
at its image position, and averaged per cell. A zero-initialised gate adds
the result to the RGB tokens. This attaches an anatomical address to the
moving image plane, a soft version of the correspondence UV has by
construction. The two streams are then projected and concatenated for injection. Layer dimensions are in \suppref{sec:supp_impl}.

\smallskip\noindent\textbf{Signal Stream and Backbone.}
The network input is built from the pair $(\mathbf{x}_t,t)$. The flow time
$t$ is embedded sinusoidally, $\mathbf{x}_t$ through a Conv1d, and their sum
is broadcast over the spatial grid to form the signal stream the backbone
processes. The fused video features are injected into this stream at four depths, once
before the first stage and once after each of the three backbone stages, each
through its own zero-initialised $1{\times}1{\times}1$ Conv3d. Conditioning
every stage this way avoids diluting a single early injection. The signal
stream then runs through RhythmFormer's TPT,
whose three stages coarsen the temporal scale and apply RhythmFormer's periodic sparse attention. A spatial average pool and a $1$D
convolution collapse the features to the velocity
$\mathbf{v}_\theta(X,\mathbf{x}_t,t)\in\mathbb{R}^{T}$. The output head and all four injection convolutions are zero-initialised, so
the network starts at zero velocity and the conditioning grows in from zero,
which stabilises early training~\cite{peebles2023dit,zhang2023controlnet}.

\smallskip\noindent\textbf{Factorized Spectral Supervision (FSS).}
\Cref{eq:fmloss} reaches the conditioning streams only through the backbone, a
long and indirect gradient path. We therefore add a direct pulse-specific
signal on each stream that does not constrain the generated waveform.
FactorizePhys~\cite{joshi2024factorizephys} factorizes voxel embeddings at
rank one inside its forward pass, since a single cardiac source underlies
all facial regions. We repurpose this factorization as a supervised read-out
that never re-enters the features. For each stream
$s\in\{\mathrm{rgb},\mathrm{uv}\}$, a lightweight conv head reads
the tokens entering the fusion and flattens them to
$V_s\in\mathbb{R}^{T\times M}$ with $M{=}64\,h\,w$ voxels. The matrix is centred
over time and scaled to unit energy. A rank-1 fit $V_s\approx\mathbf{w}_s\mathbf{h}_s^{\top}$ is then solved by
power iteration. Since backpropagating through the full iteration is unstable
and costly, gradients flow through the final step
only~\cite{geng2021hamburger}. The
unit-norm factor $\mathbf{w}_s\in\mathbb{R}^{T}$ is the strongest temporal
fluctuation the stream's voxels share, which the losses below anchor to the
pulse. Each stream has its own head.

We supervise the factors only in the frequency domain. Let $p_s$ be the periodogram of $\mathbf{w}_s$ restricted to the cardiac band $\Omega$
and normalised to sum to one over $\Omega$, and $\tilde{p}_s$ the same
periodogram normalised over all frequencies, so that
$\sum_{f\in\Omega}\tilde{p}_s(f)$ is the fraction of power inside the band. The two input
views observe the same heart, so their factors should agree on the pulse
spectrum. The consistency loss
$\mathcal{L}_{\mathrm{cons}}=1-\cos(p_{\mathrm{rgb}},p_{\mathrm{uv}})$
rewards this agreement, with $\cos$ the cosine similarity of the two band
spectra. However, this agreement alone could settle on shared nuisance such as motion and
flicker, since UV is a warp of the image plane. The rate loss $\mathcal{L}_{\mathrm{hr}}^{s}$ therefore treats the rate as
a classification over the band bins and applies cross-entropy against the
bin of the ground-truth rate. The CE ignores out-of-band power, so a
label-free prior following SiNC~\cite{speth2023sinc} closes this gap. The band loss
$\mathcal{L}_{\mathrm{band}}^{s}=1-\sum_{f\in\Omega}\tilde{p}_s(f)$
penalises power outside the band. We refer to the rate and band terms together as the spectral
loss
$\mathcal{L}_{\mathrm{spec}}^{s}=\lambda_{\mathrm{hr}}\,\mathcal{L}_{\mathrm{hr}}^{s}
+\lambda_{\mathrm{band}}\,\mathcal{L}_{\mathrm{band}}^{s}$. The full objective uses $\lambda_{\mathrm{cons}}=0.05$ and
$\lambda_{\mathrm{hr}}=\lambda_{\mathrm{band}}=0.02$,

\begin{equation}
\mathcal{L}=\mathcal{L}_{\mathrm{FM}}
+\lambda_{\mathrm{cons}}\,\mathcal{L}_{\mathrm{cons}}
+\sum_{s}\mathcal{L}_{\mathrm{spec}}^{s}
\label{eq:objective}
\end{equation}

\smallskip\noindent\textbf{Training and Inference.}
We train on $T{=}160$-frame clips with \cref{eq:objective}. Training uses the
HR-aware resampling and flip augmentations of prior video rPPG
work~\cite{zou2025rhythmformer,yu2022physformer}, applied jointly to both
views and the visibility map so they stay aligned. At inference we draw
$\mathbf{x}_0\sim\mathcal{N}(\mathbf{0},\mathbf{I}_T)$, integrate
\cref{eq:euler}, and $z$-score the result. $K$ independent draws form a cloud of candidate waveforms per clip.
The conditioning encoder does not depend on $(\mathbf{x}_t,t)$, so it runs once per
clip and is shared across all steps and draws.

\subsection{WRAT: TTA by resampling equivariance}
\label{sec:tta}
On an unlabelled target domain we cannot correct the model directly, so we
build the missing supervision from an exact property of the pulse. Resampling
a clip in time by a factor $r$ multiplies its pulse frequency by exactly $r$,
and the map is invertible, so a correct rPPG estimator is \emph{equivariant}
to it. We turn this into a test-time signal we call WRAT
(Window-Rescaling Adaptation at Test time). From each target subject's
contiguous video we carve windows longer than the model's $T$ frames, so
speed-ups have the source frames they consume, and rank them by the spectral
SNR of the frozen model's own prediction. For each window we run the frozen
model on several rescaled copies, map each prediction back to the original
timebase, align polarities, and average into an ensemble $\bar{\mathbf{y}}$. A genuine
pulse transforms with $r$ and survives the mean, while errors that fail to
transform decorrelate and cancel. The band-passed, detrended $\bar{\mathbf{y}}$ of the cleanest windows then becomes a pseudo-label. This restricts supervision to reliable samples, as in EATA~\cite{niu2022eata}. We minimise \cref{eq:objective} with $\bar{\mathbf{y}}$ in place of
$\mathbf{y}$, so the FSS terms carry over without ground truth. Only the fusion stems'
normalization layers adapt, while the backbone, injections, and flow head
stay frozen. Each step stochastically restores a small fraction of adapted weights to
their source values~\cite{wang2022cotta}. As a label-free check, the
cross-view agreement $\cos(p_{\mathrm{rgb}},p_{\mathrm{uv}})$ of
\cref{sec:wloss} is re-measured on the adaptation windows after each pass,
and a drop beyond a small margin reverts the model to the source
weights.

\subsection{Uncertainty-aware inference}
\label{sec:uq}
The $K$ draws of \cref{sec:vp} form a cloud
$\hat{Y}=[\hat{y}^{(1)},\dots,\hat{y}^{(K)}]$ that approximates the model's
conditional waveform distribution. We turn it into a calibrated band in three
steps. We select a centre draw, indexed $k^\star$, read an adaptive width $\sigma(\tau)$ off the cloud, with $\tau=1,\dots,T$
indexing frames, and calibrate a radius $q$ so the band
$\hat{y}^{(k^\star)}_\tau\pm q\,\sigma(\tau)$
reaches a target coverage.

\smallskip\noindent\textbf{Centre and Width.}
Following PhysDiff~\cite{qian2025physdiff}, the centre
is picked as the most spectrally self-consistent draw. A clean pulse holds a nearly constant frequency over such a short window, so we split each draw into sub-windows and keep the one whose consecutive band spectra drift least as the centre $\hat{y}^{(k^\star)}$. The width $\sigma(\tau)$ is the pointwise spread of the cloud. Stack the draws
as the rows of $\hat{Y}\in\mathbb{R}^{K\times T}$ and let $\tilde{Y}$ be its centred version, where each column has its mean over the draws removed. The SVD
\begin{equation}
  \tilde{Y}\;=\;U\,\mathrm{diag}(s_1,\dots,s_R)\,\Phi^{\top}
  \label{eq:svd}
\end{equation}
yields orthonormal temporal modes $\phi_i$, the columns of
$\Phi\in\mathbb{R}^{T\times R}$, with $R=\min(K,T)$. With modal variances
$\lambda_i=s_i^2/K$, the pointwise variance of the cloud decomposes exactly
as $\mathrm{Var}(\tau)=\sum_i\lambda_i\,\phi_i(\tau)^2$. With only $K$ draws the
trailing modes are dominated by sampling noise, so we keep the leading $J$
terms pointwise and spread the residual variance evenly over time,
\begin{equation}
        \sigma^2(\tau)\;=\;\sum_{i\le J}\lambda_i\,\phi_i(\tau)^2
  \;+\;\frac{1}{T}\sum_{i>J}\lambda_i
  \label{eq:scale}
\end{equation}
The first term widens where the draws disagree, and the floor
absorbs what $K$ samples cannot resolve. With $K{=}10$ draws we keep the leading $J{=}7$ modes and floor the rest.

\smallskip\noindent\textbf{Conformal Calibration.}
$\sigma(\tau)$ fixes the band's shape and the radius $q$ its overall width. We
fit $q$ on $n$ held-out windows. For window $i$ we measure the truth's
deviation from the centre in units of the local width,
$\rho_i(\tau)=|y_{i,\tau}-\hat{y}^{(k^\star)}_{i,\tau}|/\sigma_i(\tau)$, so the
truth at frame $\tau$ lies inside the band exactly when $\rho_i(\tau)\le q$. We set
\begin{equation}
    R_i=\hat{Q}_{1-\beta}\big(\{\rho_i(\tau)\}_{\tau}\big),
  \qquad
  q=\hat{Q}_{\ell}\big(\{R_i\}_{i=1}^{n}\big),
  \label{eq:q}
\end{equation}
with $\hat{Q}_p$ the empirical $p$-quantile and $\ell$ slightly above
$1-\alpha$, adjusted so the guarantee holds exactly. $R_i$ is the radius covering a $1-\beta$ fraction of window $i$, and $q$ a
radius sufficing for $1-\alpha$ of the calibration windows. For a new window drawn from the same distribution, the band then covers at
least a $1-\beta$ fraction of its frames with probability at least
$1-\alpha$. We use $\alpha=\beta=0.1$.

\begin{table*}[t]
\centering
\footnotesize
\setlength{\tabcolsep}{3pt}
\renewcommand{\arraystretch}{0.92}
\begin{tabular}{@{}l l ccc ccc ccc ccc@{}}
\toprule
\multirow{2}{*}{Method} & \multirow{2}{*}{Venue} &
\multicolumn{3}{c}{UBFC-rPPG} & \multicolumn{3}{c}{PURE} &
\multicolumn{3}{c}{MMPD} & \multicolumn{3}{c}{iBVP} \\
\cmidrule(lr){3-5}\cmidrule(lr){6-8}\cmidrule(lr){9-11}\cmidrule(lr){12-14}
 & & MAE$\downarrow$ & RMSE$\downarrow$ & $\rho_{\mathrm{HR}}\uparrow$
   & MAE$\downarrow$ & RMSE$\downarrow$ & $\rho_{\mathrm{HR}}\uparrow$
   & MAE$\downarrow$ & RMSE$\downarrow$ & $\rho_{\mathrm{HR}}\uparrow$
   & MAE$\downarrow$ & RMSE$\downarrow$ & $\rho_{\mathrm{HR}}\uparrow$ \\
\midrule
\multicolumn{14}{@{}l}{\textit{Traditional / hand-crafted}}\\
GREEN\,\cite{Verkruysse08}  & Opt.\ Express'08 & 19.73 & 31.00 & 0.37 & 10.09 & 23.85 & 0.34 & 21.68 & 27.69 & -0.01 & 11.84 & 15.85 & 0.15 \\
POS\,\cite{wang2017}            & IEEE TBME'17     & 4.08  & 7.72  & 0.92 & 3.67  & 11.82 & 0.88 & 12.36 & 17.71 & 0.18 & 3.51 & 6.98 & 0.71 \\
\midrule
\multicolumn{14}{@{}l}{\textit{Deep Learning}}\\
PhysNet\,\cite{yu2019physnet}                & BMVC'19    & 2.95 & 3.67 & 0.97 & 2.10 & 2.60 & \underline{0.99} & 4.80 & 11.80 & 0.60 & 1.18 & \underline{2.10} & \underline{0.98} \\
PhysFormer\,\cite{yu2022physformer}          & CVPR'22    & 0.50 & 0.71 & \underline{0.99} & 1.10 & 1.75 & \underline{0.99} & 11.99 & 18.41 & 0.18 & 1.96 & 4.22 & 0.91 \\
EfficientPhys\,\cite{efficientphys}   & WACV'23    & -- & -- & -- & 4.75 & 9.39 & \underline{0.99} & 13.47 & 21.32 & 0.21 & 2.74 & 6.28 & 0.81 \\
PhysMamba\,\cite{yan2025physmamba} & ICANN'25 & 0.45 & 0.76 & \underline{0.99} & 0.24 & 0.36 & \underline{0.99} & \underline{2.84} & \underline{6.41} & \underline{0.88} & -- & -- & -- \\
FactorizePhys\,\cite{joshi2024factorizephys} & NeurIPS'24 & 2.84 & 5.87 & 0.88 & 0.49 & 1.21 & \textbf{1.00} & -- & -- & -- & \underline{1.13} & 2.42 & 0.97 \\
RhythmMamba\,\cite{zou2024rhythmmamba}       & AAAI'25    & 0.50 & 0.75 & \underline{0.99} & 0.23 & \underline{0.34} & \underline{0.99} & 3.16 & 7.27 & 0.84 & -- & -- & -- \\
RhythmFormer\,\cite{zou2025rhythmformer}     & Pattern Rec.'25 & 0.50 & 0.78 & \underline{0.99} & 0.27 & 0.47 & \underline{0.99} & 3.07 & 6.81 & 0.86 & -- & -- & -- \\
PhysDiff\,\cite{qian2025physdiff} & AAAI'25 & 0.33 & 0.57 & \textbf{1.00} & 0.29 & 0.54 & \textbf{1.00} & 7.17 & 9.63 & 0.78 & -- & -- & -- \\
PhysLLM\,\cite{xie2026physllm}               & ICLR'26    & 0.21 & 0.57 & \underline{0.99} & 0.17 & 0.35 & \underline{0.99} & 4.36 & 10.76 & 0.65 & -- & -- & -- \\
PHASE-Net\,\cite{zhao2026phase}           & CVPR'26    & 0.15 & 0.53 & \underline{0.99} & \underline{0.14} & 0.35 & \underline{0.99} & 4.78 & 8.22 & 0.71 & -- & -- & -- \\
PhysFlow\,\cite{luo2026physflow}           & ICMR'26    & \textbf{0.08} & \underline{0.41} & \textbf{1.00} & 0.26 & 0.73 & \textbf{1.00} & -- & -- & -- & -- & -- & -- \\
\midrule
\textbf{\rhythmflow (Ours)} & -- & \underline{0.14} & \textbf{0.28} & \textbf{1.00}
                                 & \textbf{0.07} & \textbf{0.14} & \textbf{1.00}
                                 & \textbf{2.25} & \textbf{5.59} & \textbf{0.91}
                                 & \textbf{0.47} & \textbf{1.32} & \textbf{0.99} \\
\bottomrule
\end{tabular}
\caption{\textbf{Intra-dataset HR estimation.} Baseline results as
published. 
``--'' = not reported. \textbf{Bold} = best, \underline{underline} =
second best per column.}
\label{tab:intra}
\end{table*}
\begin{table*}[t]
\centering
\scriptsize
\setlength{\tabcolsep}{2.5pt}
% \resizebox{\textwidth}{!}{%
\begin{tabular}{@{}l ccc ccc ccc ccc ccc ccc@{}}
\toprule
\multirow{2}{*}{Method} &
\multicolumn{3}{c}{PURE\,$\rightarrow$\,UBFC} &
\multicolumn{3}{c}{UBFC\,$\rightarrow$\,PURE} &
\multicolumn{3}{c}{PURE\,$\rightarrow$\,MMPD} &
\multicolumn{3}{c}{UBFC\,$\rightarrow$\,MMPD} &
\multicolumn{3}{c}{PURE\,$\rightarrow$\,iBVP} &
\multicolumn{3}{c}{UBFC\,$\rightarrow$\,iBVP} \\
\cmidrule(lr){2-4}\cmidrule(lr){5-7}\cmidrule(lr){8-10}\cmidrule(lr){11-13}\cmidrule(lr){14-16}\cmidrule(lr){17-19}
 & MAE$\downarrow$ & RMSE$\downarrow$ & $\rho\uparrow$
 & MAE$\downarrow$ & RMSE$\downarrow$ & $\rho\uparrow$
 & MAE$\downarrow$ & RMSE$\downarrow$ & $\rho\uparrow$
 & MAE$\downarrow$ & RMSE$\downarrow$ & $\rho\uparrow$
 & MAE$\downarrow$ & RMSE$\downarrow$ & $\rho\uparrow$
 & MAE$\downarrow$ & RMSE$\downarrow$ & $\rho\uparrow$  \\
\midrule
PhysNet\,\cite{yu2019physnet}            & 0.98 & 2.48 & \underline{0.99} & 8.06 & 19.71 & 0.61 & 13.22 & 19.61 & 0.23 & 10.24 & 16.54 & 0.29 & 1.63 & 3.77 & 0.92 & 3.18 & 7.65 & 0.70 \\
TS-CAN\,\cite{liu2020mtts}               & 1.30 & 2.87 & \underline{0.99} & 3.69 & 13.80 & 0.82 & 13.94 & 21.61 & 0.20 & 14.01 & 21.04 & 0.24 & --   & --    & --   & --   & --    & --   \\
DeepPhys\,\cite{chen2018deepphys}        & 1.21 & 2.90 & \underline{0.99} & 5.54 & 18.51 & 0.66 & 16.92 & 24.61 & 0.05 & 17.50 & 25.00 & 0.05 & -- & -- & -- & -- & -- & -- \\
PhysFormer\,\cite{yu2022physformer}      & 1.44 & 3.77 & 0.98 & 12.92 & 24.36 & 0.47 & 14.57 & 20.71 & 0.15 & 12.10 & 17.79 & 0.17 & 2.50 & 7.09  & 0.79 & 7.86 & 17.13 & 0.38 \\
EfficientPhys\,\cite{efficientphys}      & 2.13 & 3.00 & \underline{0.99} & 5.47 & 17.04 & 0.71 & 14.03 & 21.62 & 0.17 & 13.78 & 22.25 & 0.09 & 3.80 & 14.82 & 0.56 & 2.74 & 7.07  & 0.74 \\
RhythmFormer\,\cite{zou2025rhythmformer} & 0.89 & 1.83 & \underline{0.99} & 0.97 & 3.36 & \underline{0.99} & 8.98 & 14.85 & \textbf{0.51} & 9.08 & 15.07 & \underline{0.53} & -- & -- & -- & -- & -- & -- \\
RhythmMamba\,\cite{zou2024rhythmmamba}   & 0.95 & 1.83 & \underline{0.99} & 1.98 & 6.51 & 0.96 & 10.44 & 16.70 & 0.36 & 10.63 & 17.14 & 0.34 & --   & --    & --   & --   & --    & --   \\

FactorizePhys\,\cite{joshi2024factorizephys} & 1.04 & 2.44 & \underline{0.99} & 0.48 & 1.39 & \textbf{1.00} & -- & -- & -- & -- & -- & -- & 1.66 & \textbf{3.55} & 0.93 & 1.74 & 4.39 & 0.90 \\
PhysDiff\,\cite{qian2025physdiff} & 0.52 & 0.84 & \textbf{1.00} & 3.30 & 6.89 & 0.96 & --    & --    & --   & --    & --    & --   & --   & --    & --   & --   & --    & --   \\
PhysFlow\,\cite{luo2026physflow} & 0.54 & 2.31 & \underline{0.99} & 0.61 & 1.55 & \textbf{1.00} & -- & -- & -- & -- & -- & -- & -- & -- & -- & -- & -- & -- \\
\midrule

\textbf{\rhythmflow (Ours)}              & \underline{0.46} & \underline{0.59} & \textbf{1.00} & \underline{0.31} & \underline{0.52} & \textbf{1.00} & \underline{8.84} & \underline{14.15} & 0.48 & \underline{8.76} & \underline{14.67} & 0.40 & \underline{1.61} & 3.83 & \underline{0.96} & \underline{1.54} & \underline{3.21} & \underline{0.92} \\
\textbf{\rhythmflow + WRAT (Ours)}              & \textbf{0.30} & \textbf{0.38} & \textbf{1.00} & \textbf{0.25} & \textbf{0.42} & \textbf{1.00} & \textbf{7.54} & \textbf{13.02} & \underline{0.49} & \textbf{7.50} & \textbf{13.57} & \textbf{0.55} & \textbf{1.55} & \underline{3.68} & \textbf{0.97} & \textbf{1.44} & \textbf{3.07} & \textbf{0.93} \\
\bottomrule
\end{tabular}
% }
\caption{\textbf{Cross-dataset HR estimation}, trained on the left dataset,
tested on the right. $\rho$ is $\rho_{\mathrm{HR}}$ of \cref{sec:exp-impl},
baselines as published. +WRAT applies our adaptation of \cref{sec:tta}. 
% Sources in Sec.~\ref{sec:supp_sources} of the supplementary material.
}
\label{tab:cross}
\end{table*}

\section{Experiments}
\label{sec:exp}

\subsection{Datasets}
\label{sec:exp-data}
We evaluate on four public rPPG datasets spanning stationary capture,
controlled motion, and real-world variation, with subject-disjoint
train/test splits. \textbf{UBFC-rPPG}~\cite{BOBBIA201982} has 42
stationary recordings, one per subject, under controlled indoor light. Following prior work~\cite{zou2025rhythmformer}, the first 30 subjects train and the last 12 test.
\textbf{PURE}~\cite{6926392} has 60 recordings from 10 subjects over six
head-motion tasks each. Following prior work~\cite{liu2023rppgtoolbox},
subjects 1--6 train and 7--10 test. \textbf{iBVP}~\cite{joshi2024ibvp,s23198244} is an RGB--thermal set. We use the RGB videos with the 70/30 subject-wise split of
FactorizePhys~\cite{joshi2024factorizephys} and drop frames below its ground-truth
quality threshold. \textbf{MMPD}~\cite{10340857}, the principal motion- and
tone-diverse benchmark, has 660 mobile-phone clips from 33 subjects over four
motions and four lighting conditions. We use
the full set under the toolbox's sequential 70/10/20 split, shared with
RhythmFormer~\cite{zou2025rhythmformer}. Cross-dataset evaluation
(\cref{sec:exp-cross}) instead trains on the full source dataset and tests on
the full target.

\subsection{Implementation and evaluation}
\label{sec:exp-impl}
Following the rPPG-Toolbox pipeline~\cite{liu2023rppgtoolbox}, faces are
cropped to $128{\times}128$ and cut into $T{=}160$-frame clips, with the UV
texture unwrapped from MediaPipe~\cite{mediapipe} landmarks per frame. Heart rate is the FFT peak over 0.5--3\,Hz, and we report HR-level MAE, RMSE,
MAPE, and correlation $\rho_{\mathrm{HR}}$, alongside signal-level
SNR, MACC, and waveform correlation $\rho_{\mathrm{sig}}$. We train once for
$200$ epochs using AdamW ($\mathrm{lr}{=}1{\times}10^{-3}$) on one RTX A5500.
At inference we integrate $N=4$ Euler steps and average all HR- and signal-level metrics over $K=10$ independent draws per clip, with $N$ ablated in \cref{sec:exp-steps}. The conformal radius $q$ is calibrated with labels from a random third of the test set subjects, with coverage assessed on the held-out subjects. Code will be released at {\small \url{https://github.com/Armanfard-Lab/RhythmFlow}}.

\subsection{Intra-dataset results}
\label{sec:exp-intra}
\Cref{tab:intra} reports intra-dataset HR estimation against hand-crafted,
deterministic, and generative baselines. \rhythmflow obtains the best RMSE
on all four datasets and the best MAE on three, with the largest
margins on iBVP and MMPD, the two hardest benchmarks. Our ablations trace
these margins to the dual-view input and the flow formulation
(\cref{sec:exp-modality,sec:exp-fmvsreg}). Prior generative rPPG, which
generates from region-averaged maps rather than video, trails far behind on
MMPD, where our margin over the best deterministic baseline is also large
(2.25 vs.\ 2.84 MAE). On the near-saturated UBFC-rPPG and PURE, \rhythmflow leads PURE and, on UBFC-rPPG, sets the best RMSE with the second-best MAE.

\subsection{Cross-dataset generalisation}
\label{sec:exp-cross}
\Cref{tab:cross} evaluates transfer under two settings. The \rhythmflow row
applies the model trained on the left dataset to the target directly, and
the +WRAT row first adapts it once on the unlabelled target test videos
(\cref{sec:tta}). Neither setting sees a target label. The direct model
matches or improves on the best baseline's MAE on all six transfers, while
no baseline stays competitive across them. WRAT then improves MAE and RMSE on all six
transfers.

\begin{figure*}[t]
  \centering
  \begin{subfigure}{0.32\linewidth}
    \includegraphics[width=\linewidth]{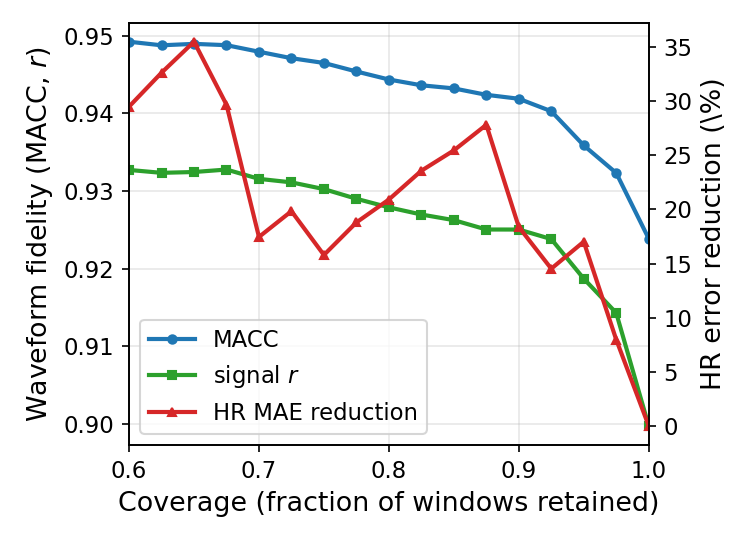}
    \caption{UBFC-rPPG}
    \label{fig:sel-ubfc}
    \vspace{-0.5em}
  \end{subfigure}
  \hfill
  \begin{subfigure}{0.32\linewidth}
    \includegraphics[width=\linewidth]{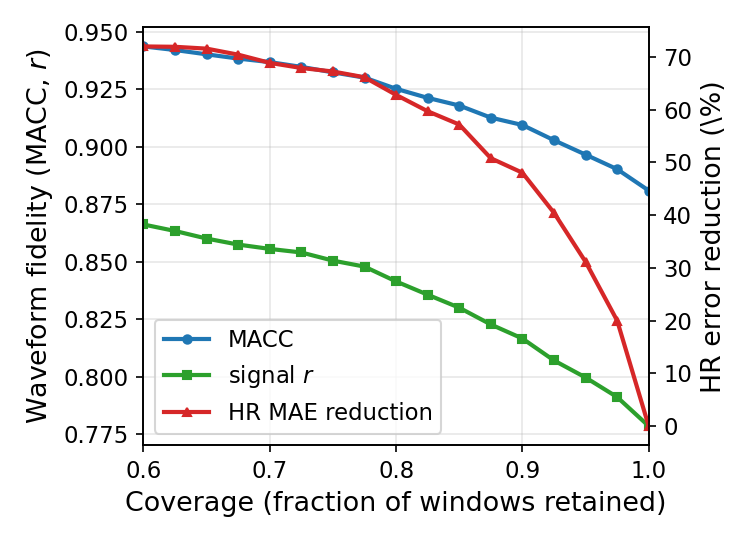}
    \caption{iBVP}
    \label{fig:sel-ibvp}
    \vspace{-0.5em}
  \end{subfigure}
  \hfill
  \begin{subfigure}{0.32\linewidth}
    \includegraphics[width=\linewidth]{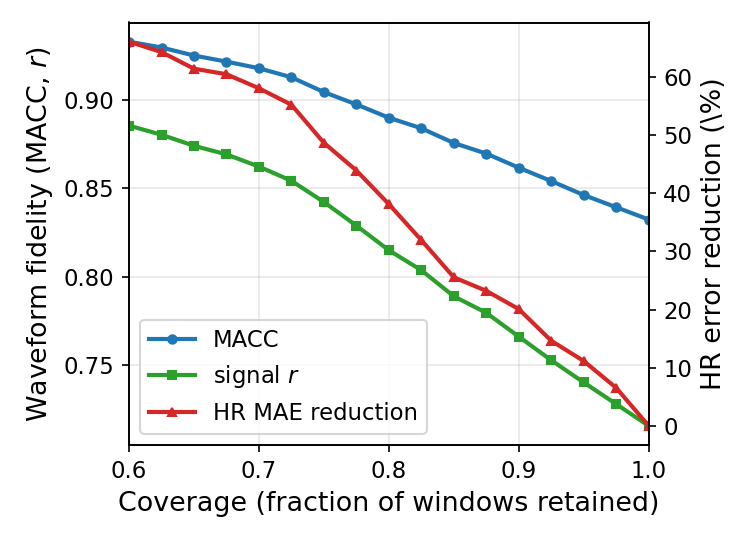}
    \caption{MMPD}
    \label{fig:sel-mmpd}
    \vspace{-0.5em}
  \end{subfigure}
  \caption{Selective prediction by band width: Retaining only the
  most-confident windows (smaller retained fraction) improves waveform
  fidelity (MACC, signal $r$) and lowers HR error across datasets.}
  \label{fig:selective}
\end{figure*}

\begin{figure}[t]
  \centering
  \vspace{-1em}
  \begin{subfigure}{\linewidth}
    \includegraphics[width=\linewidth]{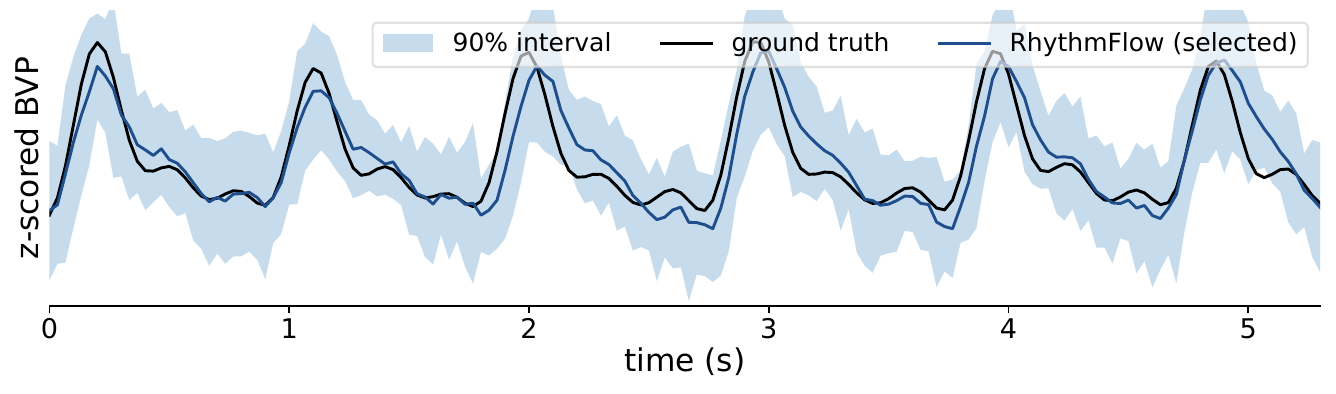}
    \label{fig:band-ibvp}
  \end{subfigure}
  \vspace{-2em}
  \begin{subfigure}{\linewidth}
    \includegraphics[width=\linewidth]{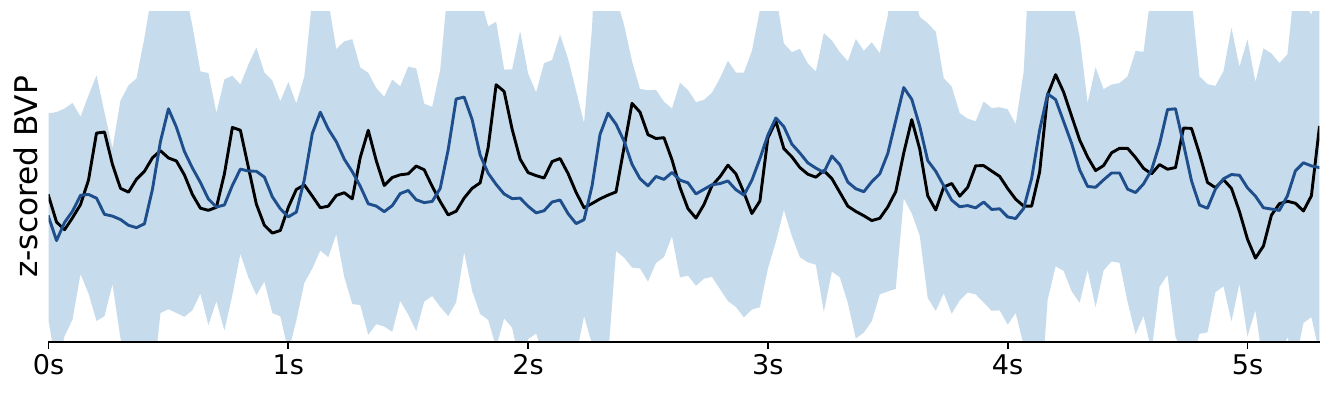}
    \label{fig:band-mmpd}
  \end{subfigure}
  % \vspace{-0.5em}
  \caption{Calibrated $90\%$ predictive bands on two test windows. The top
  is a sample from iBVP and the bottom from MMPD.}
  \label{fig:bands}
\end{figure}

\subsection{Uncertainty evaluation}
\label{sec:exp-uncertainty}
A band is useful only if it is wide where the prediction is wrong, so we
treat each window's calibrated band width as a confidence score. Failure
detection asks how well the width separates failure windows (HR error
$>5$\,bpm) from the rest, scored by AUROC. $\Delta$MAE@80\% is the relative
drop in HR error after discarding the least-confident $20\%$. Both are
computed at the window level, unlike the video-level protocol of
\cref{tab:intra,tab:cross}. In \cref{tab:uncertainty} the width detects
failures at AUROC $0.84$ on MMPD and $0.77$ on iBVP, where failures are
frequent enough to score reliably. Discarding the least-confident $20\%$
lowers HR error on every dataset, by $38\%$ and $63\%$ there, and raises
MACC and $\rho_{\mathrm{sig}}$ throughout, with \cref{fig:selective} showing
the gains grow as the retained fraction shrinks. \rhythmflow thus provides not just a
heart rate but how much to trust it (\cref{fig:bands}, Supp.~\ref{sec:supp_calib}).

\begin{table}[t]
\centering
% \small
% \footnotesize
\scriptsize 
\setlength{\tabcolsep}{3pt}
\renewcommand{\arraystretch}{0.95}
\begin{tabular}{@{}l c cc cc c@{}}
\toprule
\multirow{2}{*}{Dataset} & \multirow{2}{*}{AUROC$\uparrow$}
 & \multicolumn{2}{c}{MACC$\uparrow$} & \multicolumn{2}{c}{$\rho_{\mathrm{sig}}\uparrow$}
 & \multirow{2}{*}{\shortstack{$\Delta$MAE\\@80\%$\uparrow$}} \\
\cmidrule(lr){3-4}\cmidrule(lr){5-6}
 & & all & @80\% & all & @80\% & \\
\midrule
UBFC-rPPG & 0.60 & 0.92 & 0.94 & 0.90 & 0.93 & 21\% \\
PURE      & 0.66 & 0.87 & 0.93 & 0.84 & 0.91 & 49\% \\
MMPD      & 0.84 & 0.83 & 0.89 & 0.72 & 0.81 & 38\% \\
iBVP      & 0.77 & 0.88 & 0.93 & 0.78 & 0.84 & 63\% \\
\bottomrule
\end{tabular}
\vspace{-0.5em}
\caption{\textbf{Usefulness of the uncertainty band.} Windows ranked by band
width. AUROC detects failures (HR error $>5$\,bpm), @80\% keeps the
most-confident $80\%$.}
\label{tab:uncertainty}
\end{table}

\section{Ablation Studies}
\begin{table}[t]
\centering
% \footnotesize
\scriptsize 
\setlength{\tabcolsep}{3pt}
\renewcommand{\arraystretch}{0.95}
\begin{tabular}{@{}c l cccc ccc@{}}
\toprule
& \multirow{2}{*}{Config.} &
\multicolumn{4}{c}{HR level} & \multicolumn{3}{c}{Signal level} \\
\cmidrule(lr){3-6}\cmidrule(lr){7-9}
& & MAE$\downarrow$ & RMSE$\downarrow$ & MAPE$\downarrow$ & $\rho_{\mathrm{HR}}\uparrow$
   & SNR$\uparrow$ & MACC$\uparrow$ & $\rho_{\mathrm{sig}}\uparrow$ \\
\midrule
\multirow{5}{*}{\rotatebox[origin=c]{90}{UBFC-rPPG}}
 & RGB            & 0.36 & 0.55 & 0.37 & \underline{0.999} & 9.24 & 0.925 & 0.918 \\
 & UV             & 0.26 & 0.37 & 0.27 & \underline{0.999} & 8.77 & 0.922 & 0.911 \\
 & RGB+UV         & 0.21 & 0.33 & 0.22 & \textbf{1.000} & \underline{9.81} & \underline{0.931} & \underline{0.923} \\
 & \;+Vis. gate   & \underline{0.18} & \underline{0.30} & \underline{0.18} & \textbf{1.000} & 8.91 & 0.927 & 0.917 \\
   & \;+Landmarks   & \textbf{0.14} & \textbf{0.28} & \textbf{0.17} & \textbf{1.000} & \textbf{13.41} & \textbf{0.954} & \textbf{0.945} \\
\midrule
\multirow{5}{*}{\rotatebox[origin=c]{90}{MMPD}}
 & RGB            & 3.42 & 8.02 & 3.53 & 0.805 & 4.63 & 0.717 & 0.653 \\
 & UV             & 4.43 & 8.46 & 4.65 & 0.786 & 2.08 & 0.654 & 0.611 \\
 & RGB+UV         & \underline{2.49} & \underline{6.20} & \underline{2.71} & \underline{0.889} & 3.00 & 0.702 & 0.655 \\
 & \;+Vis. gate   & 3.30 & 7.74 & 3.39 & 0.821 & \underline{5.66} & \underline{0.746} & \underline{0.701} \\
  & \;+Landmarks   & \textbf{2.25} & \textbf{5.59} & \textbf{2.23} & \textbf{0.908} & \textbf{7.46} & \textbf{0.767} & \textbf{0.725} \\
\midrule
\multirow{5}{*}{\rotatebox[origin=c]{90}{iBVP}}
 & RGB            & 0.95 & 3.00 & 1.21 & 0.953 & 5.80 & 0.785 & 0.740 \\
 & UV             & 1.48 & 3.35 & 2.07 & 0.945 & 4.99 & 0.752 & 0.700 \\
 & RGB+UV         & 0.71 & 1.90 & \underline{0.98} & 0.981 & 7.28 & \underline{0.800} & \underline{0.754} \\
 & \;+Vis. gate   & \underline{0.52} & \underline{1.58} & \underline{0.81} & \underline{0.985} & \underline{7.40} & \underline{0.800} & 0.750 \\
  & \;+Landmarks   & \textbf{0.47} & \textbf{1.32} & \textbf{0.66} & \textbf{0.991} & \textbf{8.92} & \textbf{0.830} & \textbf{0.786} \\
\bottomrule
\end{tabular}
\vspace{-0.5em}
\caption{\textbf{Input-configuration ablation.} The ``+'' rows are cumulative
and the last row is the full model.}
\label{tab:ablation}
\end{table}

\subsection{Input configuration}
\label{sec:exp-modality}
\Cref{tab:ablation} adds each input component in turn. Neither view wins alone, and the stronger one varies with the capture conditions. Fusing the two beats either alone on HR everywhere, which supports treating them as complementary. Under MMPD's motion the visibility gate buys signal quality
at some HR cost, and the landmark injection recovers both, with the full configuration best on every dataset.

\subsection{FSS and loss choices}

\label{sec:exp-loss}
\Cref{tab:loss} ablates the factorized spectral supervision of
\cref{sec:wloss}. Removing it entirely leaves only the flow-matching
loss and accuracy drops on all three datasets. Without $\mathcal{L}_{\mathrm{cons}}$ the two streams are supervised
independently, and without $\mathcal{L}_{\mathrm{spec}}$ the factors are
coupled only to each other, free to settle on shared nuisance such as
motion. The consistency term also serves the label-free monitoring of WRAT.

\begin{table}[t]
\centering
\scriptsize
\setlength{\tabcolsep}{3pt}
\renewcommand{\arraystretch}{0.95}
\begin{tabular}{@{}cc cc cc cc@{}}
\toprule
\multirow{2}{*}{$\mathcal{L}_{\mathrm{cons}}$} &
\multirow{2}{*}{$\mathcal{L}_{\mathrm{spec}}$} &
\multicolumn{2}{c}{UBFC-rPPG} & \multicolumn{2}{c}{iBVP} &
\multicolumn{2}{c}{UBFC\,$\rightarrow$\,PURE} \\
\cmidrule(lr){3-4}\cmidrule(lr){5-6}\cmidrule(lr){7-8}
 & & MAE$\downarrow$ & RMSE$\downarrow$
   & MAE$\downarrow$ & RMSE$\downarrow$
   & MAE$\downarrow$ & RMSE$\downarrow$ \\
\midrule
\xmark & \xmark & 0.21 & 0.55 & 0.55 & 1.60 & 0.61 & 1.11 \\
\xmark & \cmark & 0.18 & 0.34 & 0.48 & 1.41 & 0.59 & 0.98 \\
\cmark & \xmark & \textbf{0.14} & \textbf{0.28} & 0.52 & 1.49 & 0.45 & 0.66 \\
\cmark & \cmark & \textbf{0.14} & \textbf{0.28} & \textbf{0.47} & \textbf{1.32} & \textbf{0.31} & \textbf{0.52} \\
\bottomrule
\end{tabular}
\vspace{-0.5em}
\caption{\textbf{FSS and loss ablation.} \cmark\ marks terms of
\cref{eq:objective} retained, and the first row keeps only
$\mathcal{L}_{\mathrm{FM}}$. UBFC\,$\rightarrow$\,PURE is evaluated without
adaptation.}
\label{tab:loss}
\end{table}

\subsection{Flow matching vs.\ diffusion vs.\ regression}
\label{sec:exp-fmvsreg}
\Cref{tab:fmvsreg} varies the formulation, with inputs, backbone, and the
training recipe of \cref{sec:exp-impl} held identical. The deterministic arm
regresses the waveform in one pass, RhythmFormer's backbone on our dual-view
inputs. The diffusion arm trains
$\epsilon$-prediction DDPM~\cite{ho2020ddpm} with a cosine schedule and
samples with DDIM~\cite{song2021ddim}. Flow at $N{=}4$ gives the best MAE,
RMSE, and $\rho_{\mathrm{sig}}$ on all three datasets (2.25 vs.\ 3.72 MAE on
MMPD), and adds a predictive distribution a regressor cannot express.
Diffusion collapses at $N{=}1$ and needs $N{=}100$ to approach flow, since
large DDIM steps extrapolate poorly along a curved path while the
near-straight flow holds at $N{=}4$.

\begin{table}[t]
\centering
\scriptsize 
% \footnotesize
\setlength{\tabcolsep}{3pt}
\renewcommand{\arraystretch}{0.95}
\begin{tabular}{@{}c l c cccc@{}}
\toprule
& Formulation & Unc.
  & MAE$\downarrow$ & RMSE$\downarrow$ & SNR$\uparrow$ & $\rho_{\mathrm{sig}}\uparrow$ \\
\midrule
\multirow{5}{*}{\rotatebox[origin=c]{90}{UBFC-rPPG}}
 & Deterministic         & \xmark & 0.27 & 0.44 & \underline{8.36} & \underline{0.913} \\
 & Diffusion ($N{=}1$)   & \cmark & 20.61 & 23.20 & -15.80 & 0.003 \\
 & Diffusion ($N{=}4$)   & \cmark & 0.30  & \underline{0.42}  & 6.54   & 0.870 \\
 & Diffusion ($N{=}100$) & \cmark & \underline{0.23}  & 0.47  & 7.79   & 0.897 \\
  & Flow (Ours, $N{=}4$)  & \cmark & \textbf{0.14} & \textbf{0.28} & \textbf{13.41} & \textbf{0.945} \\
\midrule
\multirow{5}{*}{\rotatebox[origin=c]{90}{MMPD}}
 & Deterministic         & \xmark & 3.72 & 8.94 & \underline{5.30} & \underline{0.694} \\
 & Diffusion ($N{=}1$)   & \cmark & 15.97 & 20.29 & -12.89 & 0.007 \\
 & Diffusion ($N{=}4$)   & \cmark & 7.87  & 12.63 & -6.65  & 0.320 \\
 & Diffusion ($N{=}100$) & \cmark & \underline{3.25}  & \underline{7.07}  & 4.26   & 0.690 \\
 & Flow (Ours, $N{=}4$)  & \cmark & \textbf{2.25} & \textbf{5.59} & \textbf{7.46} & \textbf{0.725} \\
\midrule
\multirow{5}{*}{\rotatebox[origin=c]{90}{iBVP}}
  & Deterministic         & \xmark & \underline{0.73} & 1.89 & \textbf{9.69} & \underline{0.775} \\
 & Diffusion ($N{=}1$)   & \cmark & 9.89 & 10.76 & -10.04 & -0.003 \\
 & Diffusion ($N{=}4$)   & \cmark & 1.59 & 2.56  & 5.50   & 0.633 \\
 & Diffusion ($N{=}100$) & \cmark & 0.76 & \underline{1.86}  & 7.36   & 0.712 \\
 & Flow (Ours, $N{=}4$)  & \cmark & \textbf{0.47} & \textbf{1.32} & \underline{8.92} & \textbf{0.786} \\
\bottomrule
\end{tabular}
\vspace{-0.5em}
\caption{\textbf{Formulation ablation.} \rhythmflow against deterministic
and diffusion variants, with inputs and backbone identical.}
\label{tab:fmvsreg}
\end{table}

\subsection{Sampling steps}
\label{sec:exp-steps}
\Cref{tab:steps} varies $N\in\{1,2,4,10,25,50\}$. HR error is essentially
flat, within $0.1$\,bpm of the default at every step count, so one step
already suffices for heart rate. Waveform fidelity improves modestly. MACC and $\rho_{\mathrm{sig}}$
gain most of their improvement by $N{=}4$, while SNR keeps rising slowly, so the added steps mainly denoise the waveform. We fix $N{=}4$ as a trade-off between waveform fidelity and sampling cost.

\subsection{Computational efficiency}
\label{sec:exp-eff}
\Cref{tab:efficiency} compares inference under one measurement setup.
At the default $N{=}4$, \rhythmflow runs far above real time for a
5.3\,s clip and an order of magnitude faster than
PhysDiff~\cite{qian2025physdiff}, the existing generative alternative.
Compact regressors such as FactorizePhys~\cite{joshi2024factorizephys} are
designed for efficiency and remain cheaper, though \rhythmflow leads
them on HR MAE throughout \cref{tab:intra,tab:cross}. The remaining cost reflects the generative formulation, which enables
the uncertainty bands of \cref{sec:uq} and the adaptation of
\cref{sec:tta}, whose cost is given in \suppref{sec:supp_wrat}.

\begin{table}[t]
\centering
% \footnotesize
\scriptsize
\setlength{\tabcolsep}{4pt}
\renewcommand{\arraystretch}{0.95}
\begin{tabular}{@{}c l cccccc@{}}
\toprule
& Metric & 1 & 2 & $4^{\ast}$ & 10 & 25 & 50 \\
\midrule
\multirow{4}{*}{\rotatebox[origin=c]{90}{{\scriptsize UBFC-rPPG}}}
 & MAE$\downarrow$            & 0.138 & 0.138 & 0.138 & 0.138 & 0.138 & 0.138 \\
 & SNR$\uparrow$             & 13.31 & 13.34 & 13.41 & 13.64 & 13.65 & 13.65 \\
 & MACC$\uparrow$            & 0.917 & 0.920 & 0.954 & 0.954 & 0.955 & 0.955 \\
 & $\rho_{\mathrm{sig}}\uparrow$ & 0.943 & 0.943 & 0.945 & 0.945 & 0.945 & 0.945 \\
\midrule
\multirow{4}{*}{\rotatebox[origin=c]{90}{MMPD}}
 & MAE$\downarrow$            &  2.255 &  2.251 & 2.251 &  2.251 &  2.251 &  2.251 \\
 & SNR$\uparrow$             & 7.15 & 7.40 & 7.46 & 7.46 & 7.49 & 7.49 \\
 & MACC$\uparrow$            & 0.756 & 0.764 & 0.767 & 0.767 & 0.767 & 0.767 \\
 & $\rho_{\mathrm{sig}}\uparrow$ & 0.711 & 0.719 & 0.725 & 0.726 & 0.728 & 0.735 \\
\midrule
\multirow{4}{*}{\rotatebox[origin=c]{90}{iBVP}}
 & MAE$\downarrow$            & 0.486 & 0.466 & 0.466 & 0.468 & 0.466 & 0.466 \\
 & SNR$\uparrow$             & 8.72 & 8.92 & 8.92 & 9.44 & 9.56 & 9.52 \\
 & MACC$\uparrow$            & 0.815 & 0.827 & 0.830 & 0.837 & 0.840 & 0.837 \\
 & $\rho_{\mathrm{sig}}\uparrow$ & 0.769 & 0.786 & 0.786 & 0.786 & 0.792 & 0.790 \\
\bottomrule
\end{tabular}
\vspace{-0.5em}
\caption{\textbf{Step-count ablation} over forward-Euler steps $N$.
$^{\ast}$our default.}
\label{tab:steps}
\end{table}
\begin{table}[t]
\centering
% \footnotesize
\scriptsize 

\setlength{\tabcolsep}{4pt}
\renewcommand{\arraystretch}{1.05}
\begin{tabular}{@{}l c c c c c@{}}
\toprule
Method & Params & Input & Latency & Thr. & Mem. \\
       & (M)    &   size    & (ms)$\downarrow$ & (Kfps)$\uparrow$ & (MB)$\downarrow$ \\
\midrule
EfficientPhys         & 2.16 & $72^2$  & 6.0    & 26.8 & 571 \\
PhysFormer            & 7.38 & $128^2$ & 15.7   & 10.2 & 622 \\
RhythmFormer          & 3.33 & $128^2$ & 14.6   & 11.0 & 611 \\
RhythmMamba           & 4.92 & $128^2$ & 16.6   &  9.7 & 477 \\
FactorizePhys         & 0.06 & $128^2$ & 9.4    & 17.0 & 225 \\
PhysDiff              & 0.20 & MST     & 885.6  & 0.3  & 4225 \\
\midrule
RhythmFlow ($N{=}1$)          & 3.50 & $128^2$ & 26.1   & 6.1 & 655 \\
RhythmFlow  ($N{=}4$) & 3.50 & $128^2$ & 99.7  & 1.6 & 655 \\
\bottomrule
\end{tabular}
\vspace{-0.5em}
\caption{\textbf{Computational efficiency.} Ran on a single RTX~A5500. Params from original papers.}
\label{tab:efficiency}
\end{table}

\section{Conclusion}
\label{sec:conclusion}
We recast rPPG as conditional flow matching. A velocity field transports
a Gaussian sample to the pulse waveform, conditioned on paired
image-plane and UV-unwrapped video. This video-native generative formulation provides a predictive distribution
a point estimator cannot express, and we shape its spread into a
conformally calibrated per-window uncertainty band. WRAT
supplies label-free test-time adaptation, from the resampling
equivariance of heart rate. \rhythmflow{} sets the best HR RMSE on four benchmarks and best MAE on three,
matches or improves on the best baseline MAE across all six transfers, and
improves further with adaptation. It quantifies its uncertainty from repeated
few-step draws. Future work includes per-subject or online WRAT, downstream clinical tasks, single-step
sampling via MeanFlow~\cite{NEURIPS2025_6d13e085}, and a lighter on-device
backbone.

\clearpage
% \newpage
{\small
\bibliographystyle{ieeenat_fullname}
\bibliography{references}

@article{Verkruysse08,
author = {Wim Verkruysse and Lars O Svaasand and J Stuart Nelson},
journal = {Opt. Express},
number = {26},
pages = {21434--21445},
publisher = {Optica Publishing Group},
title = {Remote plethysmographic imaging using ambient light.},
volume = {16},
month = {Dec},
year = {2008},
url = {https://opg.optica.org/oe/abstract.cfm?URI=oe-16-26-21434},
doi = {10.1364/OE.16.021434},
}

@INPROCEEDINGS{6619284,
  author={Balakrishnan, Guha and Durand, Fredo and Guttag, John},
  booktitle={2013 IEEE Conference on Computer Vision and Pattern Recognition}, 
  title={Detecting Pulse from Head Motions in Video}, 
  year={2013},
  volume={},
  number={},
  pages={3430-3437},
  doi={10.1109/CVPR.2013.440}}

@article{mcduff2023camera,
  author  = {McDuff, Daniel},
  title   = {Camera Measurement of Physiological Vital Signs},
  journal = {ACM Computing Surveys},
  volume  = {55},
  number  = {9},
  articleno = {176},
  pages   = {1--40},
  year    = {2023},
  month   = jan,
  publisher = {Association for Computing Machinery},
  doi     = {10.1145/3558518},
  url     = {https://doi.org/10.1145/3558518}
}

@article{reisner2008utility,
  author  = {Reisner, Andrew and Shaltis, Phillip A. and McCombie, Devin and Asada, H. Harry},
  title   = {Utility of the photoplethysmogram in circulatory monitoring},
  journal = {Anesthesiology},
  year    = {2008},
  volume  = {108},
  number  = {5},
  pages   = {950--958},
}

@INPROCEEDINGS{8575330,
  author={Nowara, Ewa Magdalena and Marks, Tim K. and Mansour, Hassan and Veeraraghavan, Ashok},
  booktitle={2018 IEEE/CVF Conference on Computer Vision and Pattern Recognition Workshops (CVPRW)}, 
  title={SparsePPG: Towards Driver Monitoring Using Camera-Based Vital Signs Estimation in Near-Infrared}, 
  year={2018},
  volume={},
  number={},
  pages={1353-1362},
  doi={10.1109/CVPRW.2018.00174}}

@InProceedings{liu2016mask,
author="Liu, Siqi
and Yuen, Pong C.
and Zhang, Shengping
and Zhao, Guoying",
editor="Leibe, Bastian
and Matas, Jiri
and Sebe, Nicu
and Welling, Max",
title="3D Mask Face Anti-spoofing with Remote Photoplethysmography",
booktitle="Computer Vision -- ECCV 2016",
year="2016",
publisher="Springer International Publishing",
address="Cham",
pages="85--100",
isbn="978-3-319-46478-7"
}

@article{wang2017,
author={Wang, Wenjin and den Brinker, Albertus C. and Stuijk, Sander and de Haan, Gerard},
journal={IEEE Transactions on Biomedical Engineering}, 
title={Algorithmic Principles of Remote PPG}, 
year={2017},
volume={64},
number={7},
pages={1479-1491},
doi={10.1109/TBME.2016.2609282}}

@InProceedings{chen2018deepphys,
author="Chen, Weixuan
and McDuff, Daniel",
editor="Ferrari, Vittorio
and Hebert, Martial
and Sminchisescu, Cristian
and Weiss, Yair",
title="DeepPhys: Video-Based Physiological Measurement Using Convolutional Attention Networks",
booktitle="Computer Vision -- ECCV 2018",
year="2018",
publisher="Springer International Publishing",
address="Cham",
pages="356--373",
isbn="978-3-030-01216-8"
}

@inproceedings{yu2019physnet,
  author       = {Zitong Yu and
                  Xiaobai Li and
                  Guoying Zhao},
  title        = {Remote Photoplethysmograph Signal Measurement from Facial Videos Using
                  Spatio-Temporal Networks},
  booktitle    = {30th British Machine Vision Conference 2019, {BMVC} 2019, Cardiff,
                  UK, September 9-12, 2019},
  eid          = {277},
  publisher    = {{BMVA} Press},
  year         = {2019},
  url          = {https://bmvc2019.org/wp-content/uploads/papers/0186-paper.pdf},
  bibsource    = {dblp computer science bibliography, https://dblp.org}
}

@inproceedings{liu2020mtts,
 author = {Liu, Xin and Fromm, Josh and Patel, Shwetak and McDuff, Daniel},
 booktitle = {Advances in Neural Information Processing Systems},
 editor = {H. Larochelle and M. Ranzato and R. Hadsell and M.F. Balcan and H. Lin},
 pages = {19400--19411},
 publisher = {Curran Associates, Inc.},
 title = {Multi-Task Temporal Shift Attention Networks for On-Device Contactless Vitals Measurement},
 url = {https://proceedings.neurips.cc/paper_files/paper/2020/file/e1228be46de6a0234ac22ded31417bc7-Paper.pdf},
 volume = {33},
 year = {2020}
}

@INPROCEEDINGS{yu2022physformer,
  author={Yu, Zitong and Shen, Yuming and Shi, Jingang and Zhao, Hengshuang and Torr, Philip and Zhao, Guoying},
  booktitle={2022 IEEE/CVF Conference on Computer Vision and Pattern Recognition (CVPR)}, 
  title={{PhysFormer}: Facial Video-based Physiological Measurement with Temporal Difference Transformer}, 
  year={2022},
  volume={},
  number={},
  pages={4176-4186},
  doi={10.1109/CVPR52688.2022.00415}}

@article{zou2025rhythmformer,
title = {{RhythmFormer}: Extracting patterned rPPG signals based on periodic sparse attention},
journal = {Pattern Recognition},
volume = {164},
pages = {111511},
year = {2025},
issn = {0031-3203},
doi = {https://doi.org/10.1016/j.patcog.2025.111511},
url = {https://www.sciencedirect.com/science/article/pii/S0031320325001712},
author = {Bochao Zou and Zizheng Guo and Jiansheng Chen and Junbao Zhuo and Weiran Huang and Huimin Ma}
}

@inproceedings{zou2024rhythmmamba,
  title={{RhythmMamba}: Fast, Lightweight, and Accurate Remote Physiological Measurement},
  author={Zou, Bochao and Guo, Zizheng and Hu, Xiaocheng and Ma, Huimin},
  booktitle={Proceedings of the AAAI Conference on Artificial Intelligence},
  year={2025}
}

@misc{wang2025merppg,
      title={Memory-efficient Low-latency Remote Photoplethysmography through Temporal-Spatial State Space Duality}, 
      author={Kegang Wang and Jiankai Tang and Yuxuan Fan and Jiatong Ji and Yuanchun Shi and Yuntao Wang},
      year={2025},
      eprint={2504.01774},
      note={arXiv preprint arXiv:2504.01774},
      archivePrefix={arXiv},
      primaryClass={cs.CV},
      url={https://arxiv.org/abs/2504.01774}, 
}

@article{Allen_2007,
doi = {10.1088/0967-3334/28/3/R01},
url = {https://doi.org/10.1088/0967-3334/28/3/R01},
year = {2007},
month = {feb},
publisher = {},
volume = {28},
number = {3},
pages = {R1},
author = {Allen, John},
title = {Photoplethysmography and its application in clinical physiological measurement},
journal = {Physiological Measurement}
}

@article{elgendi2012analysis,
 Title = {On the Analysis of Fingertip Photoplethysmogram Signals},
 Journal = {Current Cardiology Reviews},
 Volume = {8},
 Number = {1},
 Pages = {14-25},
 Year = {2012},
 ISSN = {1573-403X/1875-6557},
 DOI = {10.2174/157340312801215782},
 URL = {https://www.eurekaselect.com/article/43575},
 Author = {Mohamed Elgendi},
 }

@INPROCEEDINGS{Sun_2024,
  author={Sun, Zhaodong and Li, Xiaobai and Komulainen, Jukka and Zhao, Guoying},
  booktitle={2024 IEEE International Joint Conference on Biometrics (IJCB)}, 
  title={Biometric Authentication Based on Enhanced Remote Photoplethysmography Signal Morphology}, 
  year={2024},
  volume={},
  number={},
  pages={1-10},
  doi={10.1109/IJCB62174.2024.10744426}}

@ARTICLE{song2021pulsegan,
  author={Song, Rencheng and Chen, Huan and Cheng, Juan and Li, Chang and Liu, Yu and Chen, Xun},
  journal={IEEE Journal of Biomedical and Health Informatics}, 
  title={{PulseGAN}: Learning to Generate Realistic Pulse Waveforms in Remote Photoplethysmography}, 
  year={2021},
  volume={25},
  number={5},
  pages={1373-1384},
  doi={10.1109/JBHI.2021.3051176}}

@Article{diffphys2024,
AUTHOR = {Chen, Shutao and Wong, Kwan-Long and Chin, Jing-Wei and Chan, Tsz-Tai and So, Richard H. Y.},
TITLE = {{DiffPhys}: Enhancing Signal-to-Noise Ratio in Remote Photoplethysmography Signal Using a Diffusion Model Approach},
JOURNAL = {Bioengineering},
VOLUME = {11},
YEAR = {2024},
NUMBER = {8},
ARTICLE-NUMBER = {743},
URL = {https://www.mdpi.com/2306-5354/11/8/743},
PubMedID = {39199701},
ISSN = {2306-5354},
DOI = {10.3390/bioengineering11080743}
}

@INPROCEEDINGS{lu2021dualgan,
  author={Lu, Hao and Han, Hu and Zhou, S. Kevin},
  booktitle={2021 IEEE/CVF Conference on Computer Vision and Pattern Recognition (CVPR)}, 
  title={{Dual-GAN}: Joint BVP and Noise Modeling for Remote Physiological Measurement}, 
  year={2021},
  volume={},
  number={},
  pages={12399-12408},
  doi={10.1109/CVPR46437.2021.01222}}

@article{qian2025physdiff,
  title   = {{PhysDiff}: Physiology-based Dynamicity Disentangled Diffusion Model for Remote Physiological Measurement},
  author  = {Qian, Wei and Su, Gaoji and Guo, Dan and Zhou, Jinxing and Li, Xiaobai and Hu, Bin and Tang, Shengeng and Wang, Meng},
  journal = {Proceedings of the AAAI Conference on Artificial Intelligence},
  volume  = {39},
  number  = {6},
  pages   = {6568--6576},
  year    = {2025},
  doi     = {10.1609/aaai.v39i6.32704}
}

@ARTICLE{saharia2022sr3,
  author={Saharia, Chitwan and Ho, Jonathan and Chan, William and Salimans, Tim and Fleet, David J. and Norouzi, Mohammad},
  journal={IEEE Transactions on Pattern Analysis and Machine Intelligence}, 
  title={Image Super-Resolution via Iterative Refinement}, 
  year={2023},
  volume={45},
  number={4},
  pages={4713-4726},
  doi={10.1109/TPAMI.2022.3204461}}

@inproceedings{tashiro2021csdi,
  title={{CSDI}: Conditional Score-based Diffusion Models for Probabilistic Time Series Imputation},
  author={Tashiro, Yusuke and Song, Jiaming and Song, Yang and Ermon, Stefano},
  booktitle={Advances in Neural Information Processing Systems},
  year={2021}
}

@inproceedings{3762387.3762462,
author = {Ho, Thi Kieu Khanh and Armanfard, Narges},
title = {Contaminated multivariate time-series anomaly detection with spatio-temporal graph conditional diffusion models},
year = {2025},
booktitle = {Proceedings of the Forty-First Conference on Uncertainty in Artificial Intelligence},
articleno = {75},
numpages = {20},
location = {Rio de Janeiro, Brazil},
}

@inproceedings{karami2025graph,
  title={Graph-jigsaw conditioned diffusion model for skeleton-based video anomaly detection},
  author={Karami, Ali and Ho, Thi Kieu Khanh and Armanfard, Narges},
  booktitle={2025 IEEE/CVF Winter Conference on Applications of Computer Vision (WACV)},
  pages={4237--4247},
  year={2025},
  organization={IEEE}
}

@ARTICLE{richter2023sgmse,
  author={Richter, Julius and Welker, Simon and Lemercier, Jean-Marie and Lay, Bunlong and Gerkmann, Timo},
  journal={IEEE/ACM Transactions on Audio, Speech, and Language Processing}, 
  title={Speech Enhancement and Dereverberation With Diffusion-Based Generative Models}, 
  year={2023},
  volume={31},
  number={},
  pages={2351-2364},
  doi={10.1109/TASLP.2023.3285241}}

@INPROCEEDINGS{cantrill2024uvrppg,
  author={Cantrill, Sam and Ahmedt-Aristizabal, David and Petersson, Lars and Suominen, Hanna and Armin, Mohammad Ali},
  booktitle={2024 IEEE/CVF Conference on Computer Vision and Pattern Recognition Workshops (CVPRW)}, 
  title={Orientation-conditioned Facial Texture Mapping for Video-based Facial Remote Photoplethysmography Estimation}, 
  year={2024},
  volume={},
  number={},
  pages={354-363},
  doi={10.1109/CVPRW63382.2024.00040}}

@INPROCEEDINGS{nowara2021benefit,
  author={Nowara, Ewa M. and McDuff, Daniel and Veeraraghavan, Ashok},
  booktitle={2021 IEEE/CVF International Conference on Computer Vision (ICCV)}, 
  title={The Benefit of Distraction: Denoising Camera-Based Physiological Measurements using Inverse Attention}, 
  year={2021},
  volume={},
  number={},
  pages={4935-4944},
  doi={10.1109/ICCV48922.2021.00491}}

@inproceedings{lee2020metarppg,
  title={{Meta-rPPG}: Remote Heart Rate Estimation Using a Transductive Meta-Learner},
  author={Lee, Eugene and Chen, Evan and Lee, Chen-Yi},
  booktitle={European Conference on Computer Vision (ECCV)},
  year={2020}
}

@InProceedings{li2024bitta,
author="Li, Haodong
and Lu, Hao
and Chen, Ying-Cong",
editor="Leonardis, Ale{\v{s}}
and Ricci, Elisa
and Roth, Stefan
and Russakovsky, Olga
and Sattler, Torsten
and Varol, G{\"u}l",
title="{Bi-TTA}: Bidirectional Test-Time Adapter for Remote Physiological Measurement",
booktitle="Computer Vision -- ECCV 2024",
year="2025",
publisher="Springer Nature Switzerland",
address="Cham",
pages="356--374",
isbn="978-3-031-73247-8"
}

@INPROCEEDINGS{gideon2021way,
  author={Gideon, John and Stent, Simon},
  booktitle={2021 IEEE/CVF International Conference on Computer Vision (ICCV)}, 
  title={The Way to my Heart is through Contrastive Learning: Remote Photoplethysmography from Unlabelled Video}, 
  year={2021},
  volume={},
  number={},
  pages={3975-3984},
  doi={10.1109/ICCV48922.2021.00396}}

@inproceedings{yang2023simper,
  author    = {Yang, Yuzhe and Liu, Xin and Wu, Jiang and Borac, Silviu and Katabi, Dina and Poh, Ming-Zher and McDuff, Daniel},
  title     = {{SimPer}: Simple Self-Supervised Learning of Periodic Targets},
  booktitle = {International Conference on Learning Representations (ICLR)},
  year      = {2023}
}

@INPROCEEDINGS{wang2022cotta,
  author={Wang, Qin and Fink, Olga and Van Gool, Luc and Dai, Dengxin},
  booktitle={2022 IEEE/CVF Conference on Computer Vision and Pattern Recognition (CVPR)}, 
  title={Continual Test-Time Domain Adaptation}, 
  year={2022},
  volume={},
  number={},
  pages={7191-7201},
  doi={10.1109/CVPR52688.2022.00706}}

@inproceedings{lipman2023flowmatching,
  author    = {Lipman, Yaron and Chen, Ricky T. Q. and Ben-Hamu, Heli and Nickel, Maximilian and Le, Matt},
  title     = {Flow Matching for Generative Modeling},
  booktitle = {International Conference on Learning Representations (ICLR)},
  year      = {2023},
}

@inproceedings{liu2023rectifiedflow,
  author    = {Liu, Xingchao and Gong, Chengyue and Liu, Qiang},
  title     = {Flow Straight and Fast: Learning to Generate and Transfer Data with Rectified Flow},
  booktitle = {International Conference on Learning Representations (ICLR)},
  year      = {2023}
}

@InProceedings{niu2020cvd,
author="Niu, Xuesong
and Yu, Zitong
and Han, Hu
and Li, Xiaobai
and Shan, Shiguang
and Zhao, Guoying",
editor="Vedaldi, Andrea
and Bischof, Horst
and Brox, Thomas
and Frahm, Jan-Michael",
title="Video-Based Remote Physiological Measurement via Cross-Verified Feature Disentangling",
booktitle="Computer Vision -- ECCV 2020",
year="2020",
publisher="Springer International Publishing",
address="Cham",
pages="295--310",
isbn="978-3-030-58536-5"
}

@ARTICLE{yu2020autohr,
  author={Yu, Zitong and Li, Xiaobai and Niu, Xuesong and Shi, Jingang and Zhao, Guoying},
  journal={IEEE Signal Processing Letters}, 
  title={{AutoHR}: A Strong End-to-End Baseline for Remote Heart Rate Measurement With Neural Searching}, 
  year={2020},
  volume={27},
  number={},
  pages={1245-1249},
  doi={10.1109/LSP.2020.3007086}}

@INPROCEEDINGS{yu2020cdc,
  author={Yu, Zitong and Zhao, Chenxu and Wang, Zezheng and Qin, Yunxiao and Su, Zhuo and Li, Xiaobai and Zhou, Feng and Zhao, Guoying},
  booktitle={2020 IEEE/CVF Conference on Computer Vision and Pattern Recognition (CVPR)}, 
  title={Searching Central Difference Convolutional Networks for Face Anti-Spoofing}, 
  year={2020},
  volume={},
  number={},
  pages={5294-5304},
  doi={10.1109/CVPR42600.2020.00534}}

@inproceedings{liu2023rppgtoolbox,
 author = {Liu, Xin and Narayanswamy, Girish and Paruchuri, Akshay and Zhang, Xiaoyu and Tang, Jiankai and Zhang, Yuzhe and Sengupta, Roni and Patel, Shwetak and Wang, Yuntao and McDuff, Daniel},
 booktitle = {Advances in Neural Information Processing Systems},
 doi = {10.52202/075280-2995},
 editor = {A. Oh and T. Naumann and A. Globerson and K. Saenko and M. Hardt and S. Levine},
 pages = {68485--68510},
 publisher = {Curran Associates, Inc.},
 title = {rPPG-Toolbox: Deep Remote PPG Toolbox},
 url = {https://proceedings.neurips.cc/paper_files/paper/2023/file/d7d0d548a6317407e02230f15ce75817-Paper-Datasets_and_Benchmarks.pdf},
 volume = {36},
 year = {2023}
}

@inproceedings{wang2021tent,
  title={Tent: Fully Test-Time Adaptation by Entropy Minimization},
  author={Wang, Dequan and Shelhamer, Evan and Liu, Shaoteng and Olshausen, Bruno and Darrell, Trevor},
  booktitle={International Conference on Learning Representations},
  year={2021},
  url={https://openreview.net/forum?id=uXl3bZLkr3c}
}

@InProceedings{niu2022eata,
  title = 	 {Efficient Test-Time Model Adaptation without Forgetting},
  author =       {Niu, Shuaicheng and Wu, Jiaxiang and Zhang, Yifan and Chen, Yaofo and Zheng, Shijian and Zhao, Peilin and Tan, Mingkui},
  booktitle = 	 {Proceedings of the 39th International Conference on Machine Learning},
  pages = 	 {16888--16905},
  year = 	 {2022},
  editor = 	 {Chaudhuri, Kamalika and Jegelka, Stefanie and Song, Le and Szepesvari, Csaba and Niu, Gang and Sabato, Sivan},
  volume = 	 {162},
  series = 	 {Proceedings of Machine Learning Research},
  month = 	 {17--23 Jul},
  publisher =    {PMLR},
  url = 	 {https://proceedings.mlr.press/v162/niu22a.html}
}

@article{angelopoulos2021gentle,
  title={A gentle introduction to conformal prediction and distribution-free uncertainty quantification},
  author={Angelopoulos, Anastasios N and Bates, Stephen},
  journal={arXiv preprint arXiv:2107.07511},
  year={2021}
}

@inproceedings{mediapipe,title	= {{MediaPipe}: A Framework for Perceiving and Processing Reality},author	= {Camillo Lugaresi and Jiuqiang Tang and Hadon Nash and Chris McClanahan and Esha Uboweja and Michael Hays and Fan Zhang and Chuo-Ling Chang and Ming Yong and Juhyun Lee and Wan-Teh Chang and Wei Hua and Manfred Georg and Matthias Grundmann},year	= {2019},URL	= {https://mixedreality.cs.cornell.edu/s/NewTitle_May1_MediaPipe_CVPR_CV4ARVR_Workshop_2019.pdf},booktitle	= {Third Workshop on Computer Vision for AR/VR at IEEE Computer Vision and Pattern Recognition (CVPR) 2019}}

@INPROCEEDINGS{peebles2023dit,
  author={Peebles, William and Xie, Saining},
  booktitle={2023 IEEE/CVF International Conference on Computer Vision (ICCV)}, 
  title={Scalable Diffusion Models with Transformers}, 
  year={2023},
  volume={},
  number={},
  pages={4172-4182},
  doi={10.1109/ICCV51070.2023.00387}}

@INPROCEEDINGS{zhang2023controlnet,
  author={Zhang, Lvmin and Rao, Anyi and Agrawala, Maneesh},
  booktitle={2023 IEEE/CVF International Conference on Computer Vision (ICCV)}, 
  title={Adding Conditional Control to Text-to-Image Diffusion Models}, 
  year={2023},
  volume={},
  number={},
  pages={3813-3824},
  doi={10.1109/ICCV51070.2023.00355}}

@inproceedings{joshi2024factorizephys,
 author = {Joshi, Jitesh and Agaian, Sos S. and Cho, Youngjun},
 booktitle = {Advances in Neural Information Processing Systems},
 editor = {A. Globerson and L. Mackey and D. Belgrave and A. Fan and U. Paquet and J. Tomczak and C. Zhang},
 pages = {96607--96639},
 publisher = {Curran Associates, Inc.},
 title = {{FactorizePhys}: Matrix Factorization for Multidimensional Attention in Remote Physiological Sensing},
 url = {https://proceedings.neurips.cc/paper_files/paper/2024/file/af1c61e4dd59596f033d826419870602-Paper-Conference.pdf},
 volume = {37},
 year = {2024}
}

@inproceedings{
    geng2021hamburger,
    title={Is Attention Better Than Matrix Decomposition?},
    author={Zhengyang Geng and Meng-Hao Guo and Hongxu Chen and Xia Li and Ke Wei and Zhouchen Lin},
    booktitle={International Conference on Learning Representations},
    year={2021},
}

@inproceedings{speth2023sinc,
  title={Non-Contrastive Unsupervised Learning of Physiological Signals from Video},
  author={Speth, Jeremy and Vance, Nathan and Flynn, Patrick and Czajka, Adam},
  booktitle={Proceedings of the IEEE/CVF Conference on Computer Vision and Pattern Recognition (CVPR)},
  year={2023},
}

@inproceedings{ho2020ddpm,
 author = {Ho, Jonathan and Jain, Ajay and Abbeel, Pieter},
 booktitle = {Advances in Neural Information Processing Systems},
 editor = {H. Larochelle and M. Ranzato and R. Hadsell and M.F. Balcan and H. Lin},
 pages = {6840--6851},
 publisher = {Curran Associates, Inc.},
 title = {Denoising Diffusion Probabilistic Models},
 url = {https://proceedings.neurips.cc/paper_files/paper/2020/file/4c5bcfec8584af0d967f1ab10179ca4b-Paper.pdf},
 volume = {33},
 year = {2020}
}

@inproceedings{song2021ddim,
  title={Denoising Diffusion Implicit Models},
  author={Song, Jiaming and Meng, Chenlin and Ermon, Stefano},
  booktitle={International Conference on Learning Representations},
  year={2021},
  abbr={ICLR},
  url={https://openreview.net/forum?id=St1giarCHLP}
}

@inproceedings{NEURIPS2025_6d13e085,
 author = {Geng, Zhengyang and Deng, Mingyang and Bai, Xingjian and Kolter, Zico and He, Kaiming},
 booktitle = {Advances in Neural Information Processing Systems},
 editor = {D. Belgrave and C. Zhang and H. Lin and R. Pascanu and P. Koniusz and M. Ghassemi and N. Chen},
 pages = {75460--75482},
 publisher = {Curran Associates, Inc.},
 title = {Mean Flows for One-step Generative Modeling},
 url = {https://proceedings.neurips.cc/paper_files/paper/2025/file/6d13e085b79d454da5910e4ca82a3d9d-Paper-Conference.pdf},
 volume = {38},
 year = {2025}
}

@article{poh2010noncontact,
author = {Ming-Zher Poh and Daniel J. McDuff and Rosalind W. Picard},
journal = {Opt. Express},
number = {10},
pages = {10762--10774},
publisher = {Optica Publishing Group},
title = {Non-contact, automated cardiac pulse measurements using video imaging and blind source separation.},
volume = {18},
month = {May},
year = {2010},
url = {https://opg.optica.org/oe/abstract.cfm?URI=oe-18-10-10762},
doi = {10.1364/OE.18.010762},
}

@ARTICLE{dehaan2013chrom,
  author={de Haan, Gerard and Jeanne, Vincent},
  journal={IEEE Transactions on Biomedical Engineering}, 
  title={Robust Pulse Rate From Chrominance-Based {rPPG}}, 
  year={2013},
  volume={60},
  number={10},
  pages={2878-2886},
  doi={10.1109/TBME.2013.2266196}}

@inproceedings{spetlik2018hrcnn,
  author    = {\v{S}petl{\'i}k, Radim and Franc, Vojt\v{e}ch and \v{C}ech, Jan and Matas, Ji\v{r}{\'i}},
  title     = {Visual Heart Rate Estimation with Convolutional Neural Network},
  booktitle = {Proc. British Machine Vision Conference (BMVC)},
  year      = {2018}
}

@INPROCEEDINGS{gupta2023radiant,
  author={Gupta, Anup Kumar and Kumar, Rupesh and Birla, Lokendra and Gupta, Puneet},
  booktitle={2023 IEEE/CVF Winter Conference on Applications of Computer Vision (WACV)}, 
  title={{RADIANT}: Better rPPG estimation using signal embeddings and Transformer}, 
  year={2023},
  volume={},
  number={},
  pages={4965-4975},
  doi={10.1109/WACV56688.2023.00495}}

@InProceedings{liang2024continual,
author="Liang, Qian
and Chen, Yan
and Hu, Yang",
editor="Leonardis, Ale{\v{s}}
and Ricci, Elisa
and Roth, Stefan
and Russakovsky, Olga
and Sattler, Torsten
and Varol, G{\"u}l",
title="Continual Learning for Remote Physiological Measurement: Minimize Forgetting and Simplify Inference",
booktitle="Computer Vision -- ECCV 2024",
year="2025",
publisher="Springer Nature Switzerland",
address="Cham",
pages="126--144",
isbn="978-3-031-72764-1"
}

@inproceedings{chu2025remember,
author = {Chu, Shuyang and Shi, Jingang and Cheng, Xu and Chen, Haoyu and Liu, Xin and Xu, Jian and Zhao, Guoying},
title = {{To Remember, To Adapt, To Preempt}: A Stable Continual Test-Time Adaptation Framework for Remote Physiological Measurement in Dynamic Domain Shifts},
year = {2025},
doi = {10.1145/3746027.3754751},
booktitle = {Proceedings of the 33rd ACM International Conference on Multimedia},
pages = {7307--7316}
}

@ARTICLE{belhasin2023principal,
  author={Belhasin, Omer and Romano, Yaniv and Freedman, Daniel and Rivlin, Ehud and Elad, Michael},
  journal={IEEE Transactions on Pattern Analysis and Machine Intelligence}, 
  title={Principal Uncertainty Quantification With Spatial Correlation for Image Restoration Problems}, 
  year={2024},
  volume={46},
  number={5},
  pages={3321-3333},
  doi={10.1109/TPAMI.2023.3343031}}

@misc{belhasin2025uncertainty,
      title={Uncertainty-Aware {PPG-2-ECG} for Enhanced Cardiovascular Diagnosis using Diffusion Models}, 
      author={Omer Belhasin and Idan Kligvasser and George Leifman and Regev Cohen and Erin Rainaldi and Li-Fang Cheng and Nishant Verma and Paul Varghese and Ehud Rivlin and Michael Elad},
      year={2025},
      note={arXiv preprint arXiv:2405.11566},
      eprint={2405.11566},
      archivePrefix={arXiv},
      primaryClass={cs.LG},
      url={https://arxiv.org/abs/2405.11566}, 
}

@inproceedings{kendall2017uncertainties,
 author = {Kendall, Alex and Gal, Yarin},
 booktitle = {Advances in Neural Information Processing Systems},
 editor = {I. Guyon and U. Von Luxburg and S. Bengio and H. Wallach and R. Fergus and S. Vishwanathan and R. Garnett},
 pages = {},
 publisher = {Curran Associates, Inc.},
 title = {What Uncertainties Do We Need in Bayesian Deep Learning for Computer Vision?},
 url = {https://proceedings.neurips.cc/paper_files/paper/2017/file/2650d6089a6d640c5e85b2b88265dc2b-Paper.pdf},
 volume = {30},
 year = {2017}
}

@inproceedings{lakshminarayanan2017simple,
 author = {Lakshminarayanan, Balaji and Pritzel, Alexander and Blundell, Charles},
 booktitle = {Advances in Neural Information Processing Systems},
 editor = {I. Guyon and U. Von Luxburg and S. Bengio and H. Wallach and R. Fergus and S. Vishwanathan and R. Garnett},
 pages = {},
 publisher = {Curran Associates, Inc.},
 title = {Simple and Scalable Predictive Uncertainty Estimation using Deep Ensembles},
 url = {https://proceedings.neurips.cc/paper_files/paper/2017/file/9ef2ed4b7fd2c810847ffa5fa85bce38-Paper.pdf},
 volume = {30},
 year = {2017}
}

@inproceedings{zhao2026phase,
  title={{PHASE-Net}: Physics-grounded harmonic attention system for efficient remote photoplethysmography measurement},
  author={Zhao, Bo and Guo, Dan and Cao, Junzhe and Xu, Yong and Zou, Bochao and Tan, Tao and Sun, Yue and Yu, Zitong},
  booktitle={Proceedings of the IEEE/CVF Conference on Computer Vision and Pattern Recognition},
  pages={21198--21207},
  year={2026}
}

@InProceedings{yan2025physmamba,
author="Yan, Zhixin
and Zhong, Yan
and Xu, Hongbin
and Zhang, Wenjun
and Yi, Shangru
and Kang, Wenxiong
and Shu, Lin",
editor="Senn, Walter
and Sanguineti, Marcello
and Saudargiene, Ausra
and Tetko, Igor V.
and Villa, Alessandro E. P.
and Jirsa, Viktor
and Bengio, Yoshua",
title="{PhysMamba}: Synergistic State Space Duality Model for Remote Physiological Measurement",
booktitle="Artificial Neural Networks and Machine Learning -- ICANN 2025",
year="2026",
publisher="Springer Nature Switzerland",
address="Cham",
pages="128--140",
isbn="978-3-032-04555-3"
}

@inproceedings{luo2026physflow,
author = {Luo, Youchen and Sun, Zhaodong and Yang, Huiyu and Geng, Wenye and Chen, Yuwei and Li, Xiaobai},
title = {PhysFlow: Frequency-Selective Flow Matching with Dual-Stream Expert Fusion for Remote Photoplethysmography},
year = {2026},
isbn = {9798400726170},
publisher = {Association for Computing Machinery},
address = {New York, NY, USA},
url = {https://doi.org/10.1145/3805622.3810868},
doi = {10.1145/3805622.3810868},
booktitle = {Proceedings of the 2026 International Conference on Multimedia Retrieval},
pages = {2343–2351},
numpages = {9},
location = {
},
series = {ICMR '26}
}

@INPROCEEDINGS{penguin2026,
  author={Suzuki, Shuntaro and Koyama, Shuitsu and Hirano, Shinnosuke and Nagashima, Shunya},
  booktitle={ICASSP 2026 - 2026 IEEE International Conference on Acoustics, Speech and Signal Processing (ICASSP)}, 
  title={{PENGUIN}: General Vital Sign Reconstruction from PPG with Flow Matching State Space Model}, 
  year={2026},
  volume={},
  number={},
  pages={6361-6365},
  doi={10.1109/ICASSP55912.2026.11463201}}

@article{BOBBIA201982,
title = {Unsupervised skin tissue segmentation for remote photoplethysmography},
journal = {Pattern Recognition Letters},
volume = {124},
pages = {82-90},
year = {2019},
note = {Award Winning Papers from the 23rd International Conference on Pattern Recognition (ICPR)},
issn = {0167-8655},
doi = {https://doi.org/10.1016/j.patrec.2017.10.017},
url = {https://www.sciencedirect.com/science/article/pii/S0167865517303860},
author = {Serge Bobbia and Richard Macwan and Yannick Benezeth and Alamin Mansouri and Julien Dubois}
}

@INPROCEEDINGS{6926392,
  author={Stricker, Ronny and Müller, Steffen and Gross, Horst-Michael},
  booktitle={The 23rd IEEE International Symposium on Robot and Human Interactive Communication}, 
  title={Non-contact video-based pulse rate measurement on a mobile service robot}, 
  year={2014},
  volume={},
  number={},
  pages={1056-1062},
  doi={10.1109/ROMAN.2014.6926392},
    note={PURE dataset: \url{http://www.tu-ilmenau.de/neurob/data-sets/pulse}}}

@article{joshi2024ibvp,
    title={{iBVP} Dataset: RGB-Thermal rPPG Dataset with High Resolution Signal Quality Labels},
    author={Joshi, Jitesh and Cho, Youngjun},
    journal={Electronics},
    publisher={MDPI},
    volume={13},
    year={2024},
    number={7},
    article-number={1334},
    url={https://www.mdpi.com/2079-9292/13/7/1334},
    issn={2079-9292},
    doi={10.3390/electronics13071334}
}

@INPROCEEDINGS{10340857,
  author={Tang, Jiankai and Chen, Kequan and Wang, Yuntao and Shi, Yuanchun and Patel, Shwetak and McDuff, Daniel and Liu, Xin},
  booktitle={2023 45th Annual International Conference of the IEEE Engineering in Medicine \& Biology Society (EMBC)}, 
  title={{MMPD}: Multi-Domain Mobile Video Physiology Dataset}, 
  year={2023},
  volume={},
  number={},
  pages={1-5},
  doi={10.1109/EMBC40787.2023.10340857}}

@INPROCEEDINGS{efficientphys,
  author={Liu, Xin and Hill, Brian and Jiang, Ziheng and Patel, Shwetak and McDuff, Daniel},
  booktitle={2023 IEEE/CVF Winter Conference on Applications of Computer Vision (WACV)}, 
  title={{EfficientPhys}: Enabling Simple, Fast and Accurate Camera-Based Cardiac Measurement}, 
  year={2023},
  volume={},
  number={},
  pages={4997-5006},
  doi={10.1109/WACV56688.2023.00498}}

@inproceedings{xie2026physllm,
  title     = {{PhysLLM}: Harnessing Large Language Models for Cross-Modal Remote Physiological Sensing},
  author    = {Xie, Yiping and Zhao, Bo and Dai, Mingtong and Zhou, Jian-Ping and Sun, Yue and Tan, Tao and Xie, Weicheng and Shen, Linlin and Yu, Zitong},
  booktitle = {The Fourteenth International Conference on Learning Representations},
  year      = {2026},
  url       = {https://openreview.net/forum?id=aR43t8OEeW}
}

@article{horwitz2022conffusion,
      title={Conffusion: Confidence Intervals for Diffusion Models}, 
      author={Horwitz, Eliahu and Hoshen, Yedid},
      year={2022},
      journal={arXiv preprint arXiv:2211.09795},
}

@Article{s23198244,
AUTHOR = {Joshi, Jitesh and Wang, Katherine and Cho, Youngjun},
TITLE = {PhysioKit: An Open-Source, Low-Cost Physiological Computing Toolkit for Single- and Multi-User Studies},
JOURNAL = {Sensors},
VOLUME = {23},
YEAR = {2023},
NUMBER = {19},
ARTICLE-NUMBER = {8244},
URL = {https://www.mdpi.com/1424-8220/23/19/8244},
PubMedID = {37837074},
ISSN = {1424-8220},
DOI = {10.3390/s23198244}
}
}

% supplementary
\clearpage
\twocolumn[{%
  \centering
  {\Large\bfseries Supplementary Material\\[0.3em]
   RhythmFlow: Adaptive and Uncertainty-Aware Remote Photoplethysmography\\
   with Flow Matching\par}
  \vspace{1.5em}
  {\large
   Navid Hassan Zadeh\textsuperscript{1,2}\quad
   Brian MacDonald\textsuperscript{1,2}\quad
   Thi Kieu Khanh Ho\textsuperscript{1,2}\quad
   Narges Armanfard\textsuperscript{1,2}\\[0.3em]
   \textsuperscript{1}McGill University, Montreal, QC, Canada\\
   \textsuperscript{2}Mila - Quebec AI Institute, Montreal, QC, Canada\par}
  \vspace{0.4em}
  {\tt\small \{navid.hassanzadeh, brian.g.macdonald, thi.k.ho\}@mail.mcgill.ca, narges.armanfard@mcgill.ca\par}
  \vspace{2.5em}
  }]

\appendix
\renewcommand{\thefigure}{A\arabic{figure}}
\renewcommand{\thetable}{A\arabic{table}}
\renewcommand{\theequation}{A\arabic{equation}}
\setcounter{figure}{0}\setcounter{table}{0}\setcounter{equation}{0}
\renewcommand{\thealgorithm}{A\arabic{algorithm}}
\setcounter{algorithm}{0}

This supplementary material provides an extended discussion of related work
(\cref{sec:supp_related}), architecture details (\cref{sec:supp_impl}),
qualitative sampling-step examples (\cref{sec:supp_steps}), the WRAT
pseudo-code and its cost (\cref{sec:supp_wrat}), additional uncertainty-band
examples (\cref{sec:supp_bands}), the coverage of the calibrated band
(\cref{sec:supp_calib}), qualitative effects of the adaptation
(\cref{sec:supp_adapt_qual}), Bland-Altman analyses (\cref{sec:supp_ba}),
and visualizations of the shared temporal factor (\cref{sec:supp_wvis}).

\section{Extended Related Work}
\label{sec:supp_related}

This section expands the related-work paragraphs of the main paper.

\subsection{Remote Photoplethysmography Estimation}

\paragraph{Early glimpses of the pulse.}
Verkruysse \textit{et al.}~\cite{Verkruysse08} showed in 2008 that ambient light and a
consumer camera suffice to recover heart and respiration rates from facial video, over a
metre away and up to several harmonics. The green channel carried the strongest signal,
at an absorption peak of (oxy-)haemoglobin, though the pulse showed in red and blue as well. Poh \textit{et al.}~\cite{poh2010noncontact} automated the pipeline in 2010 by tracking
the face, averaging RGB over the region, and unmixing the three traces by independent
component analysis, validated against a finger BVP sensor. De Haan and Jeanne~\cite{dehaan2013chrom} reported in 2013 that blind source separation
in RGB space had met with limited success, and derived chrominance-based methods from an
analysis of how motion enters the signal. They found that chrominance beat blind source separation on stationary subjects and held up under exercise, where those methods failed. Wang \textit{et al.}~\cite{wang2017} introduced a skin reflection model in 2017 that
explains the earlier methods as different choices of projection, and derived POS from it by
projecting onto a plane orthogonal to the skin tone. All of these classical methods operate on spatially averaged colour signals, with no learning from data.

\paragraph{Learning the pulse.}
Beginning around 2018, learned estimators started to replace hand-crafted projections. Chen and McDuff~\cite{chen2018deepphys} proposed DeepPhys, the first end-to-end network for
video-based heart and breathing rate by pairing a normalized frame difference with attention
masks learned from the raw frames. Špetlík \textit{et al.}~\cite{spetlik2018hrcnn} replaced the hand-built processing chain with
a two-step network in the same year, an extractor that produces a signal from a sequence of
face images and an estimator that predicts the rate from it. Yu \textit{et al.}~\cite{yu2019physnet} proposed PhysNet a year later, a spatio-temporal network mapping raw facial video to the rPPG waveform with 3D convolutions. Niu \textit{et al.}~\cite{niu2020cvd} compressed the video instead into a multi-scale spatial-temporal map (MSTmap) by averaging colour over combinations of facial regions, and
disentangled its physiological features from head movement and lighting with a two-encoder
autoencoder architecture. Liu \textit{et al.}~\cite{liu2020mtts} turned to efficiency. They swapped 3D convolutions for temporal shifts that pass information between frames at 2D cost, and estimated pulse and respiration jointly, which brought real-time measurement to mobile devices. EfficientPhys~\cite{efficientphys} then argued that methods framed as end-to-end still
leaned on preprocessing, difference frames, landmarks, and colour transforms. It replaced them with a learned normalization over raw frames in convolutional and transformer variants.

\paragraph{Attention on the pulse.}
Yu \textit{et al.}~\cite{yu2022physformer} proposed
PhysFormer, a video transformer that aggregates long-range spatio-temporal context with
temporal-difference convolutions inside its attention. Zou \textit{et al.}~\cite{zou2025rhythmformer} exploited the quasi-periodic nature of rPPG in RhythmFormer. Attention is sparsified based on periodicity through temporal multi-scale partitioning. It reuses PhysFormer's temporal difference convolutions and adds a fusion stem that merges frame differences with the raw frames so attention sees the pulse variation directly. Gupta \textit{et al.}~\cite{gupta2023radiant} fed signal embeddings rather than image embeddings to a transformer in RADIANT. The temporal colour trace of each facial region is
projected into an embedding, which they argue better suppresses irrelevant noise. Joshi \textit{et al.}~\cite{joshi2024factorizephys} instead derived attention jointly across spatial, temporal, and channel dimensions through nonnegative matrix factorization. They introduced FSAM, a lightweight factorization-based attention module, and FactorizePhys, a compact 3D-CNN built around it to estimate rPPG.

\paragraph{State of the pulse.}
State-space models followed. Zou \textit{et al.}~\cite{zou2024rhythmmamba} approached rPPG as a time series task in RhythmMamba by modelling the periodic variations in pulse waves as state transitions to capture long-range dependencies at linear complexity. Yan \textit{et al.}~\cite{yan2025physmamba} handled rPPG via state
space duality in PhysMamba, whose cross-attention pathway receives
multi-scale queries from the self-attention pathway. Wang \textit{et al.}~\cite{wang2025merppg} proposed ME-rPPG, a memory-efficient algorithm
built on temporal-spatial state space duality. It trains on extended video sequences and
runs inference at low latency with minimal overhead. Across all of these, each video still maps to exactly one waveform, with no view of the plausible alternatives and no measure of confidence.

\paragraph{Generating the pulse.}
Generative formulations answer this by sampling from the conditional distribution of plausible waveforms rather than regressing a single estimate. The work so far follows two routes, refining an extracted signal or generating from hand-crafted maps. PulseGAN~\cite{song2021pulsegan} refines a rough chrominance waveform adversarially and DiffPhys~\cite{diffphys2024} raises the SNR of an extracted signal with conditional diffusion, so both inherit whatever the upstream extractor has lost.
Dual-GAN~\cite{lu2021dualgan} and PhysDiff~\cite{qian2025physdiff} instead generate from
spatial-temporal maps such as the MSTmap~\cite{niu2020cvd}, whose region averaging strips
the spatial detail video-native backbones exploit. Within this lineage, no method operates on the video itself, and none reads the spread of its samples as an uncertainty. \rhythmflow{} closes both gaps by generating from the video rather than a hand-crafted map and reading the sample spread as a calibrated uncertainty.

\subsection{Flow Matching}
Flow matching~\cite{lipman2023flowmatching} trains a velocity field that transports a
simple prior to the data, learned by regressing the velocity along a continuous
interpolation between the two. Rectified flow~\cite{liu2023rectifiedflow} trains the velocity toward straight-line paths, so a few forward-Euler steps integrate
them accurately where curved diffusion trajectories need many. This few-step sampling is what makes a generative formulation competitive with deterministic regressors on inference cost. In physiological sensing, PENGUIN~\cite{penguin2026} applies
optimal-transport flow matching to vital-sign reconstruction, but
conditions on contact PPG to generate other signals such as ECG rather than
recovering the pulse from video. In recent concurrent work, Luo \etal{} proposed PhysFlow~\cite{luo2026physflow} (ICMR 2026), which also formulates rPPG as flow matching, through a frequency-selective wavelet loss and
dual-stream velocity estimation. Its conditioning follows the map-based
lineage above. The video is spatially averaged into an STMap-style volume
of facial ROIs, complemented by rough CHROM, POS, and PBV traces, and it
reports point estimates, without predictive uncertainty or test-time
adaptation. \rhythmflow{} instead conditions on the video itself through
paired image-plane and UV views, turns repeated draws into a calibrated
per-window band (\cref{sec:uq}), and applies label-free test-time
adaptation (\cref{sec:tta}). We read this convergence on flow matching as
evidence the formulation suits rPPG.

\subsection{Input Representations}
The main paper motivates our paired input in the introduction. We expand the
surrounding work here. Most video-native methods read image-plane
RGB~\cite{chen2018deepphys,yu2022physformer,zou2025rhythmformer}, which is not
anatomically stable. Head motion drags each facial point across the sensor grid, so a
fixed pixel stops tracking a fixed location, and the pulse signal arrives entangled
with the motion that displaces it. The backbone is then left to disentangle the two. An alternative is to
remove the drift from the input itself. Cantrill
\textit{et al.}~\cite{cantrill2024uvrppg} warp each frame onto a canonical UV layout
from a fitted 3D mesh, so every facial location holds the same coordinate across
frames. This removes rigid head motion before the network and improves cross-dataset
robustness on motion-heavy benchmarks. The unwrapping is not free, however. The UV
layout discards what the frame retains, such as the background, neck, and oblique periphery, and this content is not irrelevant. Nowara \textit{et al.}~\cite{nowara2021benefit}
show the discarded regions suffer the same motion, illumination, and sensor corruptions as the
skin, and can serve as a noise reference. The unwrapping also removes head motion that is itself
an observable cue, so the illumination changes that motion induces remain in the
texture while the motion that explains them does not. The two representations are
therefore complementary rather than competing. The image plane retains the periphery
and the motion context, and the UV layout supplies anatomically stable coordinates
that spare the backbone part of the disentanglement. \rhythmflow conditions on both
jointly, which to our knowledge no prior rPPG method does.

\subsection{Test-Time Adaptation}
Test-time adaptation (TTA) tunes a source-trained model on unlabelled target data during
inference. TENT~\cite{wang2021tent} minimizes the entropy of the model's predictions by
updating only normalization parameters. EATA~\cite{niu2022eata} restricts these updates
to reliable, non-redundant samples to avoid drift. CoTTA~\cite{wang2022cotta} averages
predictions over augmented views into pseudo-labels and stochastically restores weights
toward the source model. However, these methods cannot directly transfer to rPPG estimation. Entropy is defined over a categorical output, not a regressed waveform. Pseudo-labelling from augmented views works only when the augmentation leaves the label unchanged. rPPG offers a restricted set of such augmentations, since the pulse is a sub-pixel colour variation that appearance and colour variations risk disturbing.

TTA for rPPG is more recent and less settled. Meta-rPPG~\cite{lee2020metarppg} takes unlabelled samples at deployment for self-supervised weight adjustment, using a synthetic gradient generator and prototypical distance minimization, both learned during training. Bi-TTA~\cite{li2024bitta} adapts a pretrained model with self-supervision from spatial and temporal consistency priors. It encourages consistency across facial regions and under small temporal shifts. Chu \textit{et al.}~\cite{chu2025remember} extend test-time adaptation to continually shifting targets by freezing physiology-related parameters and preemptively adapting to a simulated future domain. Liang \textit{et al.}~\cite{liang2024continual} address domain-incremental rPPG by finetuning adapters on a frozen backbone and using style and noise prototypes from previous tasks to mitigate catastrophic forgetting. As such, TTA for rPPG has so far been based on invariance or on supervision meta-learned in
training. We instead use an equivariance. Heart rate transforms exactly and invertibly under temporal resampling, so a prediction on a rescaled clip is not merely consistent with the original but prescribed by it, and the discrepancy is a supervised error signal with a known target. Pseudo-labelling becomes available to rPPG once the label change is known and
invertible. The relation itself is established in rPPG, but only at training time for contrastive learning~\cite{gideon2021way,yang2023simper} or as augmentation to widen the heart-rate range~\cite{zou2025rhythmformer}. To our knowledge, we are the first to turn it into test-time supervision. 

\subsection{Predictive Uncertainty}
Most rPPG methods are deterministic. The model maps a video to a single waveform, with no measurement of confidence attached. Two standard approaches provide it. The network can predict its own uncertainty alongside the estimate~\cite{kendall2017uncertainties}, or several networks are trained and their variation is read as uncertainty~\cite{lakshminarayanan2017simple}. Both change the
training recipe. A generative model supplies this measure inherently, since repeated samples from one input mark where its plausible outputs vary, and imaging inverse problems have built
calibrated uncertainty regions from such samples~\cite{belhasin2023principal}. Conffusion~\cite{horwitz2022conffusion} constructs a confidence interval
around each generated pixel of a diffusion model for image-to-image tasks
such as super-resolution and inpainting, first by drawing multiple samples
and calculating their bounds, and then by fine-tuning a pre-trained
diffusion model to predict the interval bounds in a single forward pass. In rPPG, PhysDiff~\cite{qian2025physdiff} draws several hypotheses and keeps the most
spectrally stable, so the spread informs the choice of output but is not reported
as an uncertainty. The nearest use of a sample cloud is in contact PPG. Belhasin \textit{et al.}~\cite{belhasin2025uncertainty} convert a measured PPG signal into many plausible ECG waveforms with a diffusion model, and display the spread as a per-instant interval. Both input and output differ from ours. They map measured PPG to ECG, whereas we recover the pulse from video and the uncertainty is over the estimate itself. To our knowledge, \rhythmflow{} is the first to turn the samples of a generative rPPG model into a band over the pulse waveform, its width varying per instant and its coverage calibrated per window.

\section{Architecture Details}
\label{sec:supp_impl}
The flow time $t$ is embedded as a $d_c$-dimensional sinusoid ($d_c{=}128$)
through a two-layer SiLU MLP, and $\mathbf{x}_t$ through a Conv1d of kernel
$3$ with $d_c$ output channels. Their sum is projected to the backbone width
$d_0{=}64$ and broadcast over $(h,w)$ to $[\,B,d_0,T,h,w\,]$. In the video
conditioning, a $1{\times}1{\times}1$ Conv3d halves each stream to $32$
channels and the two concatenate back to $64$ before injection.

\section{Sampling-Step Examples}
\label{sec:supp_steps}
\begin{figure*}[t]
  \centering
  \begin{subfigure}{0.49\linewidth}
    \includegraphics[width=\linewidth]{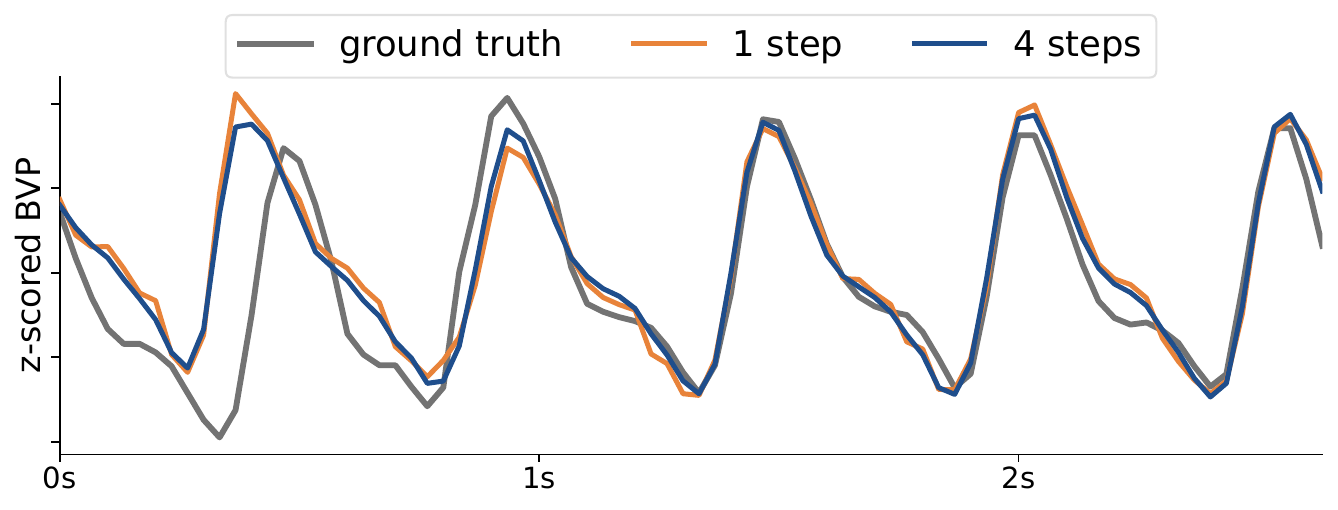}
    \caption{UBFC-rPPG}
  \end{subfigure}
  \hfill
  \begin{subfigure}{0.49\linewidth}
    \includegraphics[width=\linewidth]{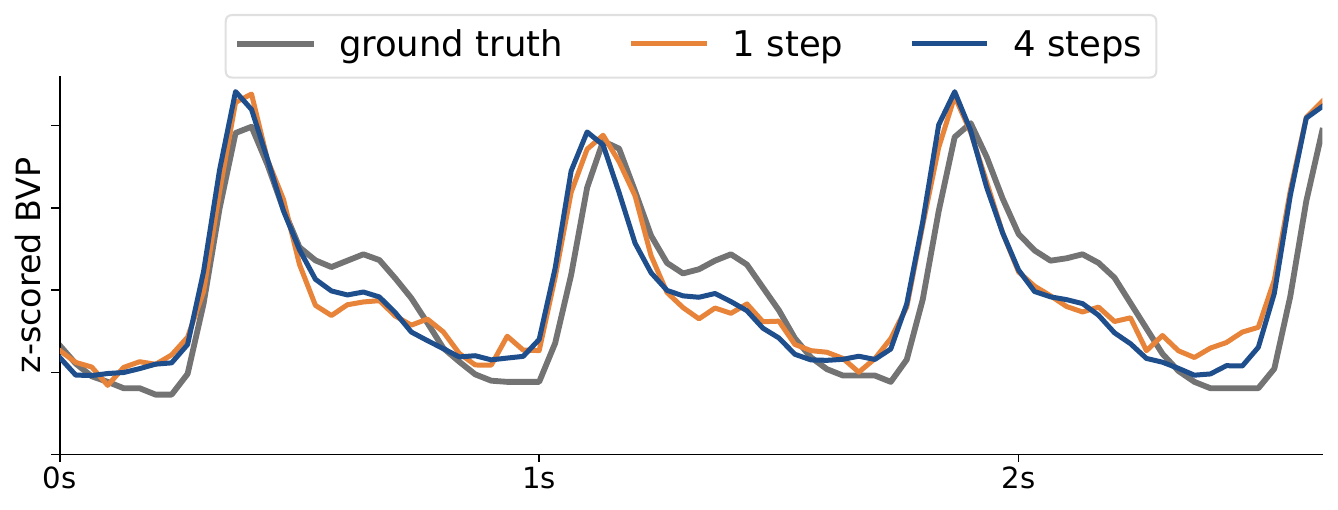}
    \caption{PURE}
  \end{subfigure}
  \vspace{0.5em}
  \begin{subfigure}{0.49\linewidth}
    \includegraphics[width=\linewidth]{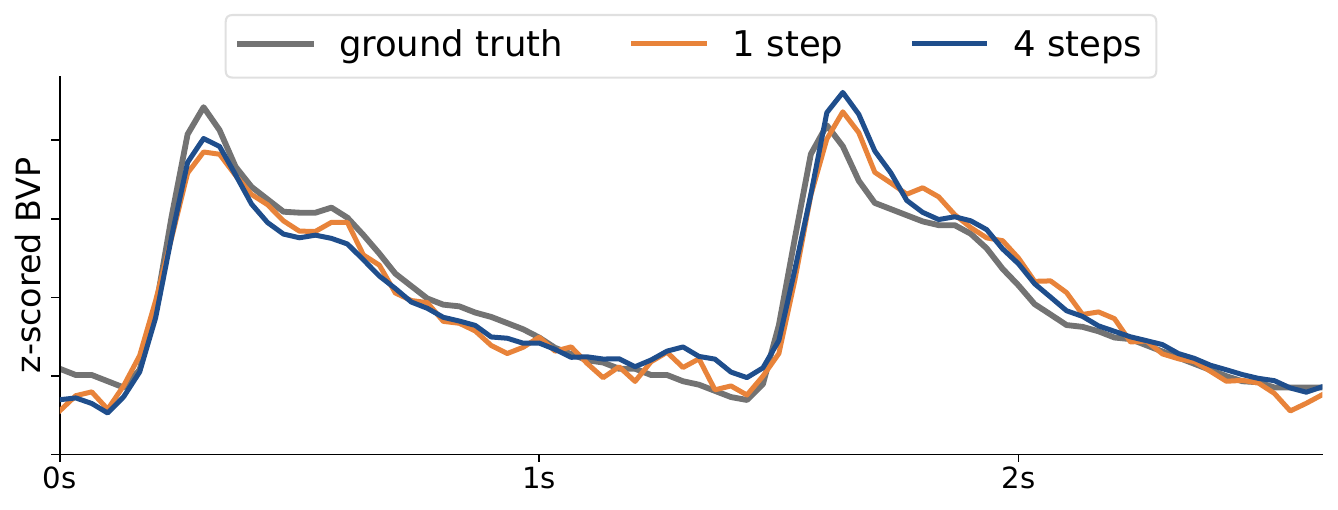}
    \caption{PURE}
  \end{subfigure}
  \hfill
  \begin{subfigure}{0.49\linewidth}
    \includegraphics[width=\linewidth]{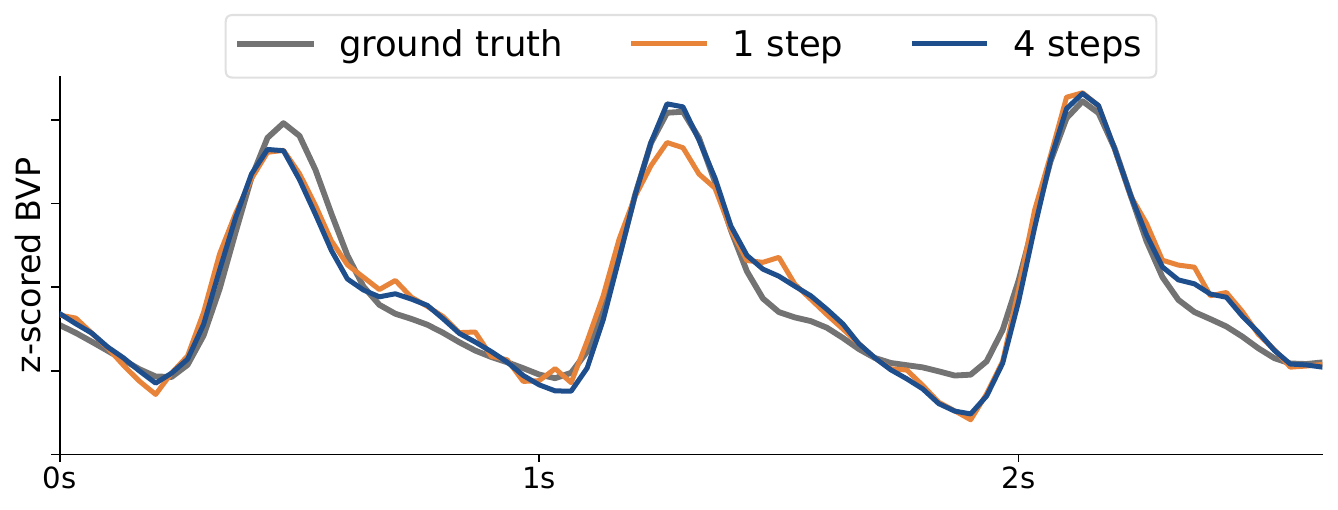}
    \caption{iBVP}
  \end{subfigure}
  \vspace{0.5em}
  \begin{subfigure}{0.49\linewidth}
    \includegraphics[width=\linewidth]{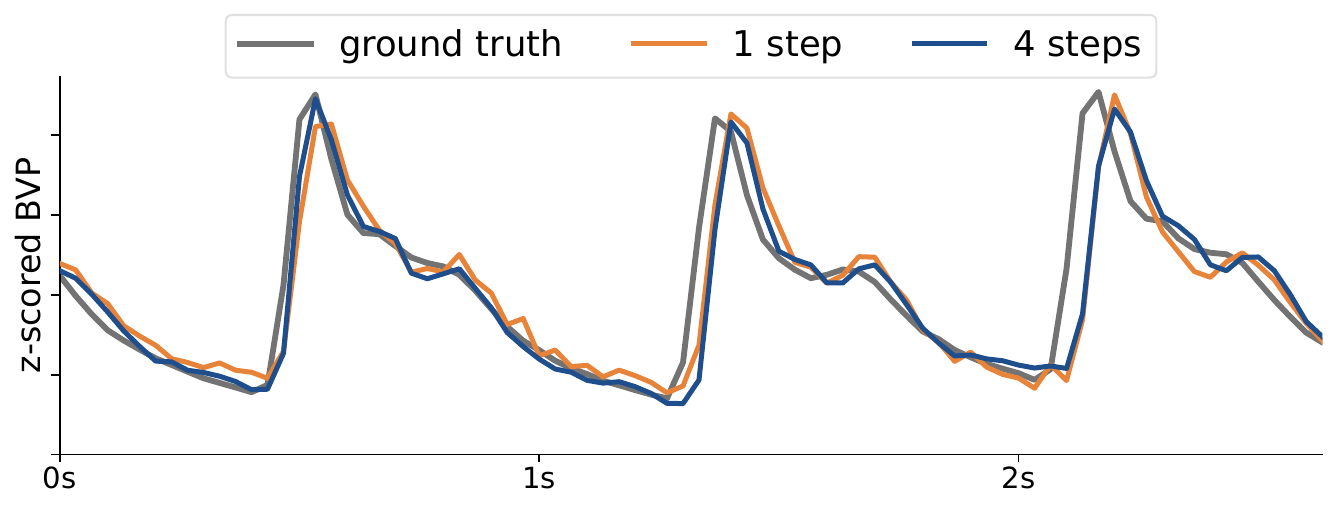}
    \caption{MMPD}
  \end{subfigure}
  \hfill
  \begin{subfigure}{0.49\linewidth}
    \includegraphics[width=\linewidth]{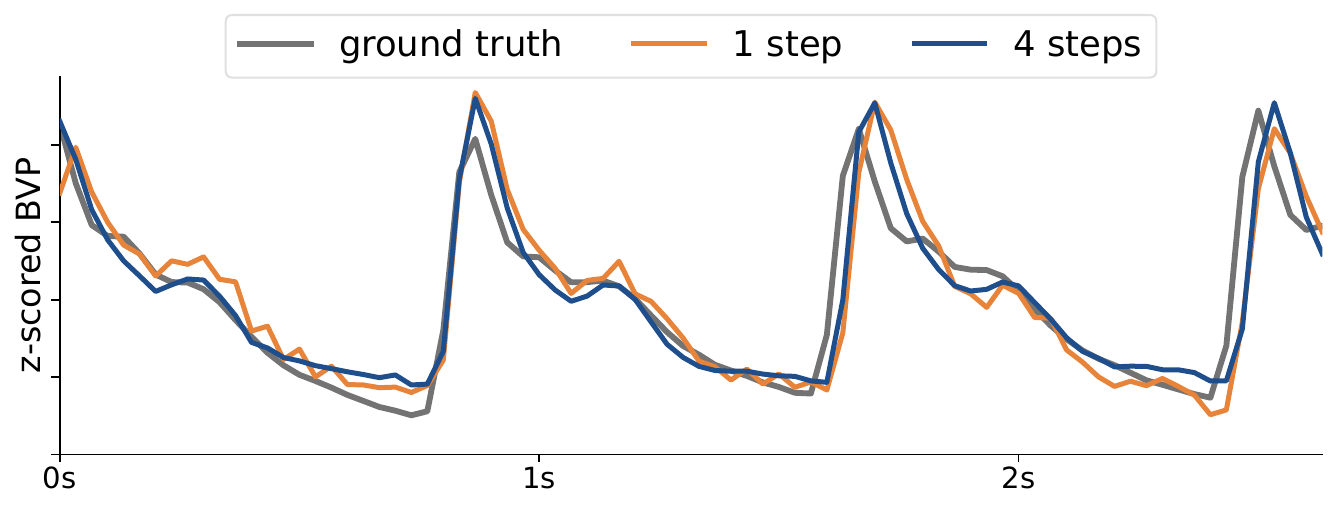}
    \caption{MMPD}
  \end{subfigure}
  \caption{Sampling steps on test windows from the four datasets. One step
  already tracks the pulse and four refine the waveform, matching
  \cref{tab:steps}.}
  \label{fig:supp_steps}
\end{figure*}

\Cref{fig:supp_steps} shows test windows from all four datasets sampled at
$N{=}1$ and $N{=}4$ Euler steps against the ground truth. One step already
tracks the pulse timing. The added steps sharpen the waveform detail,
consistent with \cref{tab:steps}, where HR error is almost flat in $N$ and
most of the signal-level gains arrive by $N{=}4$.

\begin{algorithm}[t]
\caption{WRAT Pseudo Labels.}
\label{alg:wrat_pseudo}
\begin{algorithmic}[1]
\Require frozen RhythmFlow, unlabelled target video. Physiological band
$[h_{\min}, h_{\max}] = [30, 180]$\,bpm
\State $T \gets 160$ \Comment{model window length}
\State carve set $\mathcal{W}$ of length-$2T$ windows from each recording
\State $\hat{\mathbf{p}}_W \gets \Call{RhythmFlow}{W}$ for all $W \in \mathcal{W}$
\State $\mathcal{W}^\star \gets$ subset of $\mathcal{W}$ with top-SNR $\hat{\mathbf{p}}_W$
\ForAll{$W \in \mathcal{W}^\star$}
  \State $\hat h \gets$ FFT-peak rate of $\hat{\mathbf{p}}_W$
  \State $\mathcal{F}_0 \gets \{0.7,\, 0.8,\, 0.9,\, 1.0,\, 1.1,\, 1.2,\, 1.25\}$
  \State $\mathcal{F} \gets \{\, r \in \mathcal{F}_0 : r\hat h \in [h_{\min}, h_{\max}] \,\}$
  \ForAll{$r \in \mathcal{F}$,\; $a \in \{\text{start}, \text{mid}, \text{end}\}$}
    \State $S \gets rT$-frame span of $W$ at anchor $a$
    \State $S' \gets \Call{Resample}{S,\, T}$
    \State $\hat{\mathbf{y}} \gets \Call{RhythmFlow}{S'}$
    \State $\tilde{\mathbf{y}}_{r,a} \gets \Call{Resample}{\hat{\mathbf{y}},\, rT}$
    \State $\tilde{\mathbf{y}}_{r,a} \gets \Call{Z-Score}{\tilde{\mathbf{y}}_{r,a}}$\EndFor
  \State $\bar{\mathbf{y}}[t] \gets$ mean of the $\tilde{\mathbf{y}}_{r,a}$ covering frame $t$
  \State $\bar{\mathbf{y}} \gets \Call{Z-Score}{\textsc{BandPass}(\mathrm{detrend}(\bar{\mathbf{y}}))}$
  \State crop $\bar{\mathbf{y}}$ and $W$ to their middle $T$ frames
  \State add $(W,\, \bar{\mathbf{y}})$ to $\mathcal{D}$
\EndFor
\State \Return pseudo-label set $\mathcal{D}$
\end{algorithmic}
\end{algorithm}

\section{WRAT Pseudo-code}
\label{sec:supp_wrat}
\Cref{alg:wrat_pseudo} summarizes how the pseudo-labels are built. The
idea is that rescaled copies of the same window must agree on the
underlying pulse once mapped back to their spans, so their average
cancels the errors of any single prediction. The cleaned middle $T$
frames of this average give the pseudo-label $\bar{\mathbf{y}}$. Each
pseudo-label is additionally averaged over three sampling seeds of
\cref{alg:wrat_pseudo}, sign-aligned before the mean. The pairs
$(W, \bar{\mathbf{y}})$ are then used to adapt the model on the target
domain. We update only the normalization layers of the video
conditioning and train them on the objective of \cref{eq:objective}
with $\bar{\mathbf{y}}$ as the target. Adaptation is performed once per
source--target pair, as a single pass over the pseudo-label set
$\mathcal{D}$ built from the unlabelled target videos (Adam,
$\mathrm{lr}{=}10^{-4}$, batch size 4, gradient clipping at norm 1).
Windows are of length $2T$ with stride $T$ and only the highest-SNR
fraction of windows is kept, one draw is taken per rescaled copy, $1\%$ of the adapted
weights are stochastically restored to their source values after each
step, and the revert margin of the cross-view check is $0.02$. The
check of \cref{sec:tta} is evaluated before and after the adaptation
pass, the adapted weights are then held fixed, and all $+$WRAT results
in \cref{tab:cross} come from this one adaptation, with no per-clip,
online, or repeated updates. The full implementation is in the
released code.

\Cref{tab:supp_wrat_cost} reports the cost of this adaptation between UBFC-rPPG and PURE in both directions, measured on an RTX A5500 and including data loading. Carving cuts the target videos into $2T$-frame windows, so that sped-up copies have the frames they need, and ranking keeps the windows whose frozen prediction has the highest SNR. Building the pseudo-labels runs the frozen model on the rescaled copies of each kept window and averages the mapped-back predictions over three sampling seeds, which takes most of the time. The adaptation pass then trains the normalization layers on these pseudo-labels. The adaptation updates $1024$ parameters in eight normalization layers and runs once.
 
\begin{table}[t]
\centering
\footnotesize
\setlength{\tabcolsep}{4pt}
\begin{tabular}{@{}l c c@{}}
\toprule
 & UBFC\,$\rightarrow$\,PURE & PURE\,$\rightarrow$\,UBFC \\
\midrule
Pseudo-label windows (count) & 173 & 110 \\
Carving and ranking windows (min) & 1.9 & 1.3 \\
Pseudo-labels, three seeds (min) & 12.2 & 10.8 \\
Adaptation pass (min) & 1.6 & 1.6 \\
Total (min) & 15.8 & 13.7 \\
\bottomrule
\end{tabular}
\caption{\textbf{Cost of one WRAT adaptation} on a single RTX A5500, including data loading. UBFC here is short for UBFC-rPPG.}
\label{tab:supp_wrat_cost}
\end{table}

\section{Uncertainty Band Examples}
\label{sec:supp_bands}
\begin{figure*}[p]
\centering
\includegraphics[width=0.85\textwidth]{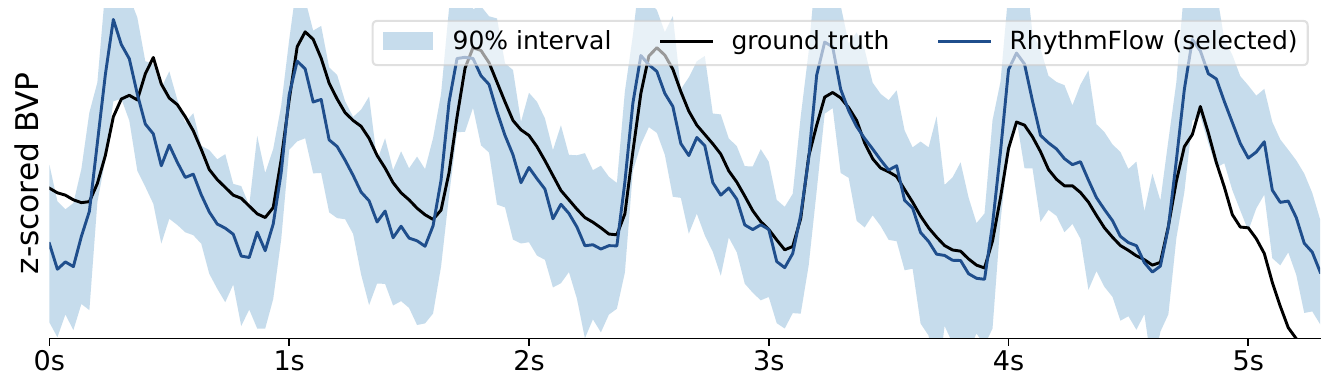}\\[25pt]
\includegraphics[width=0.85\textwidth]{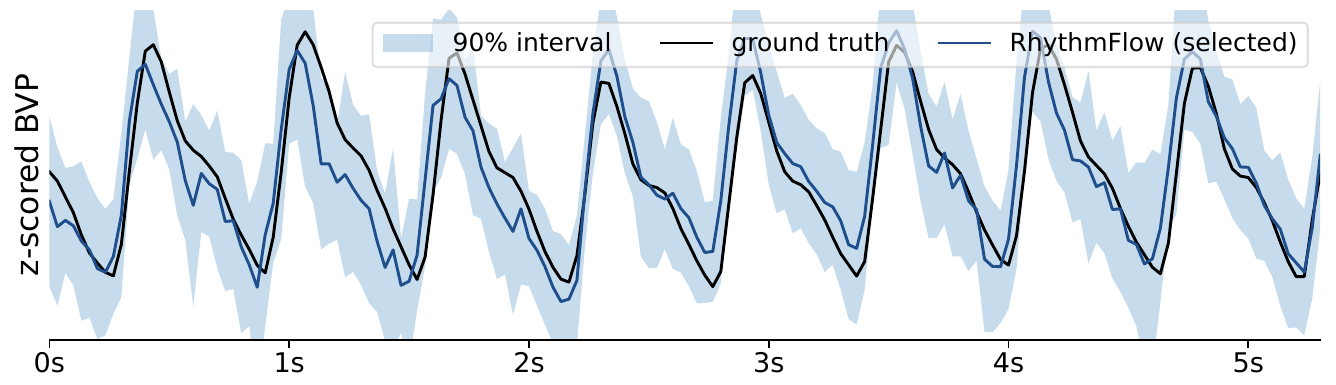}\\[25pt]
\includegraphics[width=0.85\textwidth]{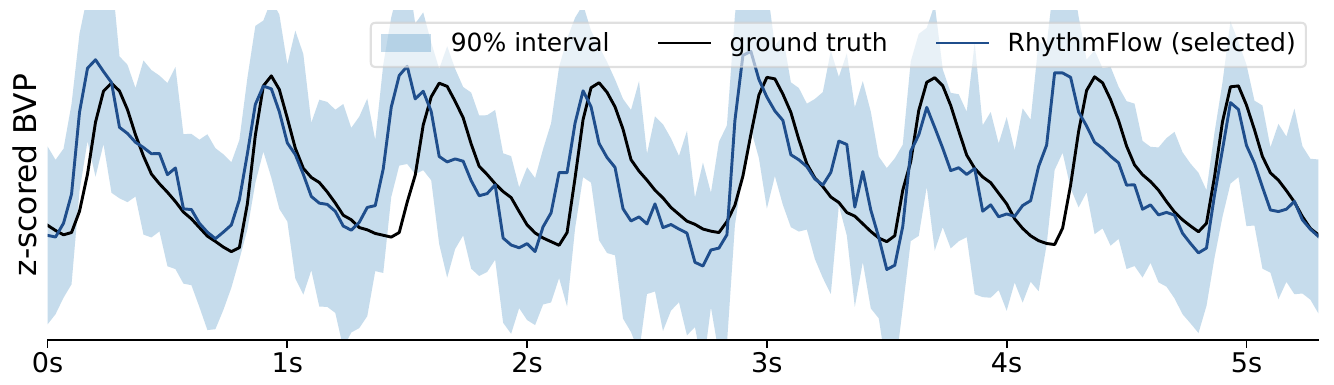}\\[25pt]
\includegraphics[width=0.85\textwidth]{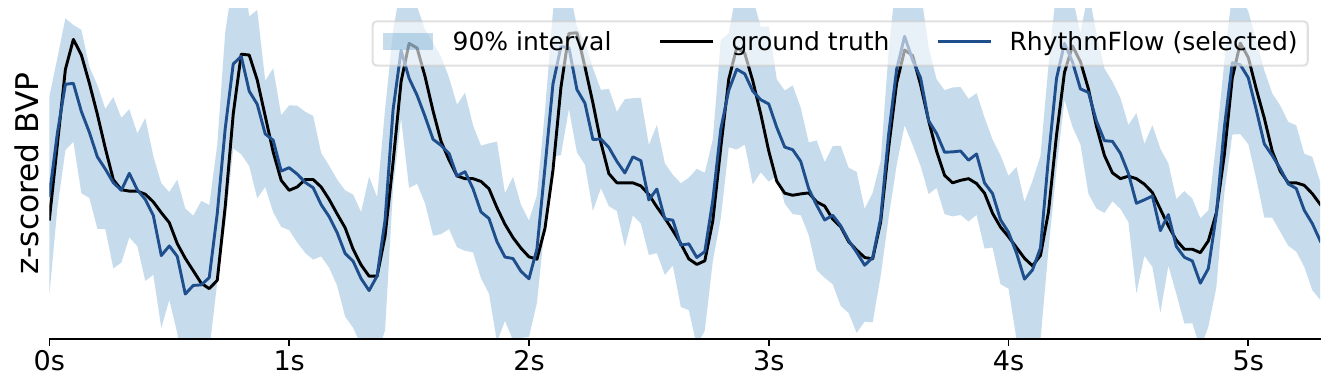}
\caption{Uncertainty bands for the intra-dataset setting on UBFC-rPPG.}
\label{fig:supp_bands_ubfc}
\end{figure*}

\begin{figure*}[p]
\centering
\includegraphics[width=0.85\textwidth]{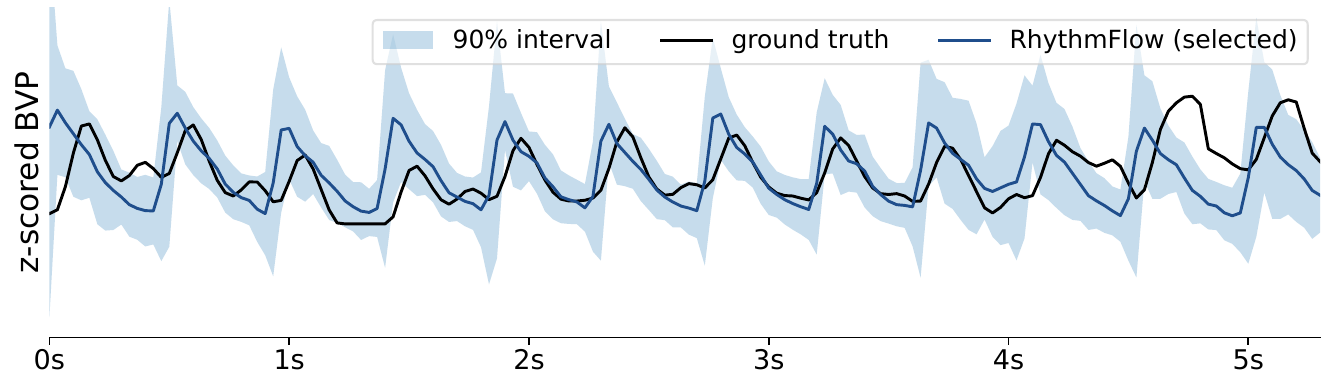}\\[25pt]
\includegraphics[width=0.85\textwidth]{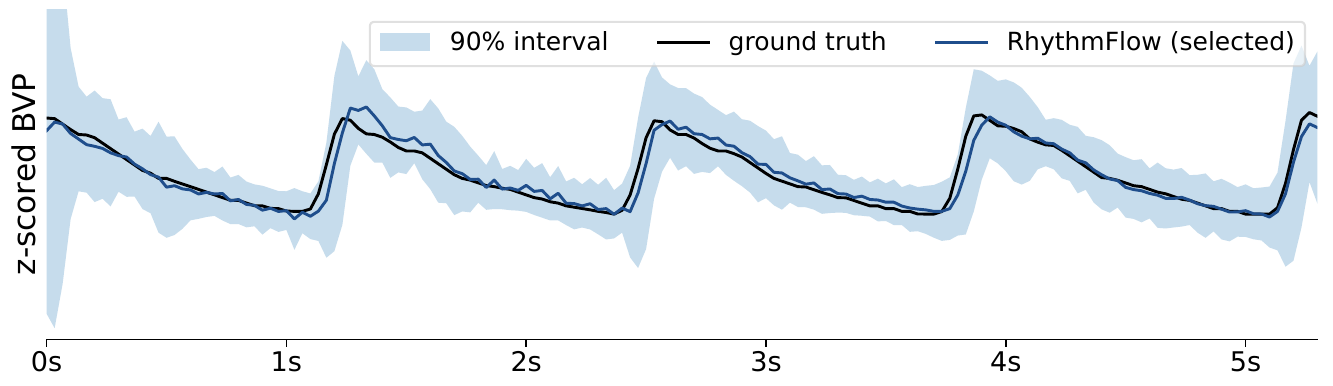}\\[25pt]
\includegraphics[width=0.85\textwidth]{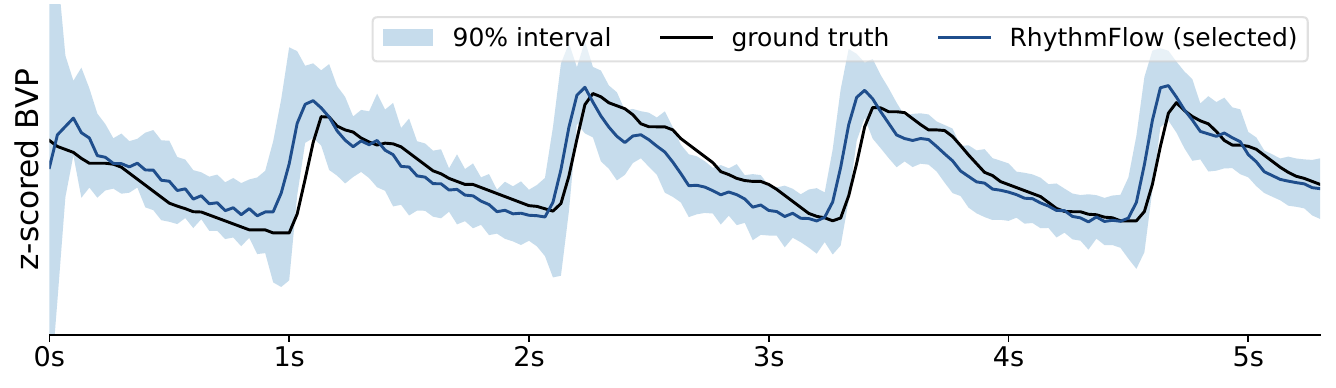}\\[25pt]
\includegraphics[width=0.85\textwidth]{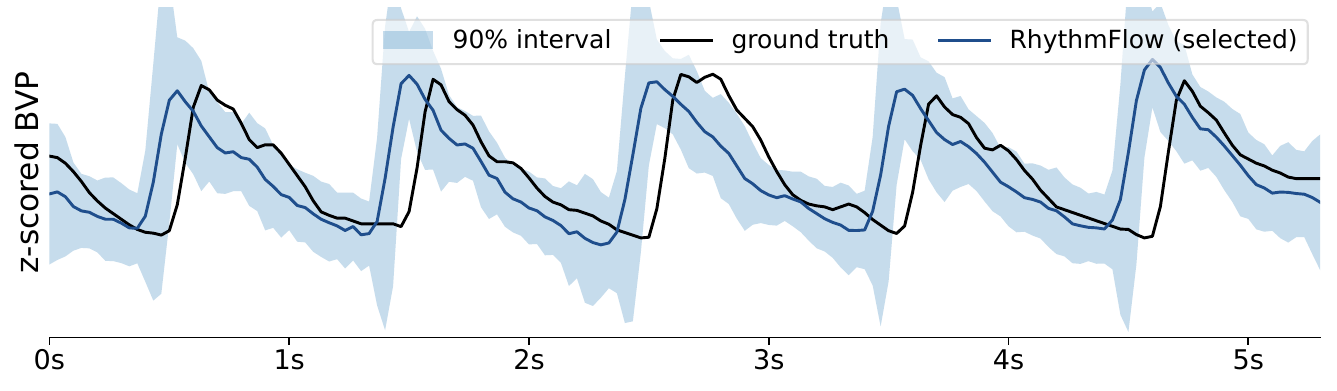}
\caption{Uncertainty bands for the intra-dataset setting on PURE.}
\label{fig:supp_bands_pure}
\end{figure*}

\begin{figure*}[p]
\centering
\includegraphics[width=0.85\textwidth]{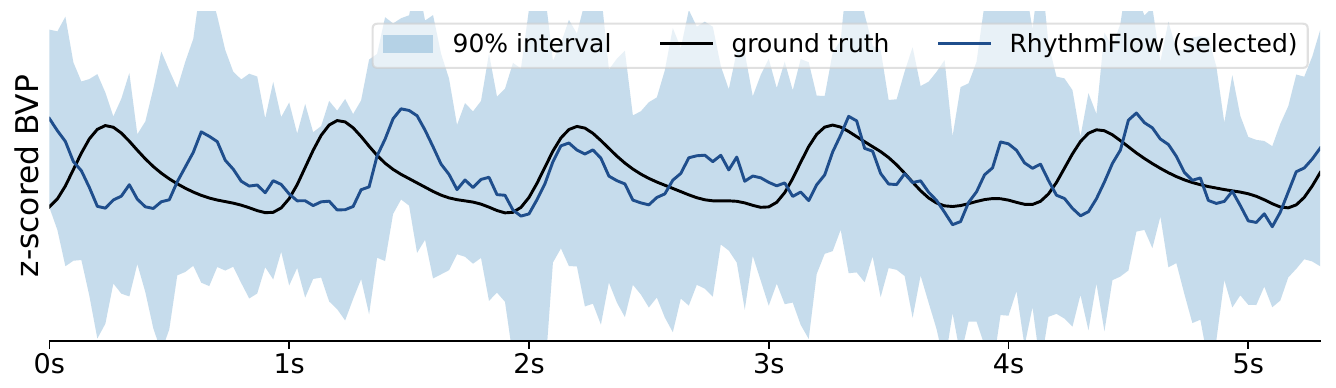}\\[25pt]
\includegraphics[width=0.85\textwidth]{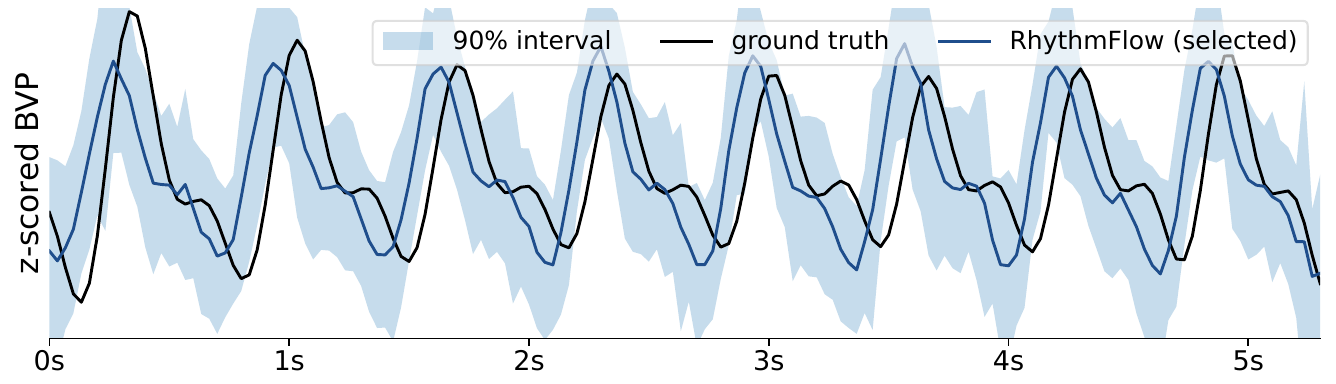}\\[25pt]
\includegraphics[width=0.85\textwidth]{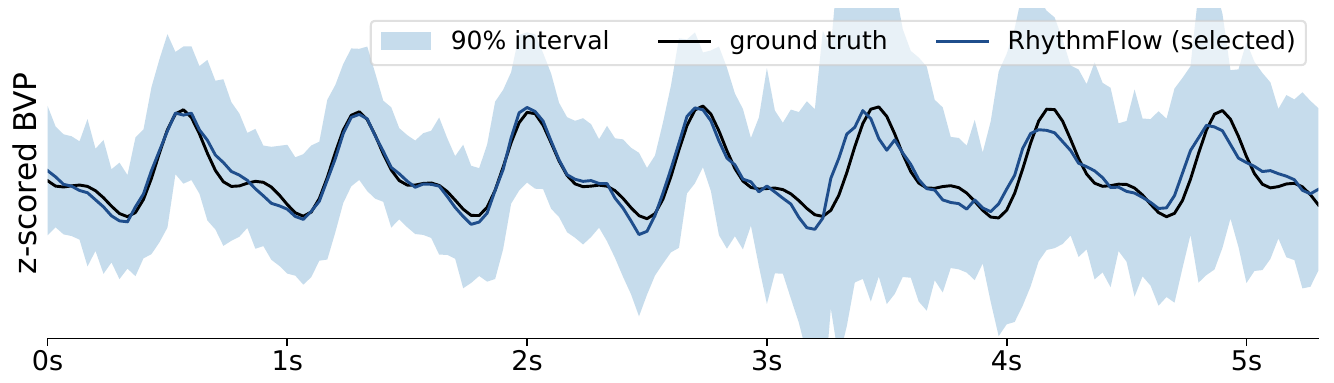}\\[25pt]
\includegraphics[width=0.85\textwidth]{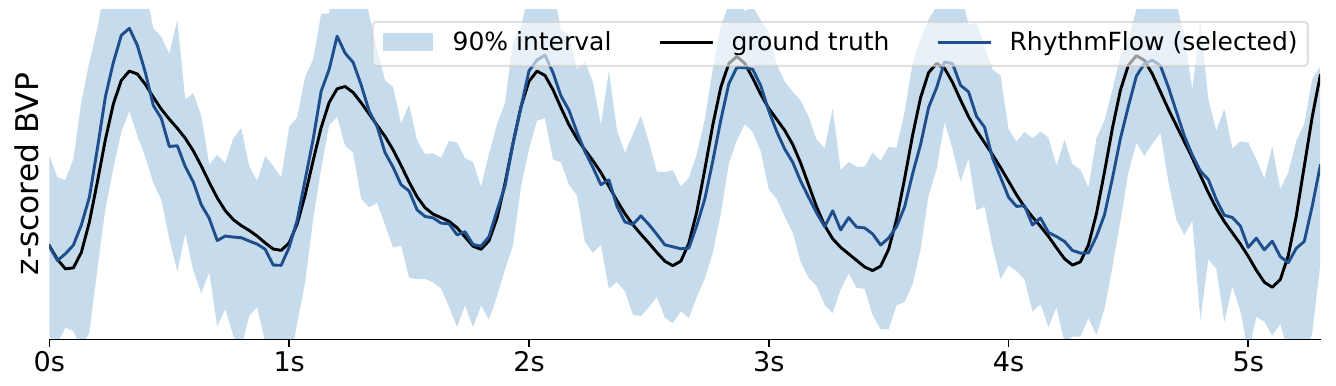}
\caption{Uncertainty bands for the intra-dataset setting on iBVP.}
\label{fig:supp_bands_ibvp}
\end{figure*}

\begin{figure*}[p]
\centering
\includegraphics[width=0.85\textwidth]{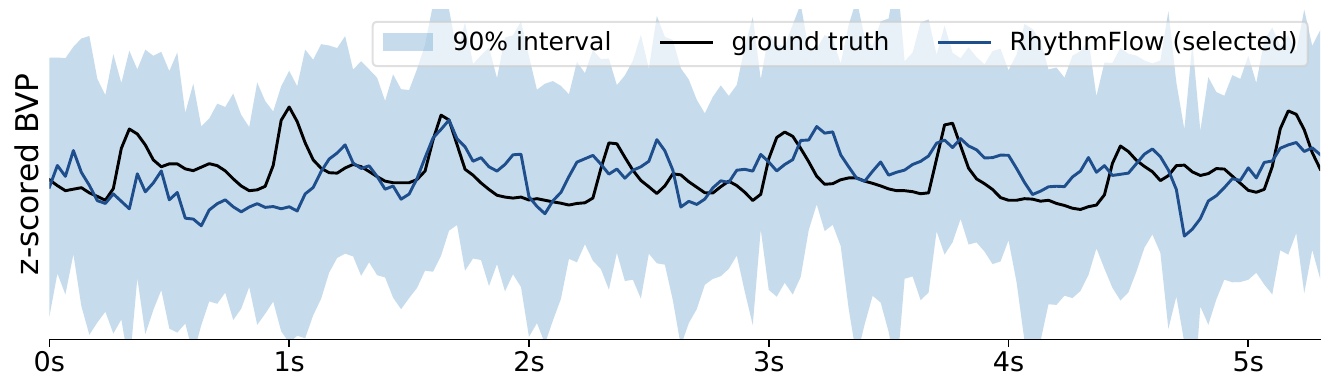}\\[25pt]
\includegraphics[width=0.85\textwidth]{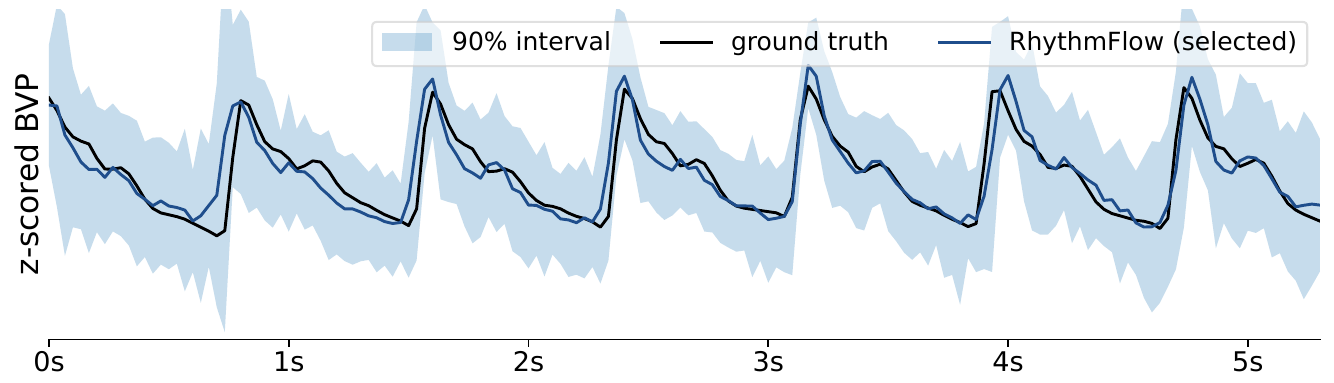}\\[25pt]
\includegraphics[width=0.85\textwidth]{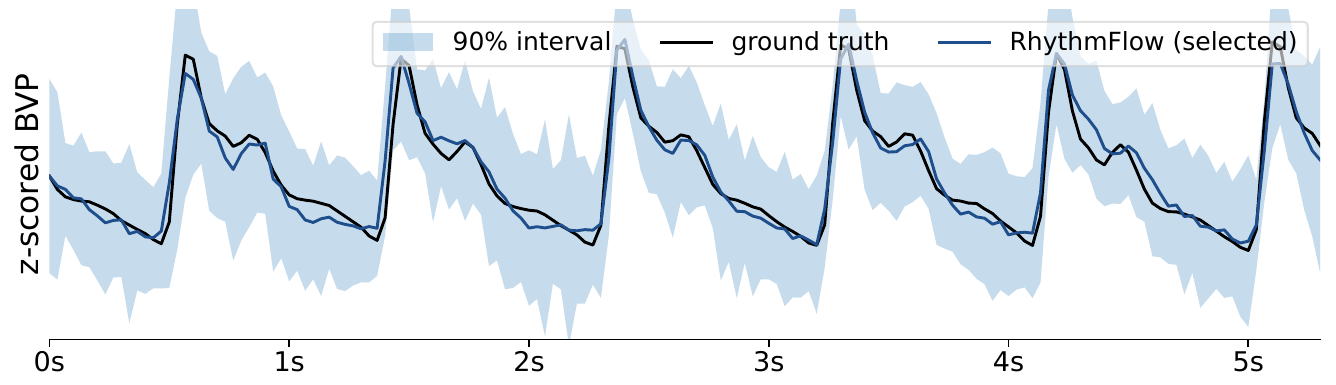}\\[25pt]
\includegraphics[width=0.85\textwidth]{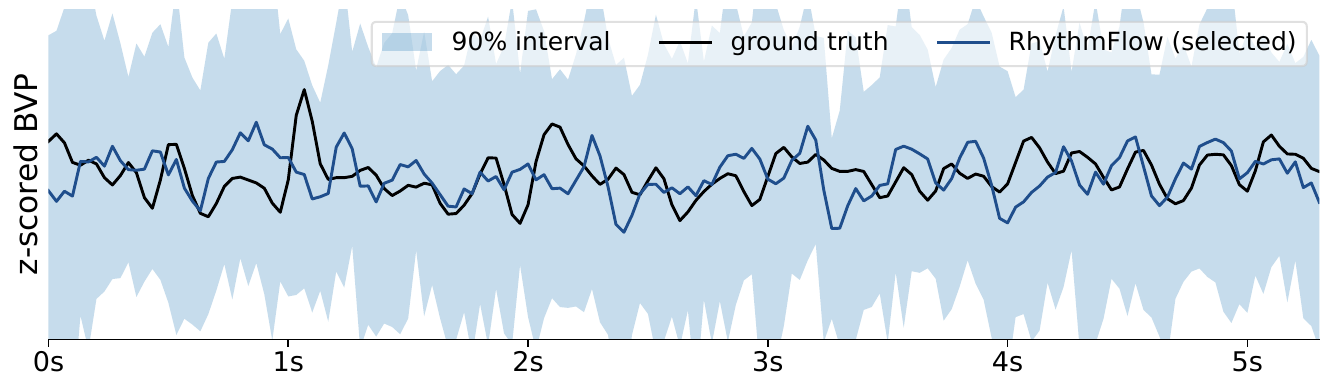}
\caption{Uncertainty bands for the intra-dataset setting on MMPD.}
\label{fig:supp_bands_mmpd}
\end{figure*}

\begin{figure*}[p]
\centering
\includegraphics[width=0.85\textwidth]{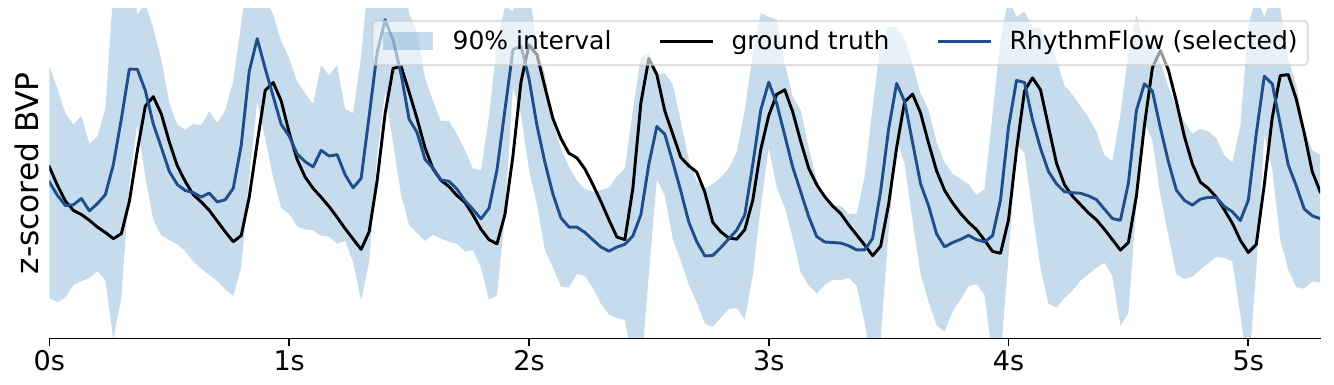}\\[25pt]
\includegraphics[width=0.85\textwidth]{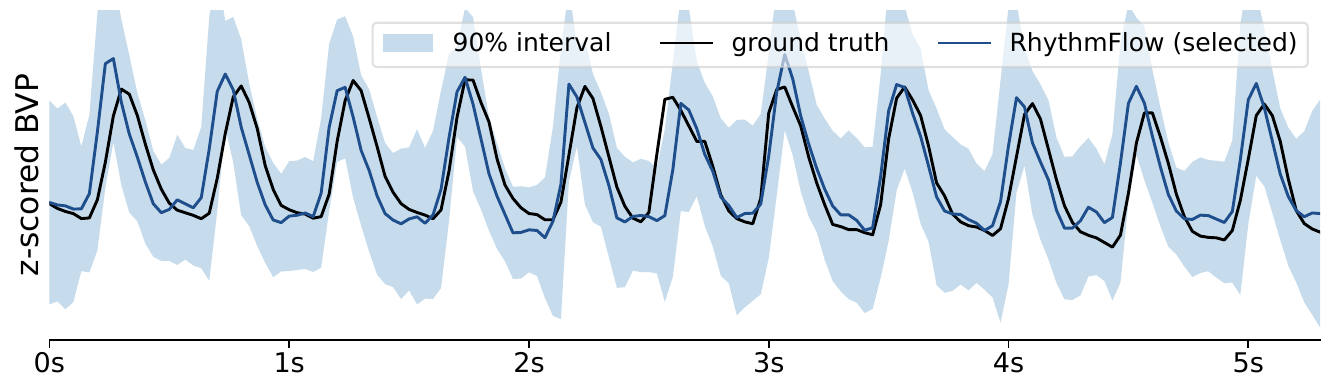}\\[25pt]
\includegraphics[width=0.85\textwidth]{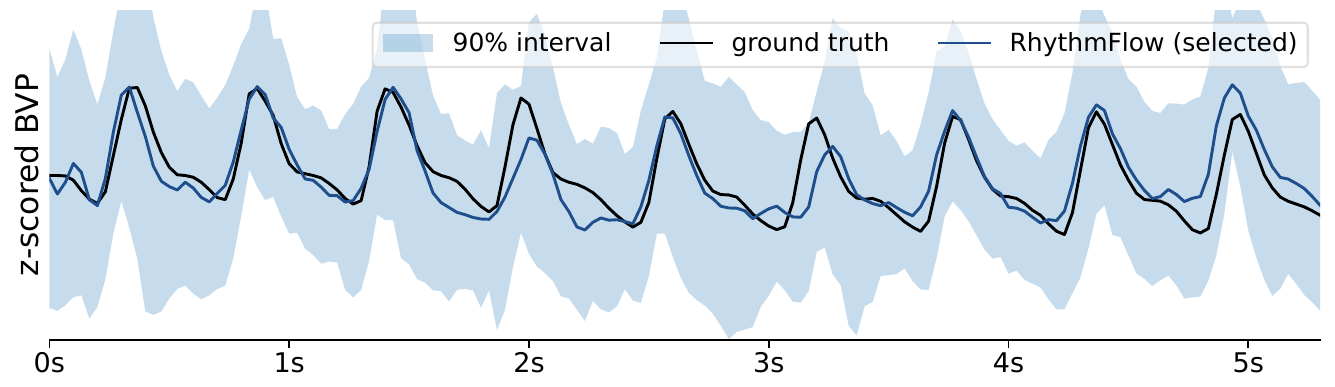}\\[25pt]
\includegraphics[width=0.85\textwidth]{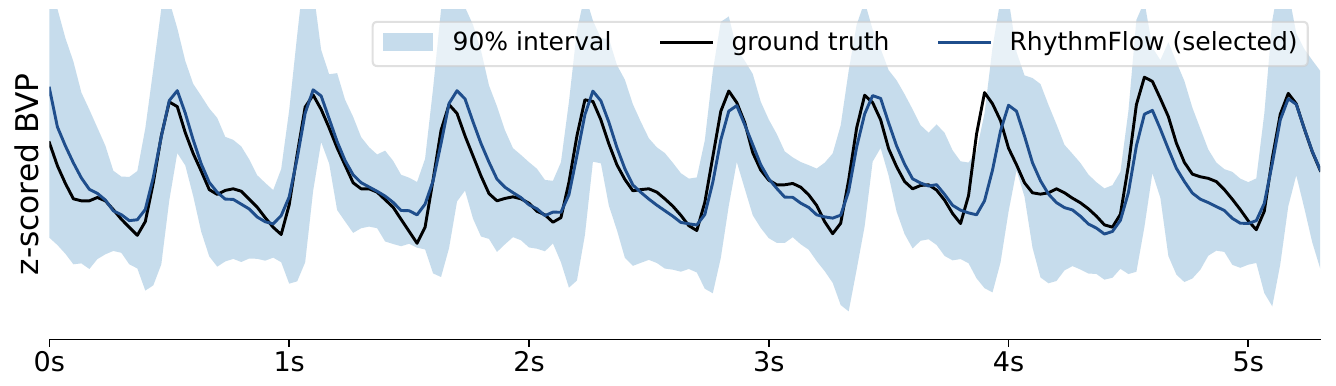}
\caption{Uncertainty bands for the cross-dataset setting on PURE to UBFC-rPPG.}
\label{fig:supp_bands_pure_ubfc}
\end{figure*}

\begin{figure*}[p]
\centering
\includegraphics[width=0.85\textwidth]{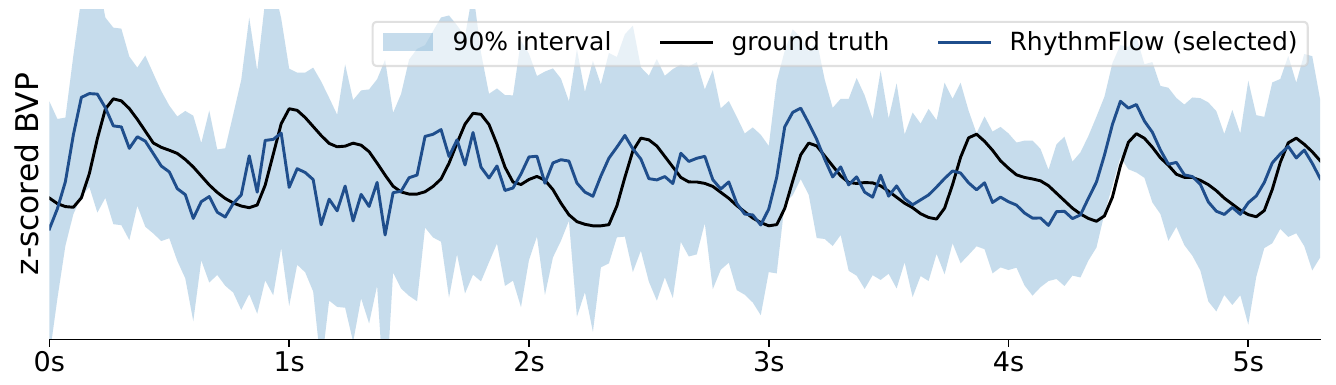}\\[25pt]
\includegraphics[width=0.85\textwidth]{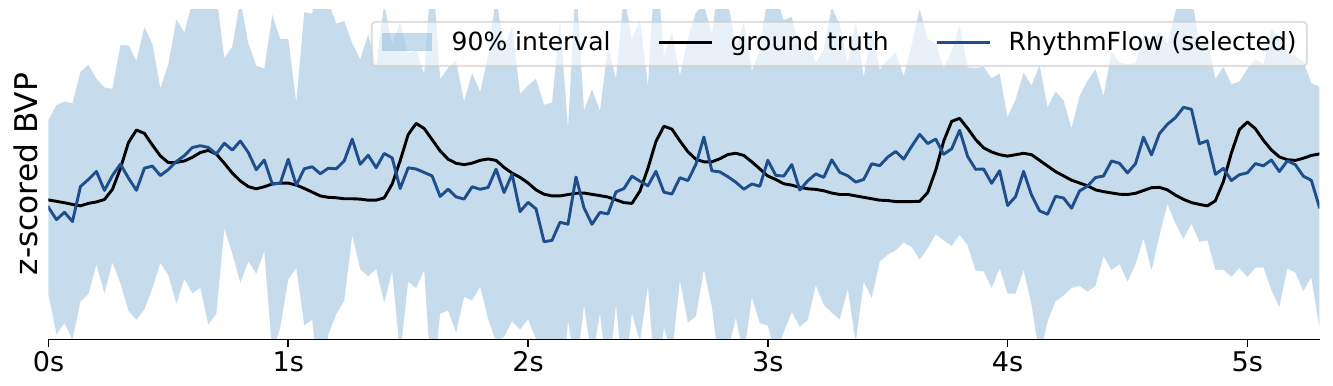}\\[25pt]
\includegraphics[width=0.85\textwidth]{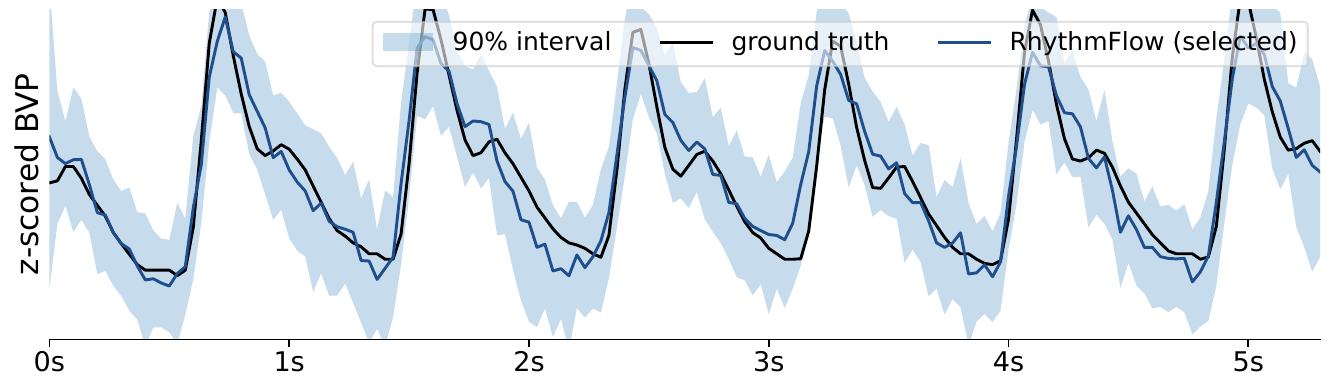}\\[25pt]
\includegraphics[width=0.85\textwidth]{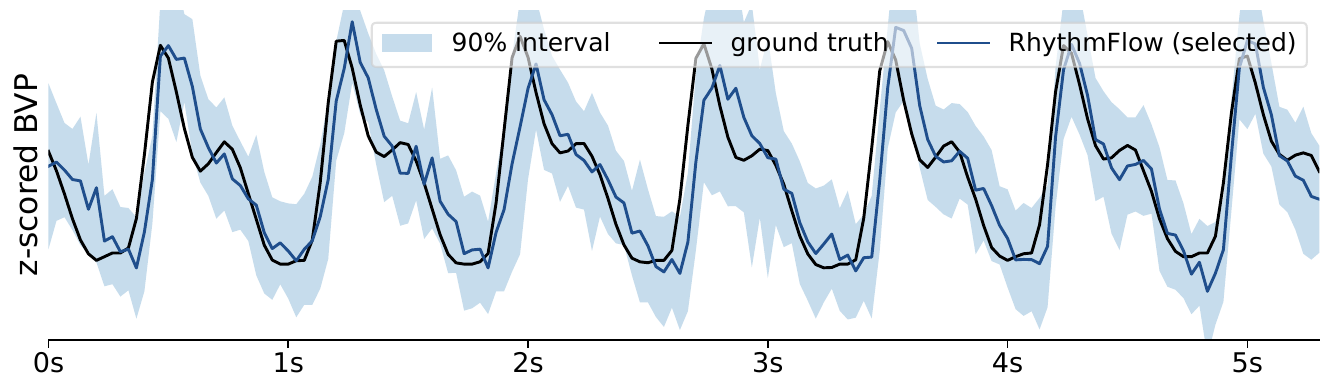}
\caption{Uncertainty bands for the cross-dataset setting on UBFC-rPPG to PURE.}
\label{fig:supp_bands_ubfc_pure}
\end{figure*}

\Cref{fig:supp_bands_ubfc,fig:supp_bands_pure,fig:supp_bands_ibvp,fig:supp_bands_mmpd}
show additional test windows with calibrated uncertainty bands
for the intra-dataset setting on UBFC-rPPG, PURE, iBVP, and MMPD.
\Cref{fig:supp_bands_pure_ubfc,fig:supp_bands_ubfc_pure} show the
cross-dataset setting for PURE to UBFC-rPPG and UBFC-rPPG to PURE.
Each panel plots the ground truth, the selected hypothesis, and the
conformal band around it.

\section{Coverage of the Calibrated Band}
\label{sec:supp_calib}
\Cref{tab:supp_calib} reports the empirical coverage of the band evaluated in \cref{sec:exp-uncertainty}. As described in \cref{sec:exp-impl}, the radius $q$ is fitted on the calibration windows and the band is evaluated on the held-out windows of the same dataset. Coverage is the fraction of ground-truth frames that fall inside the band and width is the average band width in the z-scored units of \cref{fig:bands}. On every dataset the $90\%$ band contains $92$-$96\%$ of the held-out frames, slightly more than the target.
 
\begin{table}[t]
\centering
\small
\setlength{\tabcolsep}{5pt}
\begin{tabular}{@{}l c c c@{}}
\toprule
Dataset & Windows (cal.\,/\,held-out) & Coverage & Width \\
\midrule
UBFC-rPPG & 48 / 96   & 0.95 & 2.32 \\
PURE      & 76 / 231  & 0.92 & 2.58 \\
MMPD      & 484 / 968 & 0.96 & 4.43 \\
iBVP      & 414 / 834 & 0.95 & 3.29 \\
\bottomrule
\end{tabular}
\caption{\textbf{Coverage of the calibrated band.} Number of calibration and held-out windows, fraction of held-out ground-truth frames of the $90\%$ band, and average band width in z-scored units.}
\label{tab:supp_calib}
\end{table}

\section{Effect of the Adaptation on Predictions}
\label{sec:supp_adapt_qual}
\begin{figure*}[p]
\centering
\includegraphics[width=0.85\textwidth]{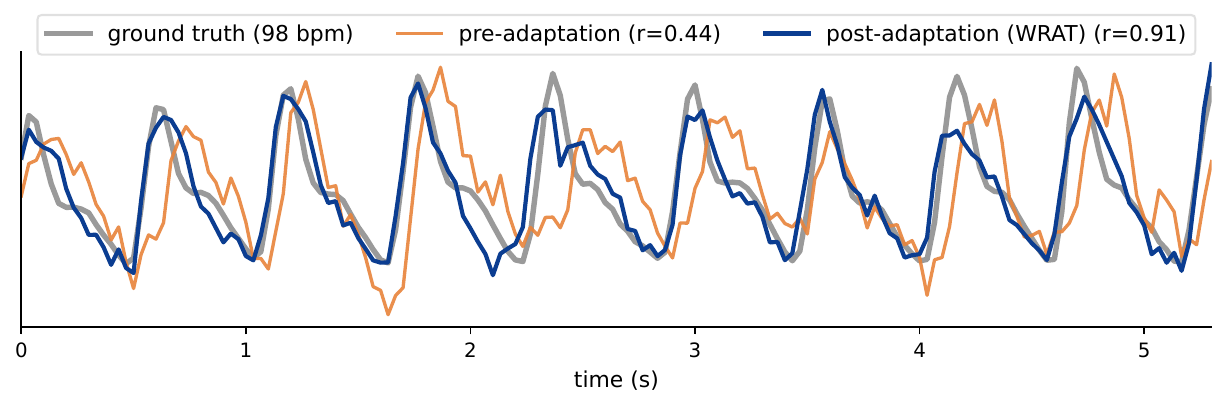}\\[10pt]
\includegraphics[width=0.85\textwidth]{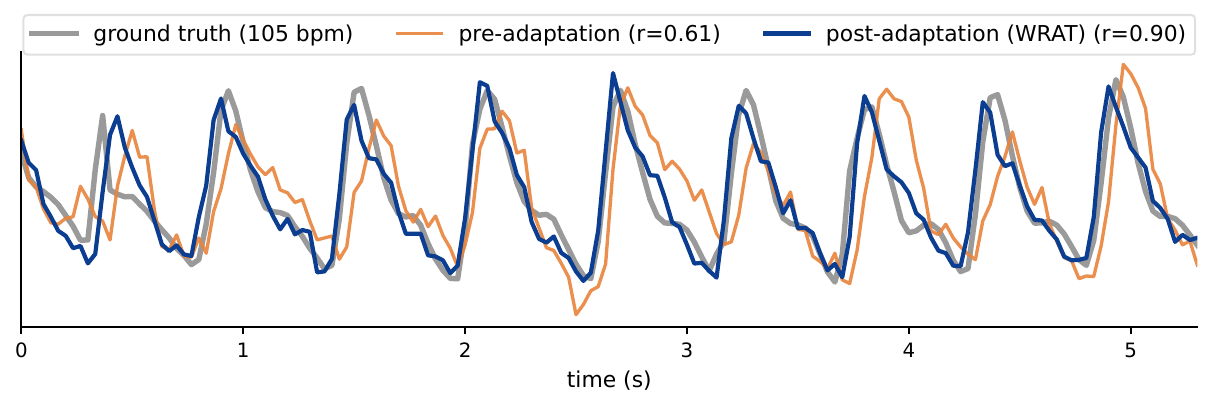}\\[10pt]
\includegraphics[width=0.85\textwidth]{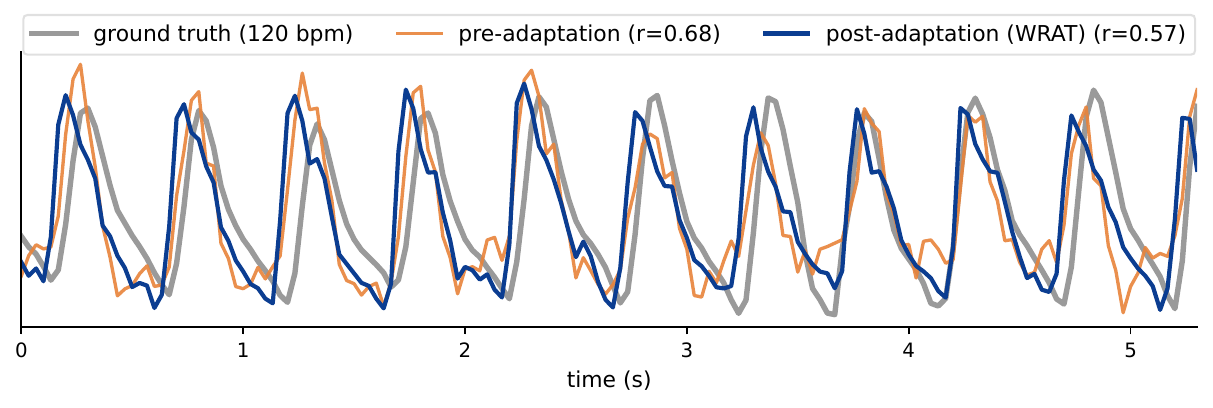}\\[10pt]
\includegraphics[width=0.85\textwidth]{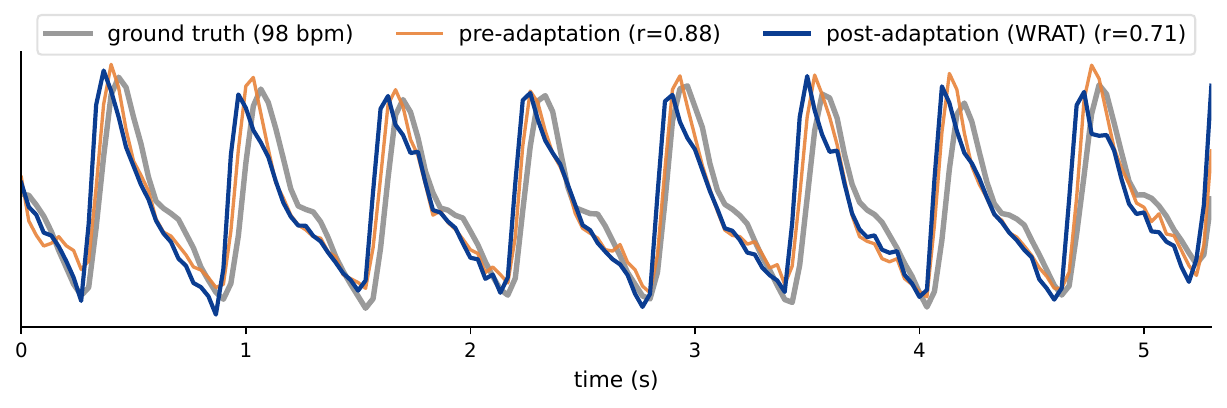}
\caption{Pre-adaptation and post-adaptation (WRAT) predictions against the ground truth on the PURE to UBFC-rPPG cross-dataset setting.}
\label{fig:compare_pre_post_ubfc}
\end{figure*}

\begin{figure*}[p]
\centering
\includegraphics[width=0.85\textwidth]{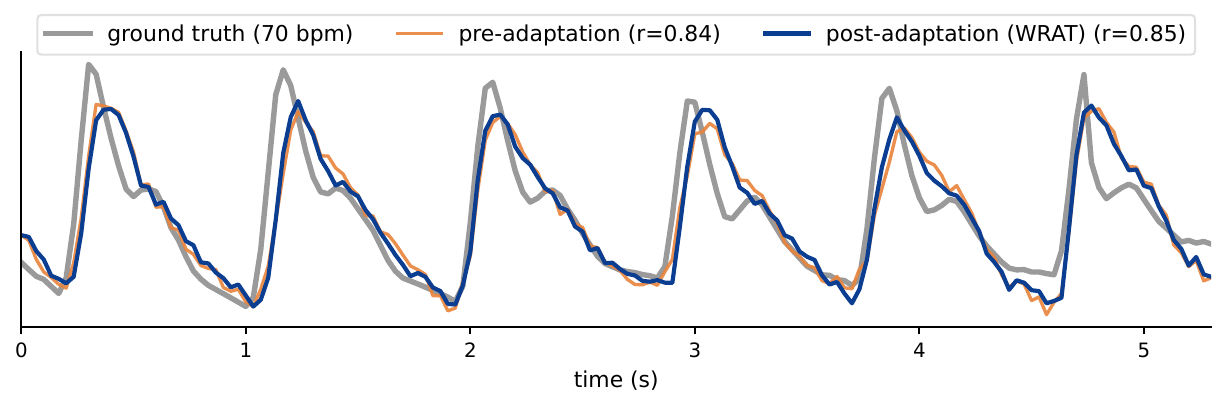}\\[10pt]
\includegraphics[width=0.85\textwidth]{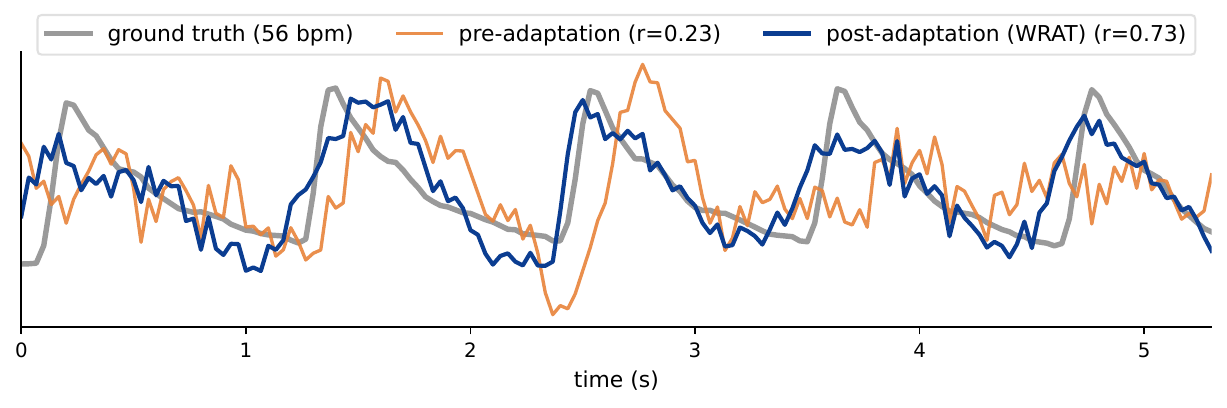}\\[10pt]
\includegraphics[width=0.85\textwidth]{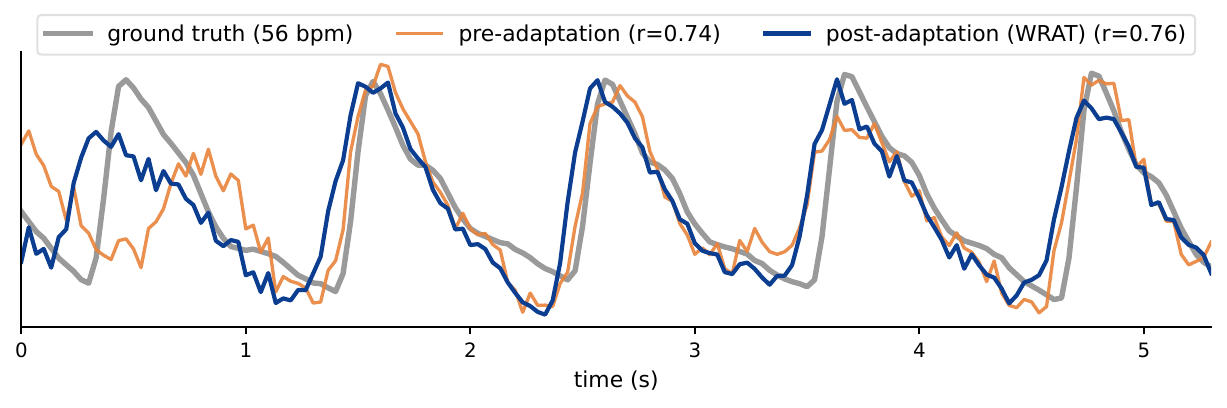}
\caption{Pre-adaptation and post-adaptation (WRAT) predictions against the ground truth on the UBFC-rPPG to PURE cross-dataset setting.}
\label{fig:compare_pre_post_pure}
\end{figure*}

\begin{figure*}[p]
\centering
\includegraphics[width=0.85\textwidth]{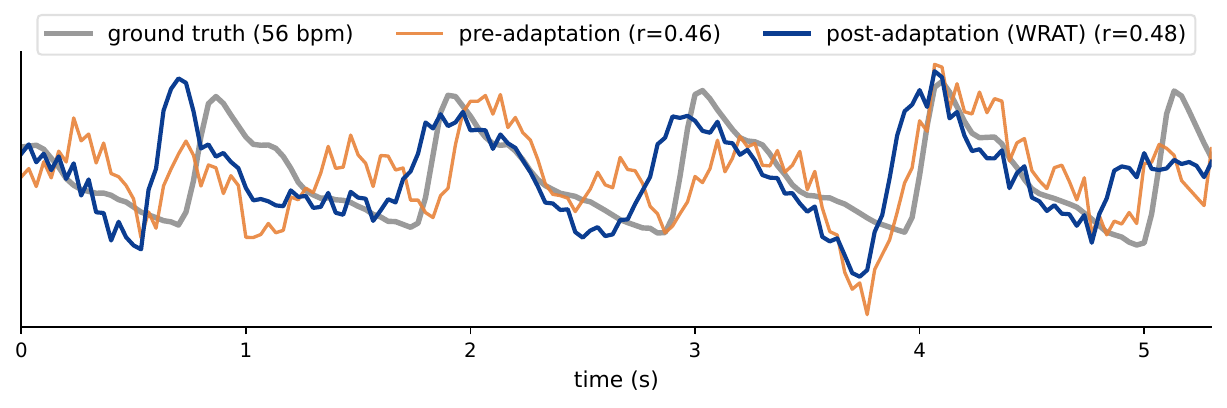}\\[25pt]
\includegraphics[width=0.85\textwidth]{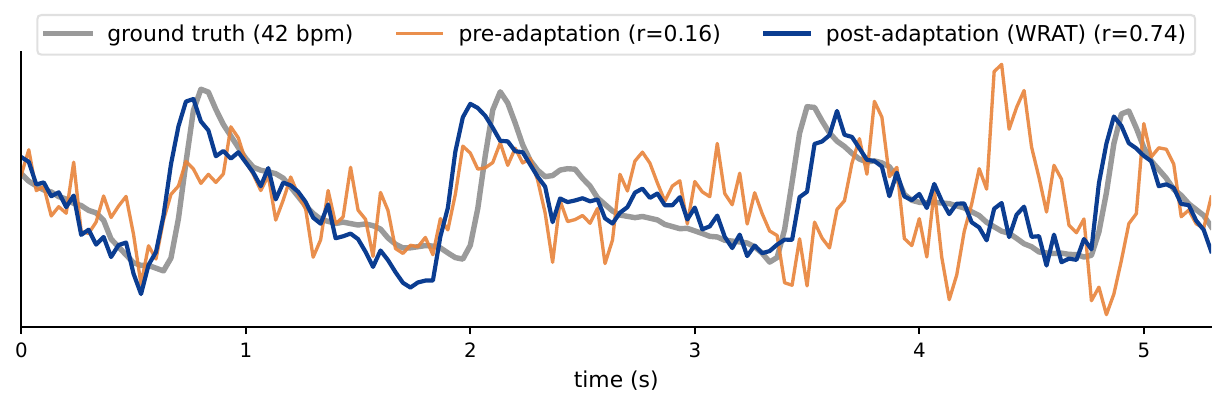}\\[25pt]
\includegraphics[width=0.85\textwidth]{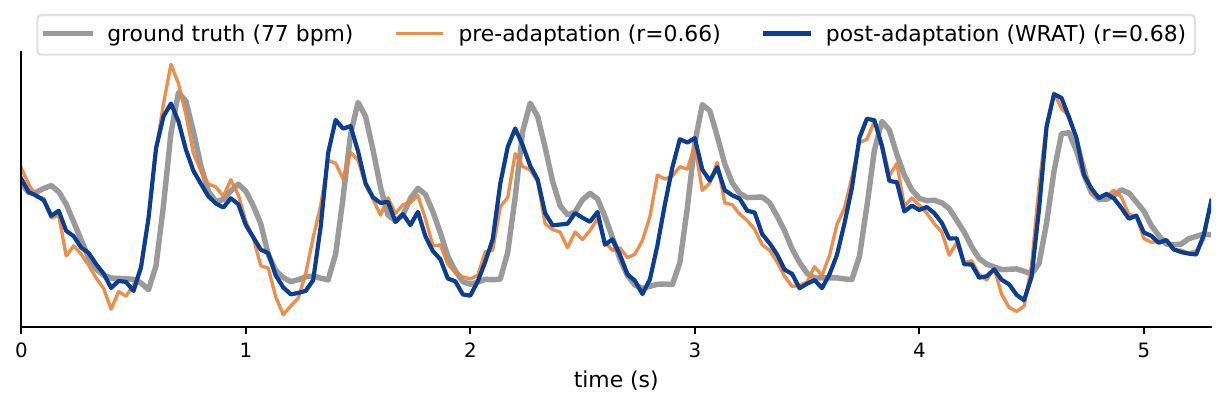}
\caption{Additional pre-adaptation and post-adaptation (WRAT) predictions on the UBFC-rPPG to PURE cross-dataset setting, continuing
\cref{fig:compare_pre_post_pure}.}
\label{fig:compare_pre_post_pure_b}
\end{figure*}

\Cref{fig:compare_pre_post_ubfc,fig:compare_pre_post_pure,fig:compare_pre_post_pure_b} compare the predictions of the pre-adaptation and post-adaptation (WRAT) models on randomly picked test clips for the PURE
to UBFC-rPPG and UBFC-rPPG to PURE cross-dataset settings. Both models predict the same clips with identical sampling settings and noise seeds, so the differences come from the adapted weights alone. The legends report the Pearson correlation of each prediction with the ground truth.

\section{Bland-Altman Analysis}
\label{sec:supp_ba}
\begin{figure*}[t]
\centering
\includegraphics[width=0.33\textwidth]{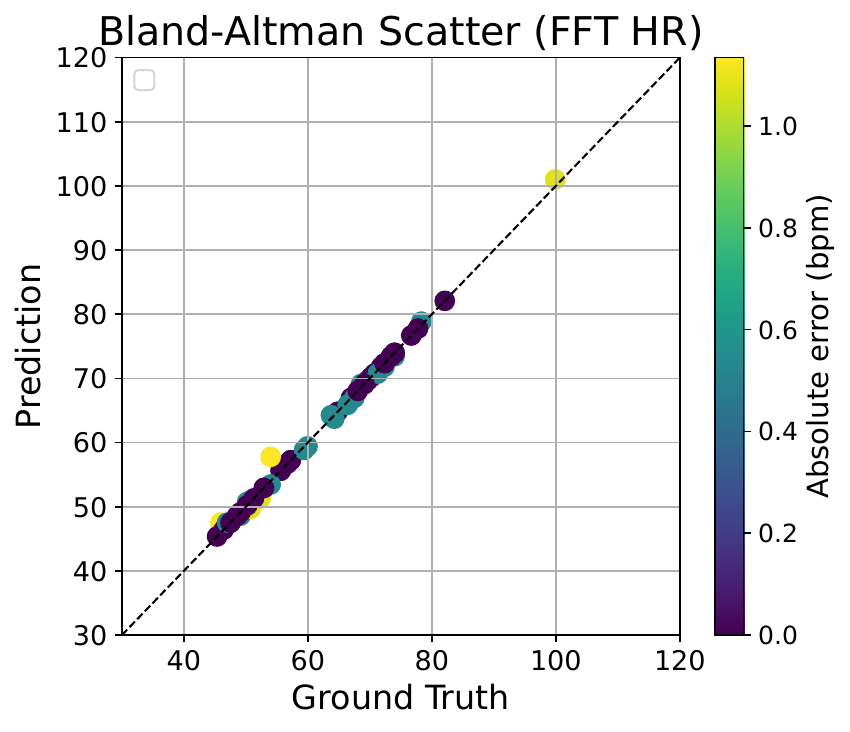}\hfill
\includegraphics[width=0.33\textwidth]{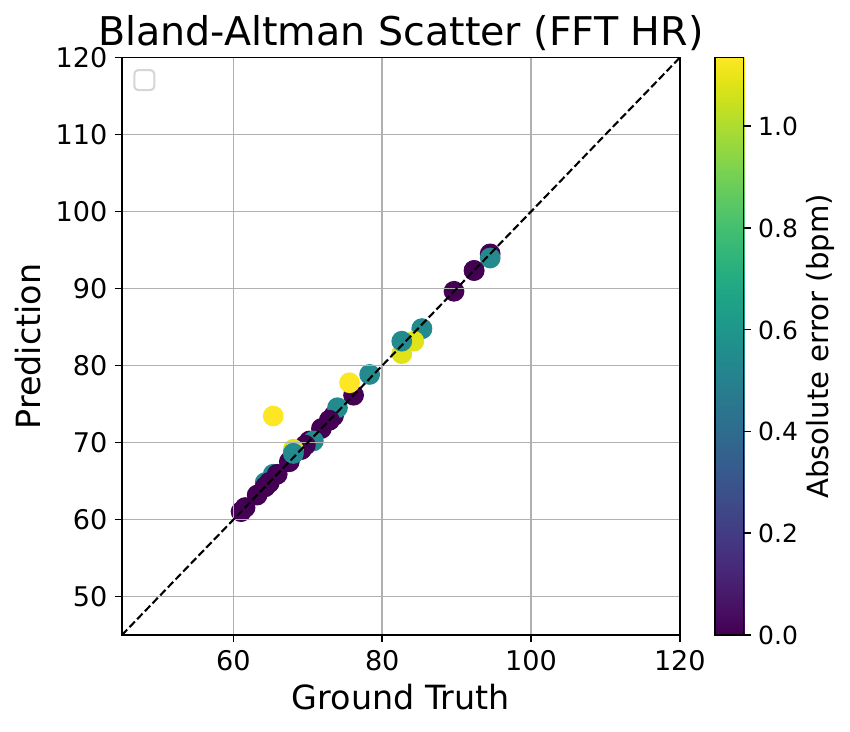}\hfill
\includegraphics[width=0.33\textwidth]{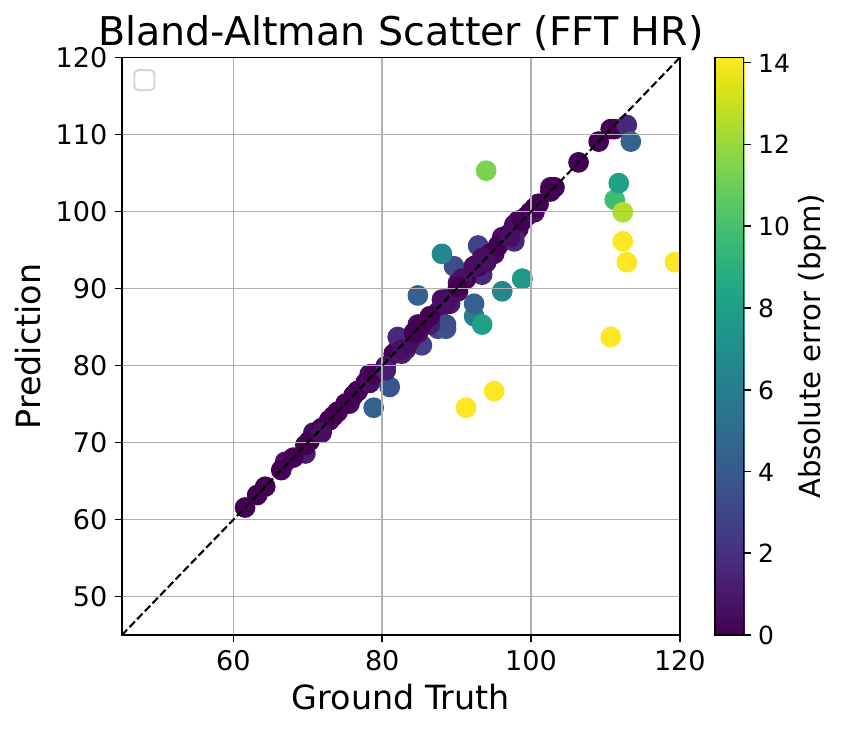}\\[3pt]
\includegraphics[width=0.33\textwidth]{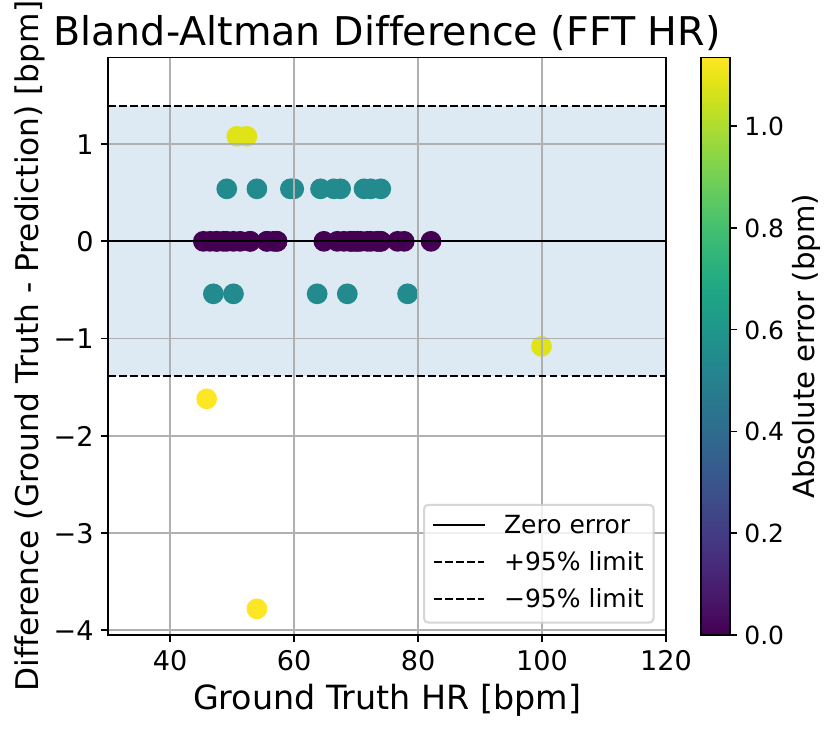}\hfill
\includegraphics[width=0.33\textwidth]{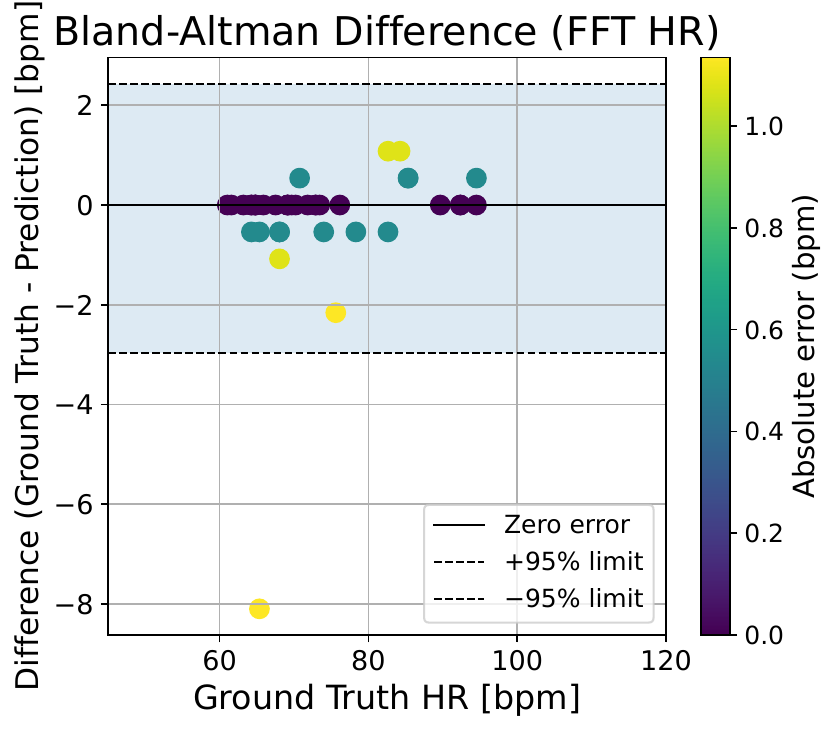}\hfill
\includegraphics[width=0.33\textwidth]{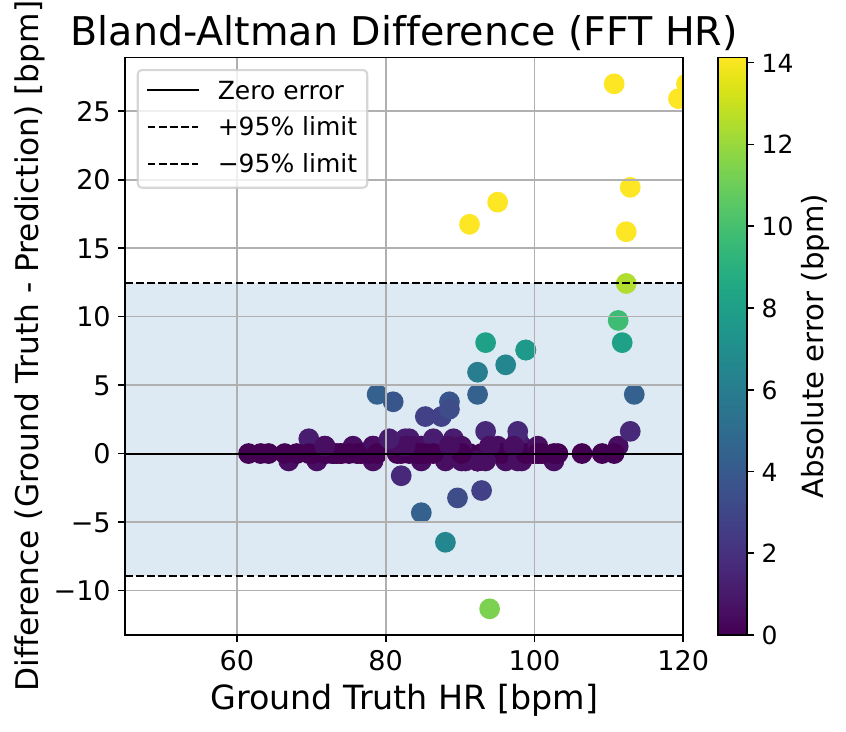}
\caption{Bland-Altman analysis of the UBFC-rPPG to PURE cross-dataset
setting and the intra-dataset experiments on iBVP and MMPD (left to
right). Top row shows predicted vs ground-truth HR. Bottom row shows the
difference vs ground-truth HR with the zero-error line and the 95\%
limits of agreement.}
\label{fig:supp_ba}
\end{figure*}

\Cref{fig:supp_ba} shows the Bland-Altman analysis of the estimated
heart rates for the cross-dataset setting on UBFC-rPPG to PURE and the
intra-dataset experiments on iBVP and MMPD. The top panels plot the
predicted against the ground-truth HR with the identity line. The
bottom panels plot the difference against the ground-truth HR with the
zero-error line and the 95\% limits of agreement. Colors encode the
absolute error of each window.

\section{Visualizing the Shared Temporal Factor $\text{w}$}
\label{sec:supp_wvis}
\begin{figure*}[t]
\centering
\includegraphics[width=0.99\textwidth]{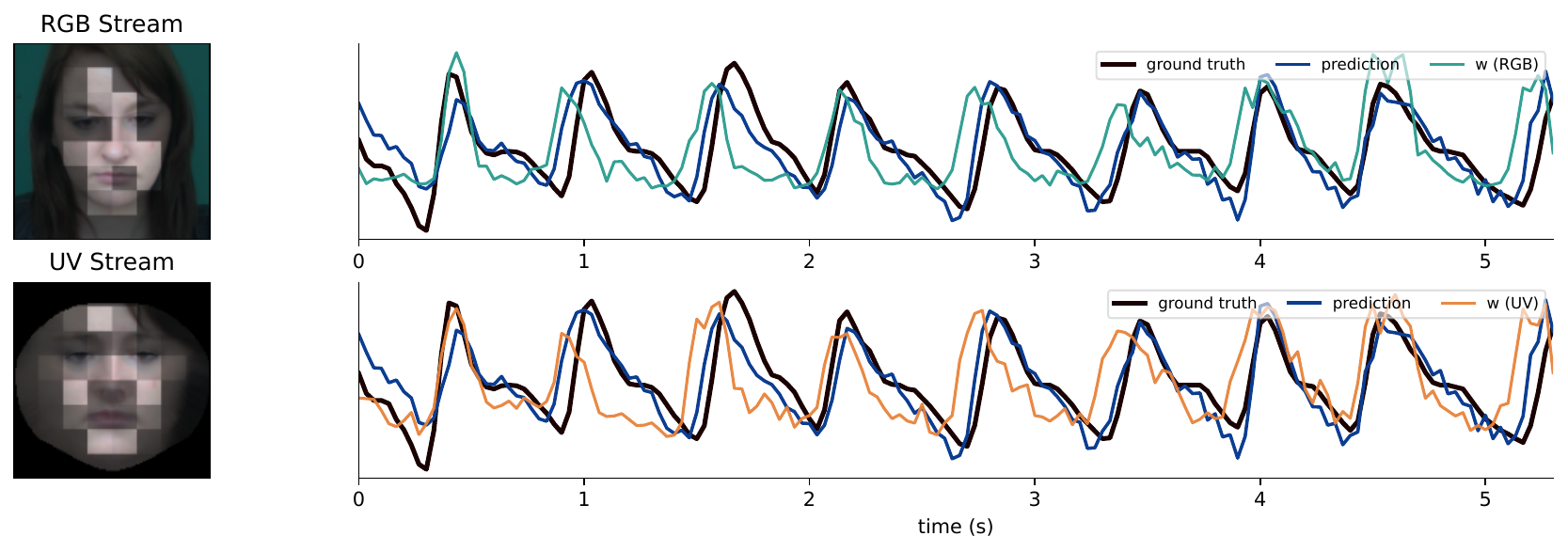}\\[4pt]
\includegraphics[width=0.99\textwidth]{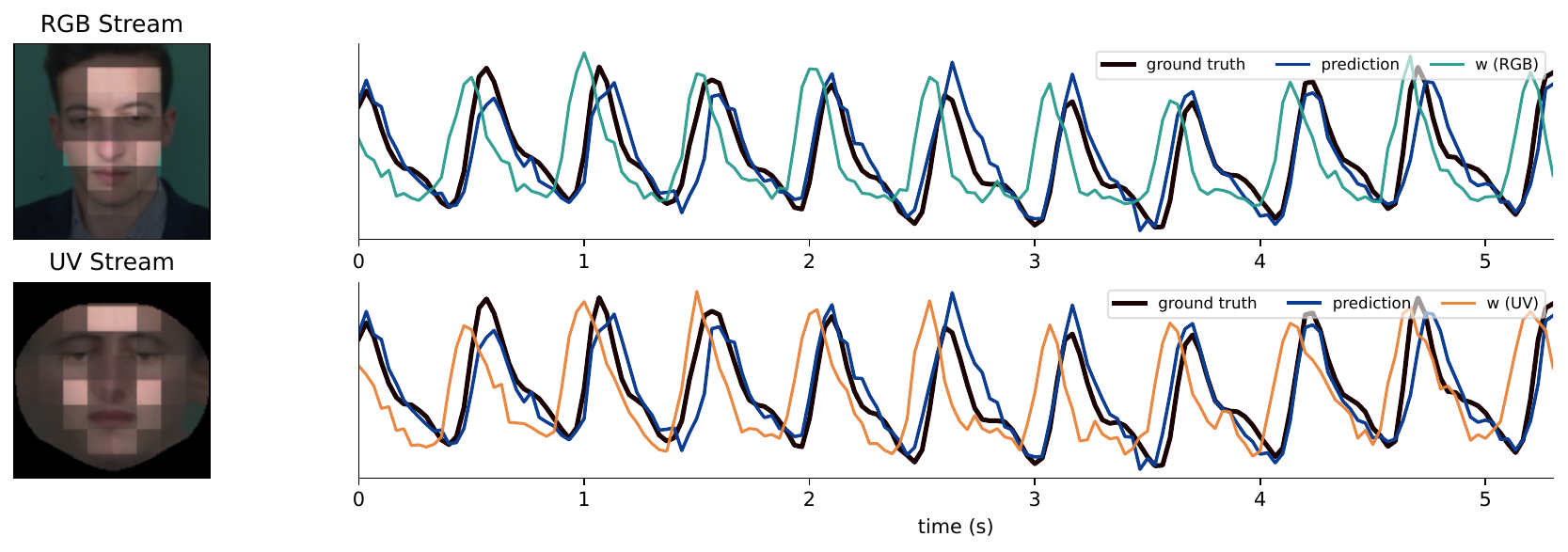}\\[4pt]
\includegraphics[width=0.99\textwidth]{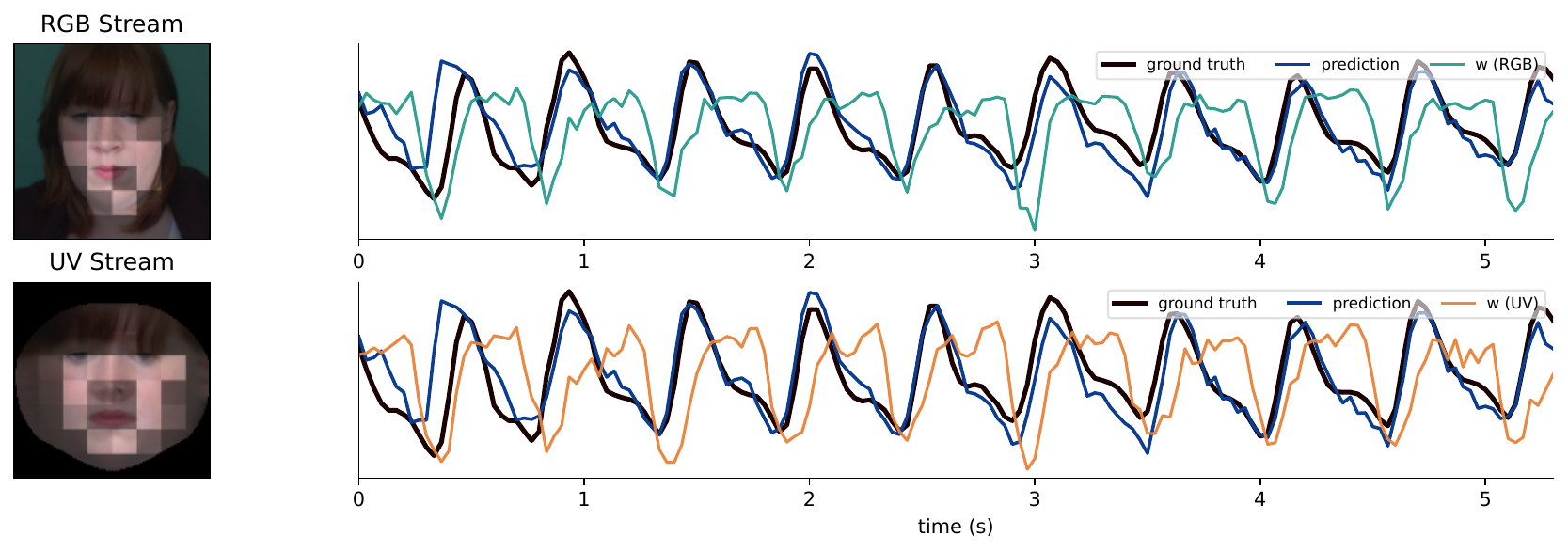}
\caption{Visualization of the shared temporal factor $\mathbf{w}$ on UBFC-rPPG test subjects. Bright regions contribute most to $\mathbf{w}$ of each stream. The signal panels compare $\mathbf{w}$ with the model prediction and the ground truth. All shown subjects are among those consented to image publication.}
\label{fig:supp_wvis_ubfc}
\end{figure*}

\Cref{fig:supp_wvis_ubfc} takes a look at the shared temporal
factor $\mathbf{w}$ of \cref{sec:wloss}. For each stream we show the
middle frame of a test clip. Its brightness is scaled by the spatial
gain of the rank-1 factorization. The bright cells fall mostly on the
skin, so the factorization holds onto meaningful regions on its own.
Note that $\mathbf{w}$ and its gain never enter the output path of the
model, so these maps do not tell us what the model relies on for its
predictions. The signal panels compare $\mathbf{w}$ with the model
prediction and the ground truth. $\mathbf{w}$ comes from the earliest
features of the network and is noisier than the final prediction but
already follows the pulse reasonably well.

\end{document}